\documentclass[11pt, a4paper, logo]{arxiv/mll_style}

\usepackage{natbib}
\usepackage{float}
\usepackage{placeins}
\usepackage{multirow}
\usepackage{longtable}
\usepackage{makecell}
\usepackage[most]{tcolorbox}
\usepackage{capt-of}
\usepackage{fontawesome5}

\usepackage{amsmath,amsfonts,bm}

\def\eqref#1{equation~\ref{#1}}

\def\1{\bm{1}}

\DeclareMathAlphabet{\mathsfit}{\encodingdefault}{\sfdefault}{m}{sl}
\SetMathAlphabet{\mathsfit}{bold}{\encodingdefault}{\sfdefault}{bx}{n}

\hypersetup{
  pdftitle={LAGEN: Are Vision-Language Agents Latency Aware?},
  pdfauthor={Talha Chafekar, Zihan Wang, Zeju Li, Xinyuan Li, Qineng Wang,
    Jiajun Wu, Yuke Zhu, Yi Dong, Zhiding Yu, Ruohan Zhang, Manling Li}
}

\titlespacing*{\paragraph}{0pt}{4pt plus 1pt minus 1pt}{0.5em}
\makeatletter
\g@addto@macro\normalsize{%
  \setlength\abovedisplayskip{4pt plus 2pt minus 2pt}%
  \setlength\belowdisplayskip{4pt plus 2pt minus 2pt}%
  \setlength\abovedisplayshortskip{0pt plus 2pt}%
  \setlength\belowdisplayshortskip{2pt plus 2pt}}
\makeatother

\title{\centering LAGEN: Are Vision-Language Agents Latency Aware?\vspace{-8pt}}
\date{}
\author{{\normalsize
Talha Chafekar$^{12*\dagger}$,
Zihan Wang$^{1*}$,
Zeju Li$^{1*\dagger}$,
Xinyuan Li$^{1*\dagger}$,
Qineng Wang$^{1}$,
Jiajun~Wu$^{3}$,~Yuke~Zhu$^{45}$,~Yi Dong$^{5}$,
Zhiding Yu$^{5}$,
Ruohan Zhang$^{13}$,
Manling Li$^{1}$\\
{\small\mdseries $^*$Equal contribution; author order is interchangeable. \quad
$^\dagger$Work done during internship at Northwestern.}\\
{\small\mdseries $^1$Northwestern \quad
$^2$UMass Amherst}\quad
{\small\mdseries $^3$Stanford \quad
$^4$UT Austin \quad $^5$NVIDIA}
\vspace{-10pt}
{\centering\small
  \faGlobe~\href{https://ragen-ai.github.io/lagen/}{\texttt{ragen-ai.github.io/lagen}}\par}
}}
\vspace{4pt}

\begin{abstract}
Foundation-model agents, such as vision-language-action (VLA) policies, suffer
from action latency: the environment keeps changing while the policy
computes. Faster inference reduces this delay but does not eliminate it, and
training with a delay chosen in advance may not match the target deployment.
Current benchmarks hide the problem by pausing the environment during
inference; evaluated in real time on an RTX 3090 GPU, VLA policies on 12
environments retain a median of only 6.6\% of their zero-latency return. We
study how to estimate the residual latency of a deployment, adapt a policy to
it, and determine when the adaptation transfers. We introduce a
\textbf{latency profiling and replay framework} that models which delays occur
and whether large delays occur on consecutive requests, then replays new
delay sequences in simulation. We find that (1) Across five GPU types, three tasks, and two
models, Temporal replay best matches hardware-timed performance, reducing
normalized mean absolute error (NMAE) from 8.93 to 3.81 percentage points compared with a
fixed mean delay. (2) Training under the target profile improves
hardware-timed return in all 36 task--architecture pairs, by 16\% to 86\% of
zero-latency return, while transfer across delays is asymmetric and
task-dependent. (3) An explicit latency value can be essential when training
across delays, whereas the benefit of visual history depends on the task.
Residual deployment latency can be modeled and incorporated into policy
training, although adaptation does not generalize uniformly across latency
regimes.
\end{abstract}

\begin{document}

\maketitle

\begin{figure}[htbp]
    \centering
    \includegraphics[width=0.95\linewidth]{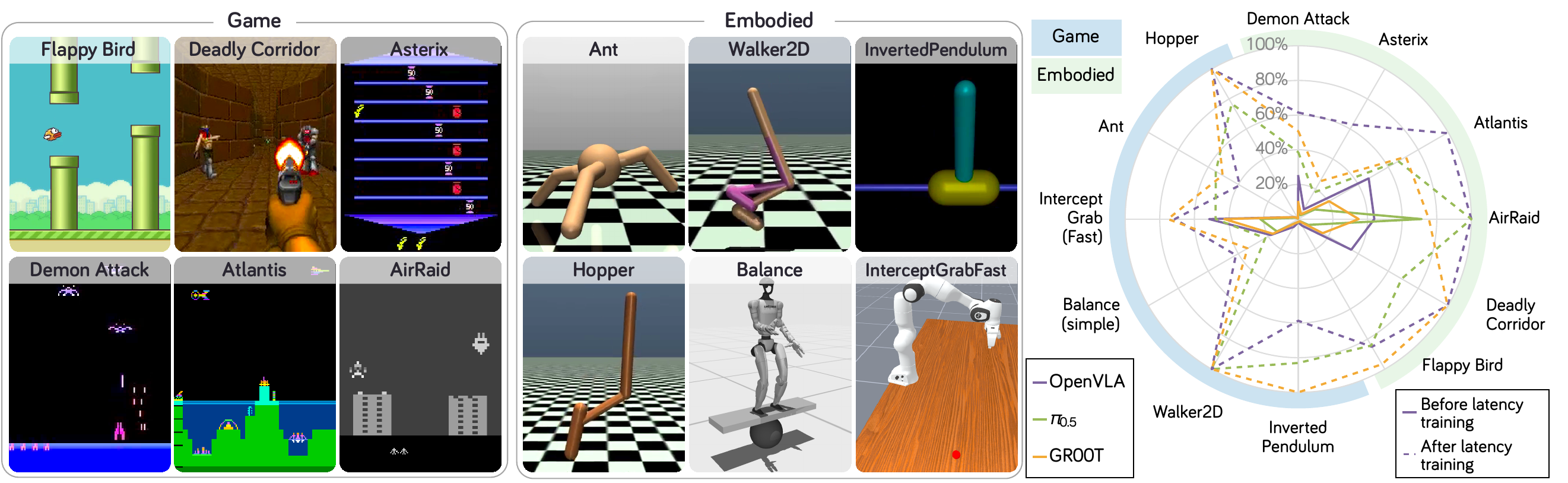}
    \input{figures/mll/figure1_caption.tex}
    \label{fig:teaser}
\end{figure}

\section{Introduction}
\label{sec:introduction}

Foundation-model agents, such as vision-language-action (VLA)
policies~\citep{brohan2023rt2,ghosh2024octo,kim2024openvla,black2024pi0,black2025pi05},
map images and task instructions to actions. They suffer from
\emph{action latency}: while the policy computes, the environment keeps
changing. An enemy keeps moving, a humanoid keeps falling, and a rolling ball
leaves the reach of a robot arm. Current benchmarks hide this problem because
they pause the environment during inference. Without this pause, a delay of
only two frames drops the success rate of VLA policies on MIKASA Intercept Grab (Fast), where a robot arm must catch a rolling ball, from 50--64\% to zero.
Evaluated in real time on an RTX 3090 GPU, VLA policies on 12 environments
keep a median of only 6.6\% of their zero-latency return.

\begin{figure}[t]
    \centering
    \includegraphics[width=0.95\linewidth]{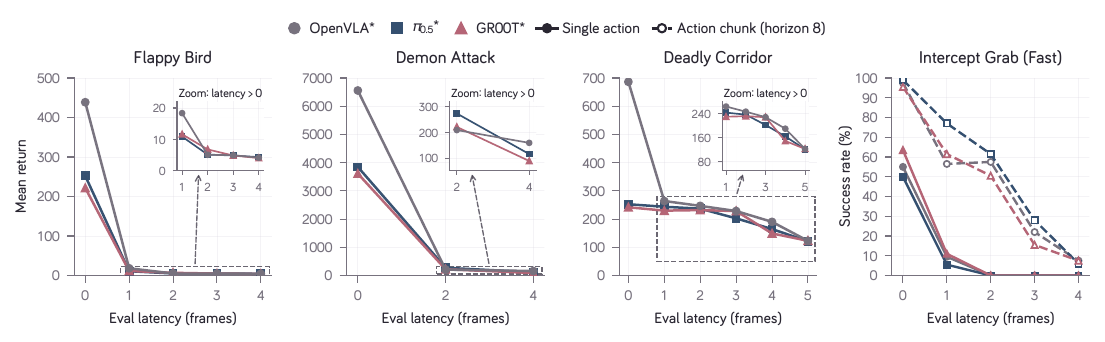}
    \input{figures/fig2_vla_degradation/fig_caption.tex}
    \label{fig:vla-degradation}
\end{figure}

Inference acceleration, such as quantization~\citep{frantar2022gptq},
speculative decoding \citep{leviathan2023speculative}, action
chunking~\citep{zhao2023act}, and asynchronous execution~\citep{pi2025rtc},
reduces latency, but nonzero delay remains. Delayed decision processes and
real-time reinforcement learning (RL) formalize acting under
delay~\citep{katsikopoulos2003markov,ramstedt2019realtime}, and recent VLA
methods train policies with delays chosen in
advance~\citep{zhu2026arli,huang2026ticvla,gao2026smoothrl}. A chosen delay,
however, may not reflect which latencies occur in the target deployment, how
often they occur, or whether slow requests occur consecutively. Systems
engineering addresses the same issue for networks by recording and replaying
real traces~\citep{netravali2015mahimahi} and designing for the slowest
requests~\citep{dean2013tail}. We therefore pursue a complementary goal,
\textbf{latency awareness}: explicitly modeling the residual latency of a
deployment and using that model during policy training or action selection.
We ask whether a profile estimated from measured traces can reproduce the
effect of deployment latency, whether a policy can adapt to this profile and
transfer when latency changes, and what information supports adaptation when
a single image reveals neither the delay nor how the scene changed.

To reproduce deployment latency, we introduce a \textbf{latency profiling and
replay framework}. It measures \emph{action latency}, the time from capturing
an observation until its predicted action is ready, and fits a timing model
called a \emph{latency profile}. The profile estimates which delays occur and
whether slow requests occur consecutively; it does not predict the runtime of
the next request.
\emph{Latency replay} samples new delay sequences from the profile during
simulated interaction, reproducing timing rather than recorded actions.
Across five GPU types, three tasks, and two models, Temporal replay best
matches hardware-timed performance, reducing normalized mean absolute error (NMAE) from
8.93 to 3.81 percentage points compared with a fixed mean delay.

To study adaptation, we train a small RL teacher under replayed latency and
distill it into three VLA architectures, OpenVLA~\citep{kim2024openvla},
$\pi_{0.5}$~\citep{black2025pi05}, and GR00T~\citep{bjorck2025gr00tn1}, in
their StarVLA implementations~\citep{community2026starvla}, on 12 environments
spanning games~\citep{bellemare2013arcade,kempka2016vizdoom} and embodied
control~\citep{todorov2012mujoco,towers2024gymnasium,cherepanov2026mikasa,sferrazza2024humanoidbench}.
The central test is whether a profile learned from the target machine can
reproduce the effect of that machine's latency during training. Policies trained in simulation under
the target profile improve hardware-timed return on the RTX 3090 in all 36
task--architecture pairs, by 16\% to 86\% of the zero-latency return. Transfer
across delays is asymmetric and task-dependent: on Demon Attack, a policy
trained at 16 frames retains 85\% of
the same-delay reference at 8 frames, whereas the reverse retains only 27\%,
and on Flappy Bird policies work only near their training delay.

Finally, an explicit latency value in the prompt raises the return of a
mixed-latency Flappy Bird policy from below 20 to 268--434, because the same
frame can call for different actions under different delays. Visual history
also helps, but the best representation depends on the task.

We contribute: (1) a 12-task, three-architecture evaluation that exposes the
latency gap hidden by world-pausing evaluation; (2) a profiling and replay
framework that converts measured traces into reproducible training and
evaluation conditions; and (3) evidence for when residual-latency adaptation
improves hardware-timed control, transfers across delays, and benefits from
timing information.

\section{World-Pausing Evaluation Hides Latency Failures}
\label{sec:world-pausing}

\subsection{Latency Conditions}
\label{sec:evaluation-protocols}

Throughout the paper, $t$ denotes time in milliseconds, $k$ indexes
environment frames, and $i$ indexes inference requests. A frame is one
benchmark environment step and lasts $T_{\mathrm{frame}}$ milliseconds. An
inference request asks the policy for an action, or an \emph{action chunk}
of $H$ future actions~\citep{zhao2023act}, from one observation. Its
\emph{action latency} $\Delta t_i$ runs from observation capture until the
predicted action is ready, including preprocessing, communication, model
inference, and action decoding; \emph{inference time} covers only the model
computation. In frames,
\begin{equation}
    \Delta k_i=\left\lceil
        \frac{\Delta t_i}{T_{\mathrm{frame}}}
    \right\rceil.
    \label{eq:latency-to-ticks}
\end{equation}
For example, at 20 frames per second, $T_{\mathrm{frame}}=50$ ms, and both
75 ms and 100 ms give $\Delta k_i=2$. A fixed delay shared by all requests
is written $\Delta t$ or $\Delta k$. Appendix~\ref{sec:notation} lists all
notation.

We evaluate policies in three settings, distinguished by how the environment
advances while the policy computes. \textbf{World-pausing evaluation}
(effective zero latency) freezes the environment until the action is ready,
so $\Delta k_i=0$; it is the reference for all other conditions.
\textbf{Hardware-timed evaluation} lets the environment advance while the
model runs on the target hardware. \textbf{Latency simulation} advances the
environment according to delays supplied by a timing model, which supports
controlled delay sweeps and reproducible replay without waiting for model
inference. The model is either a fixed delay $\Delta k$ for every request or
a \emph{latency profile} fitted to measured requests on a target deployment
(\S\ref{sec:profiling-replay}).
We name each policy by its training condition: a \emph{zero-latency-trained} policy
is trained with world-pausing, a \emph{fixed-delay} policy with one
$\Delta k$, a \emph{mixed-latency} policy with a different fixed delay in each
episode, and a \emph{profile-trained} policy with a latency profile.

\begin{figure}[t]
    \centering
    \includegraphics[width=\linewidth]{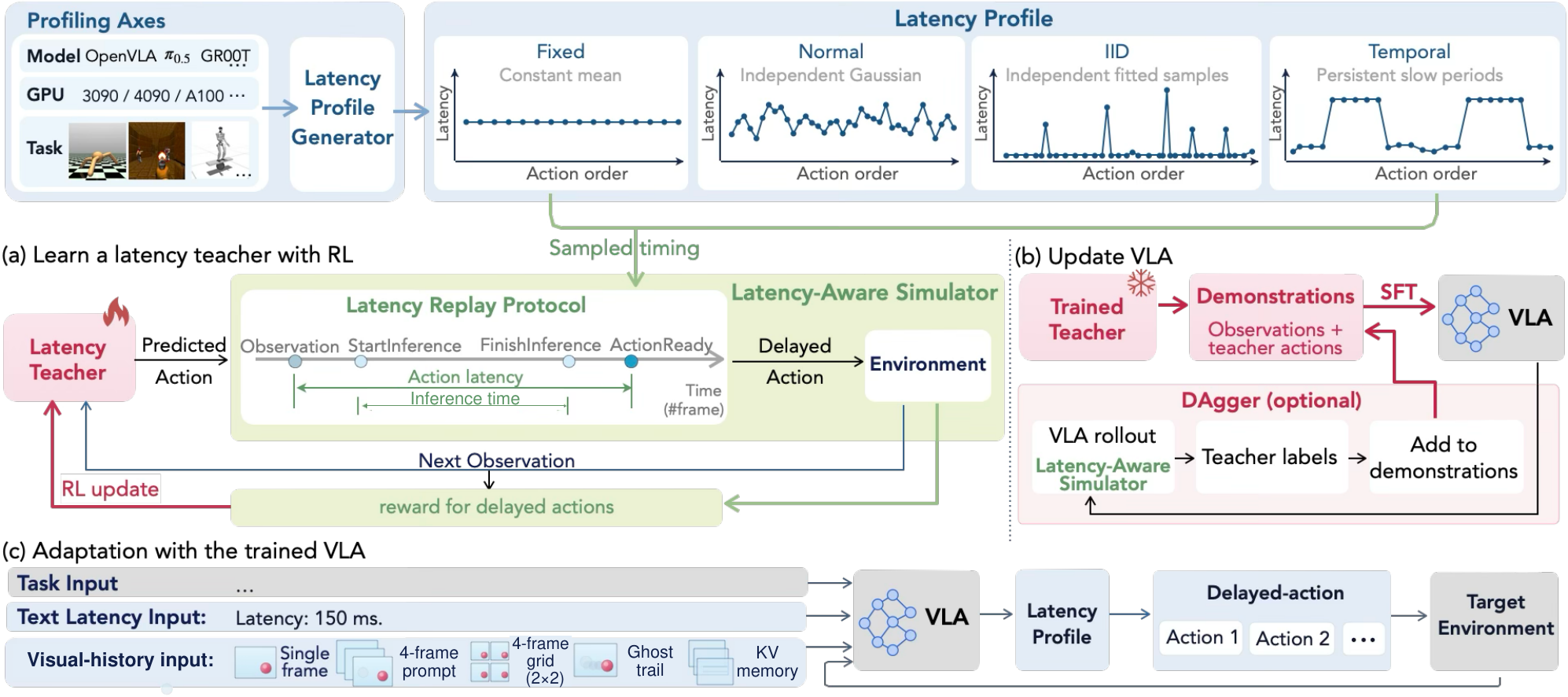}
    \input{figures/fig3_framework_overview/fig_caption.tex}
    \label{fig:framework-overview}
\end{figure}

\subsection{How Large Is the Gap of World-Pausing Evaluation?}
\label{sec:gap}

\paragraph{Setup.} We take zero-latency-trained OpenVLA, $\pi_{0.5}$, and GR00T
policies\footnotemark{} and change only the latency at evaluation.
Figure~\ref{fig:vla-degradation} sweeps fixed delays on Flappy Bird, Demon
Attack, Deadly Corridor, and MIKASA Intercept Grab (Fast).
The VLA evaluations in Table~\ref{tab:benchmark-overview} cover 12 tasks
in real time on an RTX 3090 GPU, where the environment keeps advancing while the policy runs:
its Zero/Zero and Zero/Real rows give the training/evaluation conditions,
where Real denotes this hardware-timed evaluation. An
episode's \emph{return} is its undiscounted total reward until termination
or the evaluation limit, and $\bar R(\pi;L)$ is the mean episode return of policy
$\pi$ under latency condition $L$, with $L=0$ for zero latency. We report
\begin{equation}
 \operatorname{RelativeReturn}(\pi;L\mid\pi_{\mathrm{ref}})
 =100\,\frac{\bar R(\pi;L)}{\bar R(\pi_{\mathrm{ref}};0)},
 \label{eq:relative-return}
\end{equation}
where $\pi_{\mathrm{ref}}$ is the zero-latency-trained policy for the same task and
architecture. For a frozen policy, $\pi_{\mathrm{ref}}=\pi$. When we compare
policies before and after latency training (Figure~\ref{fig:teaser}), both
share the original policy's zero-latency return as the denominator, so a
trained policy can exceed 100\%; because the two are separately trained
checkpoints, such values can also reflect differences in training data and
convergence, not only latency. The MIKASA panel of
Figure~\ref{fig:vla-degradation} reports success rate over 200 episodes.
Environment details are in Appendix~\ref{sec:implementation-details}.

\paragraph{A delay of one or two frames is enough to fail.} With a two-frame
delay, the six policies on Flappy Bird and Demon Attack keep only
1.2--7.1\% of their zero-latency return. On Flappy Bird, even one frame
(about 33 ms) leaves 4.2--5.3\%. On MIKASA, single-action policies fall
from 50.0--63.5\% success at zero delay to zero at two frames. Policies that
predict eight-action chunks degrade more slowly but still fall to
6.0--7.5\% at four frames.

\paragraph{Real GPU latency causes the same failure.} Evaluated in real time on the RTX 3090, the median of the 36 zero-latency-trained policies keeps 6.6\%
of its return, and 26 of them keep less than 20\%. The four Gymnasium control tasks
are affected most, with a median of 2.1\%. Sensitivity depends on the task:
on AirRaid, policies keep 35--71\% of their return, but on Asterix only
2.5--6.5\%. Because the policies were trained with different budgets,
Figure~\ref{fig:vla-degradation} measures sensitivity to delay, not a
ranking of architectures. A policy should therefore be trained and tested under
the latency it will face. To do this without repeatedly using the target
deployment, we must first replay its latency in simulation.

\footnotetext{We use the StarVLA~\citep{community2026starvla}
implementations of all three architectures; the exact
checkpoints are listed in Appendix~\ref{sec:implementation-details}.}

\section{Profiling and Replaying Deployment Latency}
\label{sec:problem-framework}
\label{sec:profiling-replay}

Deployment latency is not fixed, and running every training episode on target
hardware would be expensive. We therefore fit a latency profile to measured
action latencies and replay it during new interactions
(Figure~\ref{fig:framework-overview}). The profile models both the delay
distribution and whether large delays occur consecutively.

\begin{figure}[t]
    \centering
    \includegraphics[width=0.9\linewidth]{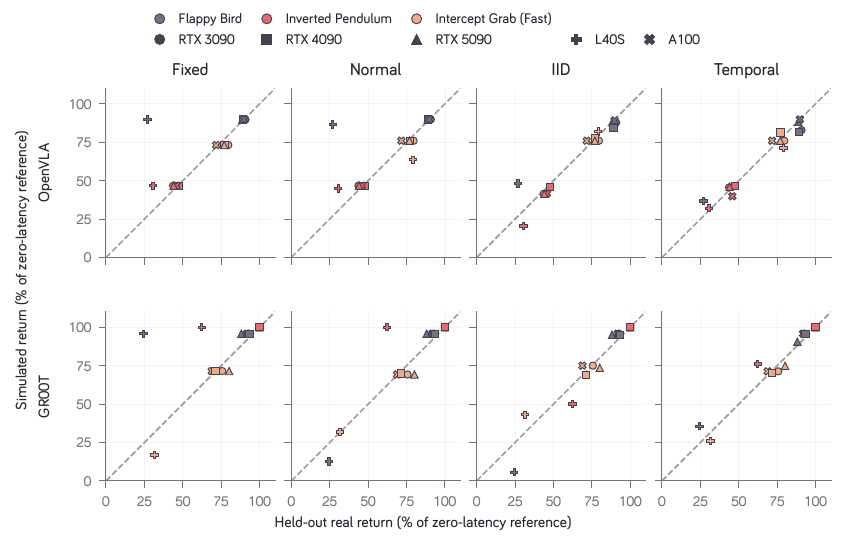}
    \input{figures/fig4_sim2real_calibration/heldout_30cases_20261002/fig_caption.tex}
    \label{fig:sim2real-method-calibration}
\end{figure}

\subsection{Actions Under Delay}
\label{sec:latency-aware-agent}
\label{sec:deployment-clock}
\label{sec:action-chunks-under-delay}

The simulator separates predicting an action from applying it. Request $i$
observes frame $k_i^{\mathrm{obs}}$ and predicts an action $a'_i$, or a chunk
$(a'_{i,1},\ldots,a'_{i,H})$; the prime marks a prediction, and $a_k$ is the
action applied at frame $k$. The prediction becomes available at
\begin{equation}
    k_i^{\mathrm{ready}}=k_i^{\mathrm{obs}}+\Delta k_i.
    \label{eq:action-ready}
\end{equation}
For example, at 20 frames per second, a request that observes frame 10 and
takes 150 ms has $\Delta k_i=3$ and is ready at frame 13. Meanwhile the
environment keeps advancing under a fixed execution rule: it continues an
existing chunk, repeats the previous action, or applies a no-op. In chunked
configurations, the next request also receives the \emph{action prefix},
the actions already committed to execution, so the policy knows what will
happen while it computes. In simulation, delays are assigned, so the
simulator's own computation does not advance the environment clock.
Appendix~\ref{sec:action-scheduling} gives the ordering and capacity rules.

\subsection{Latency Profiles and Replay}
\label{sec:device-temporal-profiling}

To build a profile, we run the policy on the target deployment and record the
action latency $\Delta t_i$ of every request, in order, along with its
episode and measurement run. Keeping the order preserves sequences of
consecutive slow requests. A
\emph{latency profile} $L$ is a model fitted to these measurements that
generates an ordered sequence of action latencies $\Delta t_i$: it models how
frequently different delays occur and whether several consecutive requests
have large delays. It describes a complete
setup, including the model, the software, and the machine, and it also models
inference capacity (Appendix~\ref{sec:profiling-method-details}). A fixed
delay is a constant profile. \emph{Latency replay} samples a new delay sequence from $L$ during fresh task
interactions, rather than replaying recorded actions or trajectories. It
converts each delay to frames with Eq.~\ref{eq:latency-to-ticks} and applies
the rules above, while an existing task simulator supplies dynamics and rewards.
We use the same replay for training and for simulated evaluation. Applying a
profile to another task transfers only the deployment timing, not that task's
measured latency.

\begin{figure}[t]
    \centering
    \includegraphics[width=\linewidth]{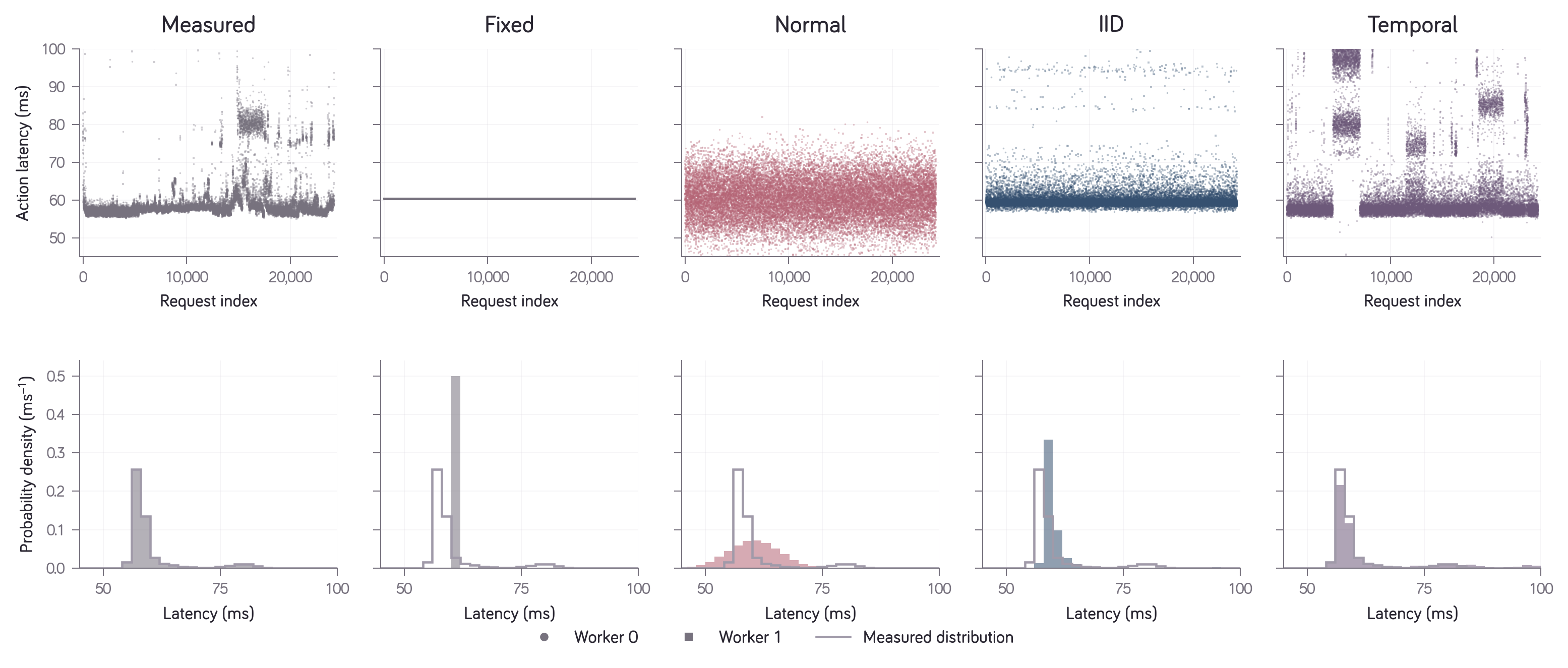}
    \input{figures/fig5_profiling_structure/fig_caption.tex}
    \label{fig:profiling-structure}
\end{figure}

\subsection{Four Profile Models}
\label{sec:profile-structure-ablation}

Let $\Delta t_1,\ldots,\Delta t_N$ be the ordered measurements from the
target deployment, with mean $\hat\mu$, standard deviation $\hat\sigma$, and
empirical distribution $\hat F$. We compare four generators that keep
increasingly more of the measured pattern:
\begin{equation}
\begin{aligned}
 \textbf{Fixed:}\quad & \Delta t_i=\hat\mu, &
 \textbf{Normal:}\quad & \Delta t_i=\max(0,x_i),\;\;
   x_i\overset{\mathrm{iid}}{\sim}\mathcal N(\hat\mu,\hat\sigma^2),\\
 \textbf{IID:}\quad & \Delta t_i\overset{\mathrm{iid}}{\sim}\hat F, &
 \textbf{Temporal:}\quad & \Delta t_i\mid s_i\sim
   \begin{cases}
     \hat F^{\mathrm{base}}, & s_i=\mathrm{normal},\\
     (1-q)\,\hat F^{\mathrm{base}}+q\,\hat F^{\mathrm{slow}}, & s_i=\mathrm{slow}.
   \end{cases}
\end{aligned}
\label{eq:profile-models}
\end{equation}
Fixed preserves only the measured mean, and Normal the mean and variance.
IID preserves how often each delay occurs, including rare large delays, but
samples each request independently. Temporal additionally models consecutive
periods of large latency through a hidden state
$s_i\in\{\mathrm{normal},\mathrm{slow}\}$. For each inference process, we use
the smallest median busy time across episodes as a baseline. A request is
\emph{slow} when its process remains busy for more than 1.25 times this
baseline. Slow requests that
are close in the trace are merged into \emph{slow periods}. From a normal
state, each request starts a slow period with probability $p$; the period
lasts $D$ requests, with $D$ drawn from the measured period lengths, and
within it a fraction $q$ of requests draws from the slow distribution
$\hat F^{\mathrm{slow}}$. All of $p$, $D$, $q$, $\hat F^{\mathrm{base}}$, and
$\hat F^{\mathrm{slow}}$ are fitted to the trace; the per-worker version and
the modeling of inference capacity are specified in
Appendix~\ref{sec:profiling-method-details}.

The difference between IID and Temporal lies in consecutive requests. Let $\pi$ be the
overall fraction of slow requests. Under IID, $r$ consecutive requests are
all slow with probability $\pi^r$. Under Temporal, inside a slow period this
probability is $q^r$, and $q\geq\pi$ because slow periods contain every slow
request. For illustration, with $\pi=0.1$ and $q=0.5$, a run of five slow
requests is about 3{,}000 times more likely inside a slow period than under
IID. Such a sequence delays many consecutive actions, so a policy that
tolerates isolated slow requests can still fail when they occur consecutively.

\subsection{Temporal Profiles Best Match Hardware-Timed Performance}
\label{sec:profile-validation}

\textbf{Temporal profiles best reproduce hardware-timed performance.}
Across 30 cases spanning five GPU types, three tasks, and two models,
Temporal achieves the lowest overall calibration error: 3.81 percentage
points, compared with 8.93 for Fixed, 6.55 for Normal, and 4.58 for IID
(Figure~\ref{fig:sim2real-method-calibration}).

We evaluate OpenVLA and GR00T on Flappy Bird, Inverted Pendulum, and MIKASA
Intercept Grab (Fast) using RTX 3090, RTX 4090, RTX 5090, L40S, and A100 GPUs.
Each profile is fitted on 25 real runs and evaluated against 25 held-out
real runs, with two consecutive episodes per run. Hardware-timed execution
and simulation use the same calibrated clock within each case
(Appendix~\ref{sec:sim2real-protocol}). We report normalized mean absolute
error (NMAE), using the task/model zero-latency return as the reference.

The measured trace contains consecutive high-latency requests
(Figure~\ref{fig:profiling-structure}). IID disperses them, whereas Temporal
preserves their order and the resulting sequence of delayed actions.

\section{Latency Adaptation and Generalization}
\label{sec:latency-aware-training}

\begin{table}[t]
\centering
\definecolor{teaserup}{HTML}{B34A4A}
\definecolor{teaserdown}{HTML}{2E7D59}
\definecolor{teasertrained}{HTML}{F0EEF2}
\definecolor{teaserreference}{HTML}{46414F}
\caption{\textbf{Core results.} Training with the measured RTX 3090 latency
profile improves the real-time return in all 36 task--architecture pairs.
Zero/Zero is the original policy without delay; Zero/Real runs that policy
during live inference; Target/Real first trains with the matched profile and
then evaluates in real time. Cells report mean episode return on each task's
native scale.}
\label{tab:benchmark-overview}

\scriptsize
\setlength{\tabcolsep}{0.5pt}
\renewcommand{\arraystretch}{1.20}
\begin{tabularx}{\linewidth}{@{}>{\fontsize{6.5}{7.8}\selectfont}l>{\fontsize{6.5}{7.8}\selectfont}c*{12}{>{\centering\arraybackslash}X}@{}}
\toprule
\multicolumn{2}{@{}l}{} & \multicolumn{6}{c}{\textbf{Games}} & \multicolumn{6}{c}{\textbf{Embodied Control}} \\
\cmidrule(lr){3-8} \cmidrule(lr){9-14}
Model & Condition & {\fontsize{6}{7.2}\selectfont \shortstack{Demon\\Attack}} & {\fontsize{6}{7.2}\selectfont Asterix} & {\fontsize{6}{7.2}\selectfont Atlantis} & {\fontsize{6}{7.2}\selectfont AirRaid} & {\fontsize{6}{7.2}\selectfont \shortstack{Deadly\\Corridor}} & {\fontsize{6}{7.2}\selectfont \shortstack{Flappy\\Bird}} & {\fontsize{6}{7.2}\selectfont Ant} & {\fontsize{6}{7.2}\selectfont Hopper} & {\fontsize{6}{7.2}\selectfont \shortstack{Inverted\\Pendulum}} & {\fontsize{6}{7.2}\selectfont Walker2D} & {\fontsize{6}{7.2}\selectfont \shortstack{Balance\\(simple)}} & {\fontsize{6}{7.2}\selectfont \shortstack{Intercept\\GrabFast}} \\
\midrule
\multirow{3}{*}{OpenVLA} & Zero/Zero & 2.36k & 5.80k & 39.56k & 2.00k & 2.10k & 439.1 & 5.77k & 2.67k & 1.00k & 2.26k & 275.6 & 36.1 \\
 & Zero/Real & 584.4 & 374.5 & 18.59k & 878.8 & 742.4 & 19.2 & 132.2 & 8.6 & 19.8 & 117.8 & 50.7 & 18.6 \\
 & \cellcolor{teasertrained}Target/Real & \cellcolor{teasertrained}\textbf{1.45k}\,\textcolor{teaserup}{\ensuremath{\uparrow}} & \cellcolor{teasertrained}\textbf{3.65k}\,\textcolor{teaserup}{\ensuremath{\uparrow}} & \cellcolor{teasertrained}\textbf{39.23k}\,\textcolor{teaserup}{\ensuremath{\uparrow}} & \cellcolor{teasertrained}\textbf{2.35k}\,\textcolor{teaserup}{\ensuremath{\uparrow}} & \cellcolor{teasertrained}\textbf{2.09k}\,\textcolor{teaserup}{\ensuremath{\uparrow}} & \cellcolor{teasertrained}\textbf{373.8}\,\textcolor{teaserup}{\ensuremath{\uparrow}} & \cellcolor{teasertrained}\textbf{2.25k}\,\textcolor{teaserup}{\ensuremath{\uparrow}} & \cellcolor{teasertrained}\textbf{3.40k}\,\textcolor{teaserup}{\ensuremath{\uparrow}} & \cellcolor{teasertrained}\textbf{586.9}\,\textcolor{teaserup}{\ensuremath{\uparrow}} & \cellcolor{teasertrained}\textbf{4.33k}\,\textcolor{teaserup}{\ensuremath{\uparrow}} & \cellcolor{teasertrained}\textbf{114.6}\,\textcolor{teaserup}{\ensuremath{\uparrow}} & \cellcolor{teasertrained}\textbf{25.8}\,\textcolor{teaserup}{\ensuremath{\uparrow}} \\
\midrule
\multirow{3}{*}{$\pi_{0.5}$} & Zero/Zero & 2.35k & 5.76k & 39.62k & 1.94k & 2.10k & 408.7 & 5.78k & 3.48k & 1.00k & 3.63k & 328.6 & 36.8 \\
 & Zero/Real & 112.3 & 143.5 & 4.37k & 1.39k & 140.9 & 5.6 & 92.7 & 8.1 & 20.2 & 86.2 & 46.8 & 8.1 \\
 & \cellcolor{teasertrained}Target/Real & \cellcolor{teasertrained}\textbf{907.3}\,\textcolor{teaserup}{\ensuremath{\uparrow}} & \cellcolor{teasertrained}\textbf{1.02k}\,\textcolor{teaserup}{\ensuremath{\uparrow}} & \cellcolor{teasertrained}\textbf{26.45k}\,\textcolor{teaserup}{\ensuremath{\uparrow}} & \cellcolor{teasertrained}\textbf{3.23k}\,\textcolor{teaserup}{\ensuremath{\uparrow}} & \cellcolor{teasertrained}\textbf{1.45k}\,\textcolor{teaserup}{\ensuremath{\uparrow}} & \cellcolor{teasertrained}\textbf{344.5}\,\textcolor{teaserup}{\ensuremath{\uparrow}} & \cellcolor{teasertrained}\textbf{3.18k}\,\textcolor{teaserup}{\ensuremath{\uparrow}} & \cellcolor{teasertrained}\textbf{2.68k}\,\textcolor{teaserup}{\ensuremath{\uparrow}} & \cellcolor{teasertrained}\textbf{830.4}\,\textcolor{teaserup}{\ensuremath{\uparrow}} & \cellcolor{teasertrained}\textbf{3.80k}\,\textcolor{teaserup}{\ensuremath{\uparrow}} & \cellcolor{teasertrained}\textbf{72.3}\,\textcolor{teaserup}{\ensuremath{\uparrow}} & \cellcolor{teasertrained}\textbf{17.6}\,\textcolor{teaserup}{\ensuremath{\uparrow}} \\
\midrule
\multirow{3}{*}{GR00T} & Zero/Zero & 2.37k & 5.71k & 39.66k & 2.10k & 2.10k & 428.5 & 5.94k & 2.41k & 1.00k & 3.72k & 267.5 & 33.5 \\
 & Zero/Real & 231.9 & 182.0 & 8.17k & 733.8 & 341.8 & 6.6 & 134.2 & 8.6 & 15.6 & 94.0 & 45.3 & 14.3 \\
 & \cellcolor{teasertrained}Target/Real & \cellcolor{teasertrained}\textbf{1.20k}\,\textcolor{teaserup}{\ensuremath{\uparrow}} & \cellcolor{teasertrained}\textbf{1.44k}\,\textcolor{teaserup}{\ensuremath{\uparrow}} & \cellcolor{teasertrained}\textbf{28.49k}\,\textcolor{teaserup}{\ensuremath{\uparrow}} & \cellcolor{teasertrained}\textbf{1.59k}\,\textcolor{teaserup}{\ensuremath{\uparrow}} & \cellcolor{teasertrained}\textbf{2.09k}\,\textcolor{teaserup}{\ensuremath{\uparrow}} & \cellcolor{teasertrained}\textbf{414.5}\,\textcolor{teaserup}{\ensuremath{\uparrow}} & \cellcolor{teasertrained}\textbf{3.00k}\,\textcolor{teaserup}{\ensuremath{\uparrow}} & \cellcolor{teasertrained}\textbf{3.72k}\,\textcolor{teaserup}{\ensuremath{\uparrow}} & \cellcolor{teasertrained}\textbf{1.00k}\,\textcolor{teaserup}{\ensuremath{\uparrow}} & \cellcolor{teasertrained}\textbf{3.96k}\,\textcolor{teaserup}{\ensuremath{\uparrow}} & \cellcolor{teasertrained}\textbf{90.4}\,\textcolor{teaserup}{\ensuremath{\uparrow}} & \cellcolor{teasertrained}\textbf{25.2}\,\textcolor{teaserup}{\ensuremath{\uparrow}} \\
\bottomrule
\end{tabularx}
\end{table}

We next test whether profile training improves hardware-timed performance
(\S\ref{sec:main-results}), how it compares with training at the mean latency
(\S\ref{sec:mean-delay-training}), and whether a trained policy transfers
across delays (\S\ref{sec:latency-robustness}) and tasks
(\S\ref{sec:cross-task-evaluation}).

\subsection{Training Recipe}
\label{sec:profile-replay-training}
\label{sec:training-recipe}

We keep the training recipe standard, so that the latency condition is the
variable of interest. Training a VLA directly with RL is expensive, so we
distill a small teacher. RL first trains the teacher to maximize task reward
in the delayed simulator of \S\ref{sec:latency-aware-agent} under the chosen
latency condition: a fixed delay, one fixed delay per episode, or a profile.
The latency model determines when each predicted action becomes available;
it does not provide the teacher's training examples, which come from new
simulator rollouts. The frozen teacher then supplies action labels, and the VLA learns them by supervised fine-tuning (SFT). Chunked
configurations additionally use DAgger~\citep{ross2011dagger}: the VLA acts
in the same delayed simulator, and the teacher labels the states it visits.
All VLAs use the StarVLA~\citep{community2026starvla} implementations of
OpenVLA, $\pi_{0.5}$, and GR00T. During evaluation,
all weights are fixed. Appendices~\ref{sec:metric-definitions}
and~\ref{sec:implementation-details} give the objective, environments, and
hyperparameters; Appendix~\ref{sec:teacher-training} reports teacher training
and evaluation.
We use the measured profile because it represents the deployment condition.
A separate small-teacher sweep finds no training distribution that dominates
across settings
(Appendix~\ref{sec:small-model-latency-training}).

\subsection{Profile Training Improves Hardware-Timed Performance}
\label{sec:main-results}

\textbf{Training in simulation with the RTX 3090 profile improves
hardware-timed return on the real GPU in all 36 task--architecture pairs,
although the amount of recovery varies substantially across tasks.}
Table~\ref{tab:benchmark-overview} reports three conditions per task and
VLA architecture. Zero/Zero is a zero-latency-trained policy evaluated without latency;
Zero/Real is the same policy evaluated in real time on the RTX 3090;
Target/Real is a policy trained in simulation with the
architecture-specific RTX 3090 profile and then evaluated in real time on
the RTX 3090. Training never uses the GPU's real-time loop; only the
evaluation does. Figure~\ref{fig:teaser} shows Zero/Real and
Target/Real as percentages of Zero/Zero.

\paragraph{Environment rate.} A latency in milliseconds becomes a frame delay
through the environment rate. Six tasks in Table~\ref{tab:benchmark-overview}
use one benchmark rate across architectures, and profile training improves all
18 of their task--architecture pairs. For Flappy Bird, AirRaid, and the four
MuJoCo tasks, whose native rates exceed VLA inference speed, we set each
architecture's control rate so that its mean RTX 3090 latency spans about one
decision step.
Appendix~\ref{sec:implementation-details} details the rates, decision strides,
and conversions (Table~\ref{tab:implementation-env-rates}). Fixed-delay sweeps
use each benchmark's standard rate. The game VLA policies in
Table~\ref{tab:benchmark-overview} additionally use an eight-step decision
history, so their zero-latency references differ from
Figure~\ref{fig:vla-degradation}.

On Flappy Bird, zero-latency-trained policies keep only 1--4\% of their return, while
profile-trained policies reach 84--97\%. The gain, averaged over the three
architectures, ranges from 16\% of the Zero/Zero return on Balance (simple) to 86\%
on Flappy Bird. Tasks with simple dynamics recover most: on Inverted
Pendulum, trained policies reach 59--100\%. Locomotion recovers least: on
Hopper, trained policies reach 76--426\%. On AirRaid, two of the three trained
policies even exceed their Zero/Zero reference.

\paragraph{How close does the VLA get to its teacher?}
Table~\ref{tab:teacher-vla-comparison} compares each teacher's return with
the corresponding VLA's. On Hopper, the teacher used for OpenVLA attains a return of 3,657.6,
while the VLA attains 3,400.2, or 93.0\% of the teacher reference. Thus, a low
VLA return can coexist with a much higher teacher return. The table flags
unequal episode limits; the appendix protocol notes describe other
evaluation differences that limit interpreting the ratio as learning fidelity.

\paragraph{Do general-purpose agents transfer to latency-constrained control?}
The VLA results above test adaptation through task-specific training. We next
ask a complementary question: how do general-purpose agents perform when
acting without such training in an environment that continues to evolve
while an action is pending? We evaluate GPT-6.1 Sol and GPT-6 Luna through
Codex, and Claude Opus 5.5 and Haiku 5.5 through Claude Code. The agents
select actions directly from observations under simulated delays sampled
from measured OpenVLA latency profiles (Table~\ref{tab:general-purpose-agents}).

Performance varies substantially across agents and tasks: for example,
GPT-6.1 Sol obtains 5.85k on Asterix, whereas GPT-6 Luna and Claude Haiku 5.5
obtain zero. These results probe zero-shot control under a shared delay
source; they do not isolate the effect of latency from task competence or
interface differences. Without a matched zero-delay baseline for each
agent, we cannot attribute low returns specifically to latency or conclude
that task-specific training is necessary.

\begin{table}[!ht]
\centering
\caption{\textbf{Zero-shot control under simulated latency varies across agents and tasks.} Four general-purpose agents act directly from observations without task-specific training. All use Low reasoning effort. Cells report mean episode return on each task\textquotesingle s native scale; k denotes thousands. Delays are sampled from measured OpenVLA latency profiles. These evaluations use simulated delays, rather than the agents\textquotesingle{} own inference times, and are not directly comparable to the hardware-timed VLA results in Table~\ref{tab:benchmark-overview}.}

\label{tab:general-purpose-agents}
\small
\setlength{\tabcolsep}{3pt}
\renewcommand{\arraystretch}{1.15}
\begin{tabularx}{\linewidth}{@{}l*{6}{>{\centering\arraybackslash}X}@{}}
\toprule
\multicolumn{7}{c}{\textbf{Games}} \\
\midrule
Agent & \shortstack{Demon\\Attack} & Asterix & Atlantis & AirRaid & \shortstack{Deadly\\Corridor} & \shortstack{Flappy\\Bird} \\
\midrule
GPT-6.1 Sol & 668.5 & 5.85k & 18.34k & 567.5 & 313.2 & 17.3 \\
GPT-6 Luna & 90.3 & 0.0 & 0.0 & 68.8 & 111.3 & 3.5 \\
Claude Opus 5.5 & 235.0 & 560.0 & 1.30k & 451.3 & 378.7 & 5.7 \\
Claude Haiku 5.5 & 82.3 & 0.0 & 100.0 & 0.0 & -44.2 & 5.1 \\
\bottomrule
\end{tabularx}
\par\vspace{4pt}
\begin{tabularx}{\linewidth}{@{}l*{6}{>{\centering\arraybackslash}X}@{}}
\toprule
\multicolumn{7}{c}{\textbf{Embodied control}} \\
\midrule
Agent & Ant & Hopper & \shortstack{Inverted\\Pendulum} & Walker2D & \shortstack{Balance\\(simple)} & \shortstack{Intercept\\GrabFast} \\
\midrule
GPT-6.1 Sol & -14.5 & 193.8 & 39.6 & 322.4 & 46.5 & 1.2 \\
GPT-6 Luna & 145.7 & 72.0 & 0.0 & 15.4 & 42.4 & 0.2 \\
Claude Opus 5.5 & 0.3 & 179.9 & 8.9 & 150.0 & 44.7 & 0.6 \\
Claude Haiku 5.5 & -203.1 & 98.6 & 0.0 & 33.3 & 44.7 & 0.3 \\
\bottomrule
\end{tabularx}
\par\vspace{4pt}
\end{table}

\subsection{Mean-Delay versus Profile Training}
\label{sec:mean-delay-training}

\textbf{Archived profile-trained policies have higher observed returns on three
of four tasks, while Flappy Bird returns are similar.}
We compare training at the fixed mean of a measured latency profile with
training under the full profile. Both conditions use OpenVLA H1, which
predicts one action per request, with one training seed and 5,000 updates.
The mean-trained policies are evaluated under the original RTX 3090 Temporal
profile replay and compared with archived profile-trained results.

Table~\ref{tab:mean-delay-training} reports raw episode returns and profile
gain relative to the mean-trained return. Profile-trained returns are 29.0\%
higher on Deadly Corridor and 27.5\% higher on Ant. The largest gap is on
Intercept, where return is 413.4\% higher and success is 51\% versus 9\%
on the same 100 environment seeds. On Flappy Bird, profile-trained return
is 2.9\% lower.

A fixed mean omits request-to-request delay variation and consecutive slow
requests present in a measured profile.

\paragraph{Comparison scope.} Inference-pool placement, evaluator versions,
or batching differ between the archived and mean-trained evaluations.
Ant compares 20 archived hardware-timed episodes with 100 profile-replay
episodes, and
its training global batch changes from 16 to 128. The return gaps cannot
be attributed solely to the training latency distribution.

\begin{table}[htbp]
\centering
\definecolor{profilegainup}{HTML}{B34A4A}
\definecolor{profilegaindown}{HTML}{2E7D59}
\definecolor{profilegainfill}{HTML}{F0EEF2}
\caption{Archived profile-trained policies have higher returns on Deadly Corridor, Ant, and Intercept Grab (Fast), while Flappy Bird returns are similar. Cells report raw mean episode return for single-seed OpenVLA H1 checkpoints (one action per request). Profile gain is $100(\bar R_{\mathrm{profile}}/\bar R_{\mathrm{mean}}-1)$ using unrounded means. Bold marks the higher return mean within each task; the gain row is shaded and bold. Red $\uparrow$ and green $\downarrow$ mark positive and negative gain. Evaluation protocols differ across conditions.}
\label{tab:mean-delay-training}
\small
\setlength{\tabcolsep}{3pt}
\renewcommand{\arraystretch}{1.15}
\begin{tabularx}{\linewidth}{@{}l*{4}{>{\centering\arraybackslash}X}@{}}
\toprule
 & \multicolumn{2}{c}{\textbf{Games}} & \multicolumn{2}{c}{\textbf{Embodied Control}} \\
\cmidrule(lr){2-3} \cmidrule(lr){4-5}
Task & Flappy Bird & Deadly Corridor & Ant & Intercept Grab (Fast) \\
\midrule
Mean-trained & $\mathbf{384.82}$ & $1620.80$ & $1453.84$ & $3.54$ \\
Profile-trained & $373.78$ & $\mathbf{2091.23}$ & $\mathbf{1853.33}$ & $\mathbf{18.20}$ \\
\midrule
\rowcolor{profilegainfill}
\textbf{Profile gain (\%)} & \textbf{-2.9\%}\,\textcolor{profilegaindown}{\ensuremath{\downarrow}} & \textbf{+29.0\%}\,\textcolor{profilegainup}{\ensuremath{\uparrow}} & \textbf{+27.5\%}\,\textcolor{profilegainup}{\ensuremath{\uparrow}} & \textbf{+413.4\%}\,\textcolor{profilegainup}{\ensuremath{\uparrow}} \\
\bottomrule
\end{tabularx}
\end{table}

\FloatBarrier

\subsection{Transfer Across Latency Is Asymmetric and Task-Dependent}
\label{sec:latency-robustness}

\begin{figure}[t]
    \centering
    \includegraphics[width=\linewidth]{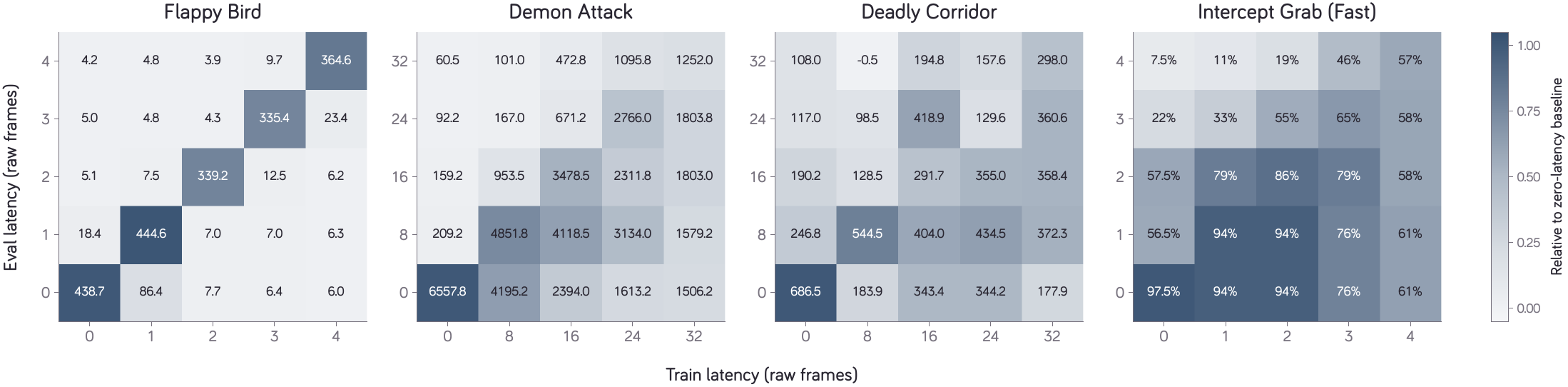}
    \input{figures/fig6_latency_robustness/fig_caption.tex}
    \label{fig:latency-robustness}
\end{figure}

In Demon Attack and Deadly Corridor, policies trained with longer delays transfer more
reliably to shorter delays than the reverse, whereas Flappy Bird policies
remain strongest near their training delay. We train one fixed-delay OpenVLA policy per
delay on Flappy Bird, Demon Attack, and Deadly Corridor, and evaluate every
policy at every delay (Figure~\ref{fig:latency-robustness}). Relative to
each task's zero-latency return, the cells where the training delay exceeds
the evaluation delay (below the diagonal) average 37\% on Demon Attack and
49\% on Deadly Corridor, while the cells above the diagonal average 6\% and
24\%. MIKASA, where chunked policies receive the committed action prefix,
shows the same pattern (77\% vs.\ 40\% of zero-latency success), although
its columns differ in checkpoint budget and evaluation episodes
(Appendix~\ref{sec:mikasa-fixed-latency-learning-curves}). Calling the
policy trained at the test delay the same-delay reference, on Demon Attack a
policy trained at 16 frames reaches 85\% of this reference at 8 frames,
whereas a policy trained at 8 frames reaches only 27\% of it at 16 frames.

A possible explanation is that long-delay training repeatedly exposes the
policy to observations whose actions take effect only after the scene has
changed; strategies learned from this experience may remain useful at
shorter delays, whereas short-delay training does not provide the reverse
exposure. Where no single delay transfers, as on Flappy Bird, the policy must
be trained across delays and told which one it faces
(\S\ref{sec:latency-information}).

\subsection{Transfer Across Tasks}
\label{sec:cross-task-evaluation}

\begin{figure}[htbp]
  \centering
  \includegraphics[width=\linewidth]{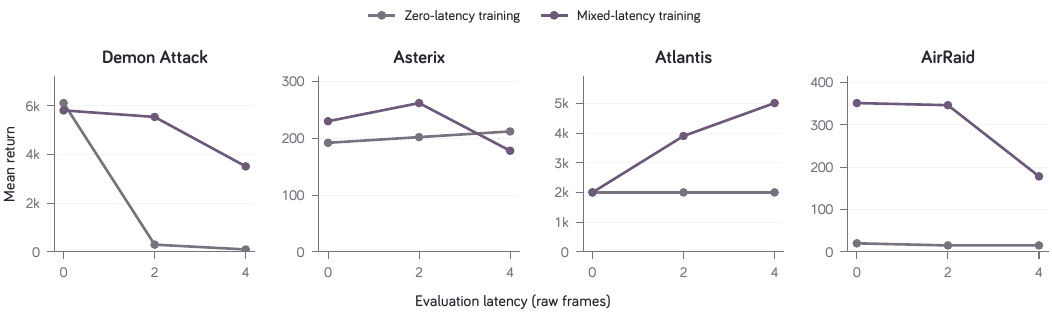}
  \input{figures/fig7_demon_mixed_cross_task/fig_caption.tex}
  \label{fig:cross-task-evaluation}
\end{figure}

\textbf{Mixed-latency training on Demon Attack achieves higher delayed returns
on Atlantis and AirRaid, while transfer to Asterix depends on the evaluation delay.}
Figure~\ref{fig:cross-task-evaluation} compares two policies trained on
Demon Attack, one at zero latency and one with mixed latencies. We evaluate
both on Demon Attack, Asterix, Atlantis, and AirRaid at fixed delays of
0, 2, and 4 raw frames. Each point is the mean episode return over
20 evaluation episodes.

At four frames, the mixed-latency policy attains returns of 5,010 versus 2,000 on
Atlantis and 178 versus 15 on AirRaid. On Asterix, the advantage reverses
between two and four frames. The mixed-latency policy attains returns of 262 versus 202
at two frames, but 178 versus 212 at four frames. On Demon Attack, the training task,
the four-frame return is 3,510 versus 96.

Higher delayed returns therefore extend to some companion tasks.
The Asterix reversal shows that the direction of transfer depends on
both the task and the evaluation delay.

\section{What Information Supports Latency Adaptation?}
\label{sec:temporal_context}

We test two sources of timing information: an explicit latency value tells the
policy how many frames its action will be delayed, while recent images show
how the scene changed during that delay. A single frame provides neither.

\begin{figure}[t]
\centering
\setlength{\abovecaptionskip}{5pt}
\includegraphics[width=0.92\linewidth]{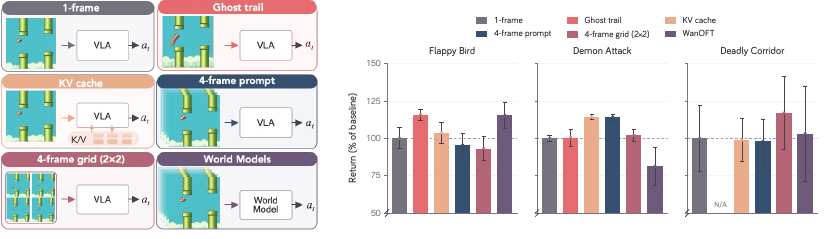}
\input{figures/fig8_memory_interfaces/fig_combined_caption.tex}
\label{fig:vla_memory_interfaces}
\end{figure}

\subsection{Textual Latency Signals}
\label{sec:latency-information}

\textbf{In the Flappy Bird mixed-latency experiment, the explicit latency value
separates success from failure.} Under different delays, the same frame can call
for different actions, because earlier actions will take effect at different
times. Without the delay value, the same input is therefore paired with
conflicting action labels. We call this ambiguity \emph{latency aliasing}.
We train two OpenVLA policies on Flappy Bird on the same mixed-latency data
with delays of 0 to 4 raw frames (30 Hz) and the same budget; only one prompt states the
delay. Across test delays of 0 to 4 frames, the policy with the latency value
reaches a mean return of 268--434, and the policy without it stays below 20
(Table~\ref{tab:latency-information-ablation}). The prompt supplies the delay
assigned to the evaluation condition; it does not predict the runtime of an
individual future hardware request. In \S\ref{sec:main-results}, each
task-specific policy keeps the latency value used during its training in the
prompt.

Demon Attack shows the same overall pattern in a higher-score Atari setting.
At post-training step 7{,}000, the mixed-latency policy with explicit latency
text reaches aggregate mean reward 5{,}437 versus 3{,}755 without the latency
text over the five evaluation delays. The prompt-aware policy is better at
latencies 0, 1, 2, and 4; latency 3 is effectively tied. Thus the latency
sentence is not only useful for the sparse Flappy Bird failure case, but also
improves a denser shooter task where the correct action depends on when the
chosen action will actually execute.

On MIKASA Intercept Grab, the mixed-latency policy with latency text also has
higher success at every evaluated delay: 30--50\%, compared with 5--40\%
without it. These rates use 20 evaluation episodes per delay, with a
50\,ms frame interval; an episode succeeds if the task succeeds at least once.

\begin{table}[t]
\centering
\definecolor{latencywith}{HTML}{F0EEF2}
\caption{\textbf{Explicit latency prompts improve performance across most delays.} Flappy Bird improves at all five delays; Demon Attack improves at four. Intercept Grab has higher success at all five delays. Flappy Bird and Demon Attack cells show mean return; Intercept Grab cells show success percentages. Each cell uses at least 20 evaluation episodes. Bold means and percentages exceed the corresponding No-row values.}
\label{tab:latency-information-ablation}
\scriptsize
\setlength{\tabcolsep}{2pt}
\renewcommand{\arraystretch}{1.2}
\begin{tabularx}{\linewidth}{lc*{5}{>{\centering\arraybackslash}X}}
\toprule
\multirow{2}{*}{Task} & \multirow{2}{*}{\shortstack{Latency\\in prompt}} & \multicolumn{5}{c}{Evaluation latency} \\
\cmidrule(lr){3-7}
 & & 0 & 1 & 2 & 3 & 4 \\
\midrule
\multirow{2}{*}{\shortstack[l]{Flappy\\Bird}} & \cellcolor{latencywith}Yes & \cellcolor{latencywith}\textbf{433.8} & \cellcolor{latencywith}\textbf{434.0} & \cellcolor{latencywith}\textbf{341.3} & \cellcolor{latencywith}\textbf{290.3} & \cellcolor{latencywith}\textbf{267.6}\\
 & No & 18.8 & 14.3 & 9.4 & 6.5 & 4.5\\
\midrule
\multirow{2}{*}{\shortstack[l]{Demon\\Attack}} & \cellcolor{latencywith}Yes & \cellcolor{latencywith}\textbf{7409.0} & \cellcolor{latencywith}\textbf{6558.0} & \cellcolor{latencywith}\textbf{5551.2} & \cellcolor{latencywith}4038.0 & \cellcolor{latencywith}\textbf{3630.0}\\
 & No & 3814.8 & 4392.5 & 4478.8 & 4091.2 & 1995.2\\
\bottomrule
\end{tabularx}
\end{table}

\subsection{Visual History}
\label{sec:vla_memory_interfaces}

\textbf{Recent frames help, but the best format depends on the task.} The
latency value states how long the delay is, not what happened during it.
We compare six inputs (Figure~\ref{fig:vla_memory_interfaces}): the current
frame; a \emph{ghost trail} that draws recent object positions on one image;
four recent frames shown separately or in a $2\times2$ grid; \emph{KV memory},
which caches keys and values from up to three earlier frames; and \emph{WanOFT},
a StarVLA implementation~\citep{community2026starvla} that processes five
ordered frames with a Wan2.2 backbone~\citep{wan2025} and an OFT action
head~\citep{kim2025fine}. WanOFT serves as a different-architecture reference.
We train and test with fixed 3-frame delays on Flappy Bird and 6-frame delays
on Demon Attack and Deadly Corridor
(Appendix Table~\ref{tab:vla-memory-comparison}).

No format is best everywhere. The ghost trail improves Flappy Bird return
by 16\% over the current frame but does not help on Demon Attack, where KV
memory gives the largest gain (14\%). On Deadly Corridor, the four-frame grid
is best. More frames are not necessarily better: WanOFT only matches the
ghost trail on Flappy Bird and does not improve over a single frame on Demon
Attack.

\paragraph{Describing latency is not acting under it.} In an exploratory study (Appendix~\ref{sec:astra}), GPT-6
Astra~\citep{openai2026gpt6astra} reviews a frozen OpenVLA's action chunks
under a known 100 ms delay on MIKASA Intercept Grab (Fast). Its assessments
track when each chunk will execute and sometimes predict a miss, yet we
observe few successful recoveries. Describing the delay alone did not yield
control under it.

\section{Related Work}
\label{sec:related-work}

\noindent\textbf{Measuring and replaying deployment conditions.}
Systems research replays recorded network traces to test web
applications~\citep{netravali2015mahimahi} and designs services for slow
requests, or tail latency~\citep{dean2013tail}. For agents, PEERNet profiles
sensing, networking, and inference in robots~\citep{narayanan2024peernet},
while VLA-Perf compares inference cost across hardware~\citep{jiang2026vlaperf}.
Real-time benchmarks map median inference time to a fixed
delay~\citep{thodoroff2022benchmarking}. ReflexBench advances manipulation
during inference~\citep{chen2026reflex}, while Bench2Drive-Robust evaluates
delayed driving~\citep{zhang2026bench2driverobust}. We fit a reusable profile,
including consecutive slow requests, and replay it for training and evaluation.

\noindent\textbf{Reducing and adapting to latency.}
Quantization~\citep{lin2023awq,xiao2023smoothquant} and speculative
decoding~\citep{leviathan2023speculative} shorten inference; VLA
caching~\citep{xu2025vlacache} and action chunking~\citep{chi2023diffusion}
amortize it; asynchronous execution overlaps inference with action delivery
or corrects stale chunks~\citep{pi2025rtc,black2025trainingtime,tang2025vlash,sendai2025a2c2}.
We study a complementary direction: estimating residual latency from measured
runs and adapting the VLA under replayed timing.

\noindent\textbf{Learning under delay.}
Delayed decision processes and real-time RL model stale observations and
actions~\citep{walsh2009time,travnik2018reactive,ramstedt2019realtime,ramstedt2020random}.
ARLI~\citep{zhu2026arli}, TIC-VLA~\citep{huang2026ticvla},
SmoothRL~\citep{gao2026smoothrl}, and training-time real-time
chunking~\citep{black2025trainingtime} train under fixed or hand-chosen random
delays; teacher distillation~\citep{xu2024rldg} and
DAgger~\citep{ross2011dagger} are standard for VLA learning. We retain this
recipe, derive delays from measured profiles, and study transfer across them.

\noindent\textbf{Representing time.}
Temporal VLAs and memory modules encode recent frames, action consequences,
or longer
context~\citep{jang2025contextvla,lian2026reflectivevla,ma2026foretimevla,shi2025memoryvla,li2026rememvla};
Appendix~\ref{sec:extended-related-work} discusses them further.

\section{Conclusion and Limitations}
\label{sec:conclusion}

Faster inference reduces but does not eliminate action latency. World-pausing
evaluation hides its cost: on a real GPU, most policies lose most of their
return. Accurate evaluation requires the
target deployment's latency profile because mean latency alone cannot reproduce
its performance. Training with a measured profile improves hardware-timed
performance, but transfer across delays remains asymmetric and task-dependent.
Inference acceleration and policy adaptation are complementary: one reduces
the delay, while the other prepares the agent to act under the remaining
latency.

Our study is limited to controlled-clock digital environments, which permit
reproducible timing but do not establish transfer to physical systems. Future
work should reach native control rates, validate profiles across more tasks
and deployment sessions, and combine latency-aware training with asynchronous
execution methods.

{
\small

}

\clearpage
\appendix
\section{Extended Related Work}
\label{sec:extended-related-work}

\subsection{Reducing and Compensating for Inference Latency}

\paragraph{Model lineages and faster inference.}
RT-1~\citep{brohan2022rt1} and RT-2~\citep{brohan2023rt2} established
large-scale language-conditioned robot policies, while
Octo~\citep{ghosh2024octo}, $\pi_0$~\citep{black2024pi0},
$\pi_{0.5}$~\citep{black2025pi05}, and GR00T N1~\citep{bjorck2025gr00tn1}
broadened the range of generalist action models.
The cited papers identify model families; the OpenVLA, $\pi_{0.5}$, and GR00T rows in our experiments use StarVLA~\citep{community2026starvla} with Qwen backbones and the checkpoints specified in Appendix~\ref{sec:implementation-details}, rather than the original papers' weights.
General inference methods reduce model-side compute through weight or activation quantization~\citep{frantar2022gptq,lin2023awq,xiao2023smoothquant} and speculative decoding for autoregressive generation~\citep{leviathan2023speculative}.
Adaptive computation varies how much work an input receives through recurrent
halting~\citep{graves2016adaptive}, early exits~\citep{teerapittayanon2016branchynet},
or dynamic routing~\citep{wang2018skipnet}.
Quantization, speculative decoding, and adaptive computation can change inference time, but do not specify what a policy should do when the environment advances during that time.

OpenVLA-OFT speeds action generation with parallel decoding and action
chunking~\citep{kim2025fine}; SmolVLA combines a smaller backbone with
asynchronous deployment~\citep{shukor2025smolvla}; and VLA-Cache reuses
visual-token representations~\citep{xu2025vlacache}.
ACT~\citep{zhao2023act} and Diffusion Policy~\citep{chi2023diffusion}
popularized predicting action sequences instead of a single action per inference call.
Chunking amortizes inference over several control steps, but the chunk must still be reconciled with observations and actions that change before the next result arrives.

\paragraph{Execution while a policy computes.}
Real-Time Chunking (RTC) inpaints actions already committed to execution when generating the next chunk~\citep{pi2025rtc}; training-time action conditioning learns this prefix continuation and avoids the inference-time inpainting step~\citep{black2025trainingtime}.
FutureRTC predicts the context at action execution~\citep{jiang2026futurertc},
whereas VLASH rolls the robot state forward from committed actions to align
new chunks with their future execution interval~\citep{tang2025vlash}.
DynamicVLA continuously streams recent predictions~\citep{xie2026dynamicvla},
and a comparison of asynchronous VLA methods evaluates how such choices
respond to increasing fixed control-step delays~\citep{agouzoul2026asynchronous}.
Timestamp-based scheduling can reject actions that are no longer feasible without changing policy weights~\citep{ruan2026latencyaware}.
A2C2 instead adds a fast correction head using a fresh
observation~\citep{sendai2025a2c2}; Real-Time EXPO-FT trains an edit policy
for asynchronously generated chunks~\citep{dong2026realtimeexpoft}; and
$\pi\mathrm{R}^{2}$ separates fresh proprioception from slower vision-language
features~\citep{park2026pir2}.
Our target-profile training fine-tunes VLA weights on trajectories collected under replayed device delays; the resulting policy needs no separate correction module at inference time.

\subsection{Training and Evaluating under Latency}

\paragraph{Delayed decisions and control.}
Delayed Markov decision processes~\citep{katsikopoulos2003markov} and
delayed-feedback planning~\citep{walsh2009time} make the age of observations
and actions part of the decision problem.
Reactive RL~\citep{travnik2018reactive} and real-time
RL~\citep{ramstedt2019realtime} explicitly account for computation while the
environment evolves.
DCAC handles random action and observation delays through off-policy value
estimation~\citep{ramstedt2020random}; other real-time RL work uses augmented
histories and temporal skip connections~\citep{chen2025handling}.
Model-based controllers~\citep{chen2020delay} and delay-robust
controllers~\citep{xia2025delay} likewise account for delayed transitions or actions.
ARLI fine-tunes a generalist flow policy through a lightweight steering policy that sees committed actions and an intermediate observation~\citep{zhu2026arli}.
TIC-VLA trains a navigation controller with delayed VLM features, explicit reasoning latency, and ego-motion~\citep{huang2026ticvla}.
SmoothRL models asynchronous action-chunk execution during online RL and propagates value gradients only through actions actually executed.
Its reported implementation uses a fixed latency budget, freezes the base policy, and trains an attached network in action space~\citep{gao2026smoothrl}.
Our study extends learning under delay to a fitted deployment profile: we use
the profile to collect delayed-control demonstrations and fine-tune VLA
weights, and separately evaluate transfer between fixed delays.

\paragraph{World-pausing and real-time benchmarks.}
Atari~\citep{bellemare2013arcade}, VizDoom~\citep{kempka2016vizdoom},
Procgen~\citep{cobbe2020procgen}, continuous-control~\citep{tassa2018dmcontrol},
navigation~\citep{savva2019habitat}, and
manipulation~\citep{gu2023maniskill} simulators support the usual
observation--action--step evaluation loop.
In that loop, the simulator waits for the policy's action before advancing, so the policy's inference time does not enter the environment clock.
Real-time protocols expose the difference: \citet{thodoroff2022benchmarking}
turn measured inference time into action delay; ReflexBench advances dynamic
manipulation during inference~\citep{chen2026reflex}; and Bench2Drive-Robust
evaluates delayed closed-loop driving~\citep{zhang2026bench2driverobust}.
We measure request-to-action timing on a target deployment configuration, then replay its variable delays in simulation while training and evaluating VLAs on other hardware.

\paragraph{Profiling device latency.}
PEERNet profiles sensor, network, and inference paths in networked robots~\citep{narayanan2024peernet}; VLA-Perf models inference cost across architectures and hardware~\citep{jiang2026vlaperf}.
Cross-platform measurements compare VLA latency, throughput, and task success on edge and data-center GPUs~\citep{taherin2025crossplatform}.
The vla.cpp runtime also reports heterogeneous-hardware latency, real-robot outcomes, and fixed delay injection~\citep{nguyen2026vlacpp}.
PEERNet, VLA-Perf, cross-platform measurements, and vla.cpp show why deployment timing must be measured. Our replay additionally preserves variation across requests, including consecutive slow requests and the time for which each inference process remains busy, so the same target profile can be evaluated on other training hardware.

\paragraph{Teacher transfer and simulation variation.}
RLDG uses specialist RL rollouts to fine-tune generalist
policies~\citep{xu2024rldg}, and HumanVLA transfers a privileged-state RL
teacher to a vision-language humanoid policy~\citep{xu2024humanvla}.
DAgger labels learner-visited states to reduce distribution
shift~\citep{ross2011dagger}; VLA-OPD similarly supervises student rollouts
with teacher action distributions~\citep{zhong2026vlaopd}.
For delayed students, the teacher's action must be learnable from information available when the student acts; a fresh execution-time state cannot simply be treated as a stale-observation label.
Domain randomization~\citep{tobin2017domain} and dynamics
randomization~\citep{peng2018simtoreal} expose simulated policies to variation before deployment.
Stochastic transition-delay sim2real work extends this idea to timing~\citep{sandha2021sim2real}.
Our profile replay can be viewed as temporal variation grounded in measured deployment requests rather than a hand-chosen delay range.

\subsection{Representing Time under Latency}

\paragraph{Temporal VLA policies and robot memory.}
Temporal VLAs encode changing scenes in different ways: ContextVLA compresses
multi-frame context~\citep{jang2025contextvla}, Reflective VLA incorporates
observed action consequences~\citep{lian2026reflectivevla}, and ForeTime-VLA
distills predictive features from a future-aware teacher into a causal history
model~\citep{ma2026foretimevla}.
MemoryVLA maintains perceptual and cognitive history~\citep{shi2025memoryvla},
ReMem-VLA uses recurrent queries at two timescales~\citep{li2026rememvla},
$\mu$VLA carries recurrent state across steps~\citep{cherepanov2026muvla}, and
NativeMEM compresses historical visual information into action-supervised
tokens~\citep{wang2026nativemem}.
The reported gains of temporal VLA methods do not by themselves establish robustness to a measured inference-to-action delay.

\paragraph{Streaming caches and latency cues.}
StreamingLLM retains initial attention-sink keys and values alongside a recent
window~\citep{xiao2023streamingllm}; LM-Infinite combines prefix retention
with bounded attention~\citep{han2023lminfinite}, while later analysis
investigates why attention sinks arise in language models~\citep{gu2024attentionsink}.
Streaming caches provide useful precedents for managing token history, though a language-model KV cache is not automatically a robot state estimator.
In our setting, a textual latency signal states the operating condition, whereas recent images provide evidence of scene dynamics.
We evaluate these two inputs separately under delayed action delivery and compare visual-history interfaces on the same control tasks.

\section{Notation and Formal Definitions}
\label{sec:notation}

We use $t$ for time in milliseconds, $k$ for an environment frame index,
and $i$ for an inference request that is accepted for processing. A prefix
$\Delta$ marks a duration or a number of delayed frames, so $\Delta t_i$
and $\Delta k_i$ are not timestamps or frame indices. The same conventions
apply to measurement and simulation. Event superscripts name the observation
(\(\mathrm{obs}\)), worker start (\(\mathrm{start}\)), action availability
(\(\mathrm{ready}\)), or first application (\(\mathrm{exec}\)).
The prime in $a'_i$ marks a predicted action; $a_k$ is the action applied
to the environment. For a chunk, $a'_{i,h}$ is the $h$-th predicted action,
with $h=1,\ldots,H$; this position is not an environment frame index.
When trainable parameters matter, we write the policy
$\pi$ as $\pi_\theta$.

\begin{table}[H]
\centering
\small
\renewcommand{\arraystretch}{1.12}
\begin{tabularx}{\textwidth}{@{}lXl@{}}
\toprule
Symbol & Meaning & Unit \\
\midrule
$t,\ k,\ i$ & Continuous time; environment frame index; inference request index & ms; frames; requests \\
$T_{\mathrm{frame}}$ & Duration of one benchmark environment frame & ms/frame \\
$f$ & Environment frame rate; $T_{\mathrm{frame}}=1000/f$ & frames/s \\
$t_i^{\mathrm{obs}},t_i^{\mathrm{start}},t_i^{\mathrm{ready}}$
  & Times when request $i$ is observed, starts inference, and returns its action & ms \\
$\Delta t_i$ & Observation-to-result action latency of request $i$ & ms \\
$\Delta t_i^{\mathrm{busy}}$ & Time the assigned model process spends serving request $i$ & ms \\
$\Delta k_i,\Delta k_i^{\mathrm{busy}}$ & Frame counts corresponding to action latency and process busy time & frames \\
$k_i^{\mathrm{obs}},k_i^{\mathrm{ready}},k_i^{\mathrm{exec}}$
  & Observation, availability, and first-application frame indices & frame index \\
$a'_i,\ a_k$ & Predicted action for request $i$; action applied at frame $k$ & task-specific \\
$a'_{i,h}$ & Action at position $h$ in the chunk predicted by request $i$ & task-specific \\
$o_k$ & Policy input associated with frame $k$ & task-specific \\
$\pi,\ \pi_\theta$ & Policy; same policy with explicit parameters $\theta$ & \\
$\pi_{\mathrm{ref}}$ & Reference policy used for return normalization & \\
$H$ & Number of actions predicted in one action chunk & actions \\
$C$ & Number of observation frames retained as visual history & frames \\
$K$ & Number of already committed actions supplied as an action prefix & actions \\
$K_e$ & Number of environment steps in episode $e$ & steps \\
$r_{e,k},R,R_e,\bar R$ & Step reward; random episode return; observed episode return; mean return & reward units \\
$N_{\mathrm{ep}}$ & Number of evaluation episodes & episodes \\
$L$ & Latency condition, such as a fixed delay or fitted profile & \\
$\mathcal P_{\mathrm{train}}$ & Distribution of training latency conditions & \\
$d,j,e,s$ & Deployment, inference process, episode, and measurement run identifiers & \\
$N_d$ & Number of valid profiling records for deployment $d$ & requests \\
$\widehat\mu_d,\widehat\sigma_d$ & Measured mean and standard deviation of action latency & ms \\
\bottomrule
\end{tabularx}
\caption{Symbols used for action timing, action chunks, returns, and latency
profiles. Time variables use milliseconds, while frame delays count benchmark
environment frames. Symbols for process busy time are needed only for
the concurrent-inference profiling protocol in
Appendix~\ref{sec:profiling-method-details}. When deployments are compared,
$f_d$ and $T_{\mathrm{frame},d}$ denote the frame rate and frame duration of
deployment $d$; the subscript is omitted within one setup.}
\end{table}

\subsection{Evaluation Metrics and Training Objective}
\label{sec:metric-definitions}

All returns below refer to one task. Let $L$ denote the latency condition:
a fixed delay or a fitted profile, with $L=0$ denoting world-pausing.
As defined in \S\ref{sec:device-temporal-profiling}, a profile $L$ supplies
action latencies across requests; a fixed delay is a deterministic special case.
The complete concurrent-inference profile also supplies process busy times
as specified in Appendix~\ref{sec:profiling-method-details}.
It names the complete timing condition; individual request delays remain
$\Delta t_i$ and $\Delta k_i$. Let $R(\pi;L)$ be the total reward of one
random episode under policy $\pi$ and condition $L$. For observed episode
$e$, let $K_e$ be its number of environment steps and $r_{e,k}$ its reward
at step $k$. The observed episode return and its mean over
$N_{\mathrm{ep}}$ evaluation episodes are
\begin{equation}
 R_e(\pi;L)=\sum_{k=0}^{K_e-1}r_{e,k},\qquad
 \bar R(\pi;L)=\frac{1}{N_{\mathrm{ep}}}
     \sum_{e=1}^{N_{\mathrm{ep}}}R_e(\pi;L).
 \label{eq:evaluation-return}
\end{equation}
The sum is undiscounted and ends at termination or the specified evaluation
limit. For example, two episode returns of 10 and 20 give $\bar R=15$.

Let $\pi_{\mathrm{ref}}$ be the reference policy for the same task and
architecture. The normalized metric in Eq.~\ref{eq:relative-return} is
\begin{equation}
 \operatorname{RelativeReturn}(\pi;L\mid\pi_{\mathrm{ref}})
 =100\,\frac{\bar R(\pi;L)}{\bar R(\pi_{\mathrm{ref}};0)},
 \qquad \bar R(\pi_{\mathrm{ref}};0)>0.
 \label{eq:return-retention}
\end{equation}
For a fixed-policy delay sweep, $\pi_{\mathrm{ref}}=\pi$, so this is the
percentage of that policy's zero-latency return retained under delay.
For the before/after-training comparison, $\pi_{\mathrm{ref}}$ is the
original zero-latency-trained policy in both cases; $\pi$ is either that
policy or the profile-trained policy. The denominator stays fixed.
For an illustrative reference return of 100, before/after returns of 20 and
120 give 20\% and 120\%, respectively. These percentages are not success
rates. Success rate instead counts successful episodes divided by the
number of evaluation episodes, multiplied by 100.

The task-level training objective is high expected episode return under
the chosen latency conditions:
\begin{equation}
 \max_\theta\ \mathbb E\!\left[R(\pi_\theta;L)\right],
 \qquad L\sim\mathcal P_{\mathrm{train}}.
 \label{eq:latency-aware-objective}
\end{equation}
Here $\theta$ denotes the policy parameters and
$\mathcal P_{\mathrm{train}}$ the distribution of training conditions.
The expectation also includes rollout randomness. A profile is one such
condition and can itself generate varying per-request delays. The recipe
in \S\ref{sec:training-recipe} trains the small teacher with reinforcement
learning and the VLA through distillation and DAgger.

\subsection{Timing and Action Scheduling}
\label{sec:action-scheduling}

\paragraph{Inference workers and capacity.}
\label{sec:inference-capacity}
An \emph{inference worker} is a process that handles one policy-inference
request at a time: it receives an observation, runs the model, and returns
a predicted action or chunk. Multiple workers can process different
requests in parallel. The historical calibration deployments use two GPUs
and two workers.
If all workers are occupied when an observation is scheduled, that request
is dropped. Only requests accepted by a worker receive an index $i$ in the equations.
We keep the observation schedule fixed within each comparison; capacity
drops can still reduce the number of observations processed by the policy.
The process busy time determines when a worker can accept another request.
These are execution details of the profiling and replay protocol, rather
than properties of action chunking itself. The exact timing measurements
are given in Appendix~\ref{sec:profiling-method-details}.

\paragraph{Fixed and varying delays.}
For a fixed delay, we omit the request index and write $\Delta t$ and
$\Delta k$. For a varying profile, we retain $i$. Equation~\ref{eq:latency-to-ticks}
converts milliseconds to frames by dividing by the frame duration and
rounding up. We write the frame duration as $T_{\mathrm{frame}}$ within one
setup and $T_{\mathrm{frame},d}$ when distinguishing deployments $d$.
At environment rate $f$ frames per second, $T_{\mathrm{frame}}=1000/f$ ms;
the deployment-specific version is $T_{\mathrm{frame},d}=1000/f_d$.
The superscript $\mathrm{busy}$ consistently marks the process busy time in
either unit, giving $\Delta t_i^{\mathrm{busy}}$ and
$\Delta k_i^{\mathrm{busy}}$. It does not denote an additional action delay.

\paragraph{Prediction and availability.}
Request $i$ observes frame $k_i^{\mathrm{obs}}$ and predicts
$a'_i=\pi(o_{k_i^{\mathrm{obs}}})$ in the single-action setting, where the input includes any configured
history or latency signal. Its result becomes available at
$k_i^{\mathrm{ready}}$ according to Eq.~\ref{eq:action-ready}.
For the single-action setting, let $k_i^{\mathrm{exec}}$ denote the frame
when this prediction is first applied. It does not describe when the
resulting physical motion finishes.

\paragraph{Ordered execution.}
Requests are numbered from $i=1$ and environment frames from $k=0$.
Only requests accepted by an inference worker receive an index.
Predictions are applied in request order, with at most one new prediction
applied per frame:
\begin{equation}
    k_i^{\mathrm{exec}}
    =\max\!\left(k_i^{\mathrm{ready}},k_{i-1}^{\mathrm{exec}}+1\right),
    \qquad k_0^{\mathrm{exec}}=-1.
    \label{eq:action-arrival}
\end{equation}
Thus readiness and first application can differ even when inference is
parallel. For illustration, worker A receives request 1 at frame 10 but
does not return its result until frame 14. Worker B receives request 2 at
frame 11 and returns its result at frame 13. Request 2 is ready first, but
the ordering rule waits for request 1: their actions are first applied at
frames 14 and 15, respectively. Request 2's action latency is two frames;
its additional two-frame wait after readiness is a scheduling delay.
The inference resources can be released when results arrive even though
those results are still waiting to be applied.

\paragraph{Action between predictions.}
For tasks that repeat the most recently applied action,
\begin{equation}
    a_k=a'_i
    \quad\text{for}\quad
    k_i^{\mathrm{exec}}\leq k<k_{i+1}^{\mathrm{exec}}.
    \label{eq:action-in-effect}
\end{equation}
The final prediction is held until episode termination. Tasks that use a
no-op between predictions follow that rule instead. Before the first
prediction, the environment uses its designated idle action. The rule is
fixed within each comparison. These equations describe one predicted
action per request; the chunked configurations and their execution
settings are documented in Appendix~\ref{sec:implementation-details}.

\paragraph{Frames, decisions, and chunks.}
A frame is one benchmark environment step, not a physics substep.
A decision step spans the interval between scheduled observations and may
contain several frames. For example, the Atari configurations with stride
four have four raw frames per decision step. We report decision-step
delays explicitly rather than using $\Delta k$ for a different unit.
Action-chunk length $H$ counts predicted actions; visual-history length
$C$ counts retained observation frames. For example, $H=8$ means predicting
eight actions per inference, while $C=8$ means retaining eight observation
frames. Neither is a delay or an episode length.

\section{Implementation Details}
\label{sec:implementation-details}

\newcommand{\implpath}[1]{\textnormal{\detokenize{#1}}}

This appendix reports the experimental settings used for the figures in the
paper.

\paragraph{Latency units and environment rates.}
Latency values denote action latency unless explicitly marked as
process busy time. For fixed-latency
experiments, a delay of $\Delta k$ raw frames corresponds to
$\Delta t=\Delta k\,T_{\mathrm{frame}}=1000\Delta k/f$ milliseconds at
environment rate $f$ frames per second. Flappy Bird runs at 10 Hz in the
eight-observation decision-history
results, so one raw frame is 100 ms; the earlier fixed-delay sweeps use 30 Hz,
or 33.33 ms per raw frame.
Demon Attack runs on raw Atari frames at 60 Hz while observations and actions
are emitted at 15 Hz with frameskip 4; the policy therefore makes one decision
every four raw frames, or every 66.67 ms. Deadly Corridor
runs at 35 raw FPS with 8.75 Hz observation and action updates, so the policy
again makes one decision every four raw frames, or every 114.29 ms. Asterix
and Atlantis use the same 60 Hz raw rate and 15 Hz policy decision rate as
Demon Attack. MIKASA Intercept Grab (Fast)~\citep{cherepanov2026mikasa} is evaluated at
20 Hz, and HumanoidBench Balance (simple) at 50 Hz in the plotted profile
experiments. Some Atari and VizDoom configurations specify latency in policy
steps; we convert these to raw frames using the frameskip above.

\begin{table}[H]
\centering
\small
\setlength{\tabcolsep}{4pt}
\caption{Environment rates and decision strides determine how a delay in raw
frames maps to policy decisions and wall-clock time. Environment rate is the
benchmark stepping rate, not the physics substep rate. Policy rate is the
frequency at which the policy receives an observation and can issue a new
action. Decision stride is the number of raw environment frames between these
policy calls. Model-dependent entries are listed in OpenVLA / GR00T /
$\pi_{0.5}$ order for the profile-trained evaluation condition.}
\label{tab:implementation-env-rates}
\begin{tabularx}{\textwidth}{@{}Xccc@{}}
\toprule
Environment & Environment rate (FPS) & Policy rate (Hz) & Decision stride \\
\midrule
Flappy Bird (fixed-delay sweeps) & 30 & 30 & 1 frame \\
Flappy Bird (Table~\ref{tab:benchmark-overview}) & 10 & 10 & 1 frame \\
Demon Attack & 60 & 15 & 4 raw frames \\
Deadly Corridor & 35 & 8.75 & 4 raw frames \\
Asterix / Atlantis & 60 & 15 & 4 raw frames \\
MIKASA Intercept Grab (Fast) & 20 & 20 & 1 raw frame \\
HumanoidBench Balance (simple) & 50 & 50 & 1 raw frame \\
\midrule
Inverted Pendulum & 10 / 5 / 5 & 10 / 5 / 5 & 1 frame \\
AirRaid & 50 / 50 / 10 & 12.5 / 12.5 / 2.5 & 4 frames \\
Ant & 10 / 5 / 5 & 10 / 5 / 5 & 1 frame \\
Hopper & 10 / 5 / 5 & 10 / 5 / 5 & 1 frame \\
Walker2D & 10 / 5 / 5 & 10 / 5 / 5 & 1 frame \\
\bottomrule
\end{tabularx}
\par\smallskip
\begin{minipage}{\textwidth}
\footnotesize
The Gymnasium rates are configured rates from the results record. The archived WanOFT MIKASA H1 result
uses 10/10 Hz; the OpenVLA / $\pi_{0.5}$ / GR00T MIKASA results use 20/20 Hz as listed above.
\end{minipage}
\end{table}

\paragraph{VLA model families.}
OpenVLA denotes the StarVLA QwenOFT implementation initialized from
\implpath{StarVLA/Qwen3VL-OFT-Bridge-RT-1} at
\implpath{checkpoints/steps_5000_pytorch_model.pt}. The base vision-language
model (VLM) is
\implpath{StarVLA/Qwen3-VL-4B-Instruct-Action}.  Unless overridden, OpenVLA uses
AdamW with learning rates $2\cdot10^{-5}$ for the base model,
$10^{-5}$ for the Qwen-VL interface, and $10^{-4}$ for the action model,
FlashAttention 2, gradient checkpointing, image size 224, and an effective
batch size of 128.  The standard RL-games SFT configuration sets per-device batch size
32 and gradient accumulation 4 on one process.  Deadly Corridor uses the
multibinary seven-action layout and binary cross-entropy (BCE) loss in the
corresponding configuration.

The $\pi_{0.5}$ rows use the QwenPI v3 framework initialized from
\implpath{StarVLA/Qwen3VL-PI_v3-Bridge-RT_1} at step 50,000, with a LayerwiseFM
action model, horizon 16, two repeated diffusion steps, four inference
timesteps, and learning rates $5\cdot10^{-6}$ for both base and action modules.
The GR00T rows use \implpath{StarVLA/Qwen3VL-GR00T-Bridge-RT-1} at step 20,000,
a diffusion-transformer (DiT-B) action model with horizon 8, four inference timesteps, and default
learning rates $2\cdot10^{-6}$; the Demon Attack GR00T run used an explicit
lower-learning-rate configuration with $10^{-6}$ for the base/interface and $10^{-5}$ for the
action model.  WanOFT uses the \implpath{Wan-AI/Wan2.2-TI2V-5B-Diffusers} world
model initialized from \implpath{StarVLA/WM4A-Wan2d2-OFT-LIBERO-4in1} at step
60,000, scaled dot-product attention (SDPA), an action-query multilayer
perceptron (MLP) head, ordered context windows, and
learning rates $2.5\cdot10^{-5}$ for the base, $10^{-5}$ for the interface, and
$10^{-4}$ for the action model and action-query projector.

\paragraph{Zero-latency degradation.}
Figures~\ref{fig:vla-degradation} and~\ref{fig:latency-robustness} use the
StarVLA/LatencyBench convention above.  Figure~\ref{fig:latency-robustness}
trains OpenVLA fixed-latency specialists.  Flappy Bird uses five fixed training
latencies 0--4, 200 episodes per latency, seed 42, 5,000 optimizer steps, and
post-training evaluation at latencies 0--4 for at least 20 episodes and a
3,600-step cap.  Demon Attack trains specialists at source settings
0, 2, 4, 6, and 8 policy steps, plotted as 0, 8, 16, 24, and 32 raw
frames.  Each Demon Attack specialist uses 200 training episodes and a final
step-7,000 checkpoint; evaluation uses at least 20 episodes per cell and a 14,400 raw
frame cap, equivalent to 3,600 decisions.  Deadly Corridor uses the same
0/2/4/6/8 decision-interval grid, plotted as 0/8/16/24/32 raw frames; each
specialist uses 1,000 training episodes and the step-500 checkpoint.  These
train--evaluation grids use one training seed per cell and at least 20
evaluation episodes per cell. Because each cell has one training seed, the
reported variation comes from evaluation episodes and does not measure
variation across training runs.

Figure~\ref{fig:vla-degradation} additionally compares OpenVLA,
$\pi_{0.5}$, and GR00T zero-latency-trained policies on Flappy Bird, Demon Attack,
Deadly Corridor, and MIKASA Intercept Grab (Fast).  The Flappy and Demon VLA
runs use 200-episode zero-latency datasets; Deadly Corridor uses 1,000
episodes. The following checkpoints are used for evaluation:
Flappy $\pi_{0.5}$ at step 5,000, Flappy GR00T at step 3,000, Demon
$\pi_{0.5}$ and GR00T at step 5,000, and Deadly Corridor OpenVLA,
$\pi_{0.5}$, and GR00T at step 500.  The MIKASA panel evaluates OpenVLA,
$\pi_{0.5}$, and GR00T H1/H8 checkpoints for at least 20 episodes at fixed delays
0--4 in the 20 Hz environment. $\pi_{0.5}$ H1 uses an isolated inference
config with \implpath{interleave_self_attention: false} to match its trained action
architecture, without changing weights. The game evaluation JSON files retained for
Figure~\ref{fig:vla-degradation} report at least 20 episodes per latency condition.

\paragraph{Profiling and timing calibration.}
The calibration compares simulated timing with measured inference on real
hardware while both use digital task environments.
The historical calibration and Figure~\ref{fig:profiling-structure}
use an OpenVLA Flappy Bird policy trained at a
fixed two-frame delay.  The real deployments run a warmed runtime with two
GPUs and two inference workers.  The profiled quantity is a composed
action latency: observation capture, inter-process communication
(IPC), worker-side preprocessing,
CUDA-synchronized policy inference, action decoding, and result delivery until
the action is available to the scheduler.  Environment stepping after action
arrival is not part of the profiled latency.
The historical calibration evaluates the same policy on five
complete deployment instances: RTX 3090, RTX 4090, RTX 5090, L40S, and A100
SXM4 80GB.  Each instance is calibrated to a frame rate that maps its measured
latency profile to the two-frame training condition while satisfying the
80\% two-worker utilization cap.  The calibrated rates are 22, 24, 30, 38,
and 23 FPS, respectively; the full hardware, driver, CUDA/PyTorch/Triton, RAM,
power, NUMA, and latency-sample inventory is reported in
Tables~\ref{tab:sim2real-hardware}--\ref{tab:sim2real-runtime}. Fixed and Normal set process busy time equal to the
rounded action latency; IID and Temporal sample both action latency
and process busy time and therefore reproduce when each of the two processes
can accept another request.

The held-out comparison in Figure~\ref{fig:sim2real-method-calibration}
uses OpenVLA and GR00T with one inference worker per logical run, 25 fitting
runs, and 25 validation runs. Its split, clocks, seed pairing, and
normalization are specified in Appendix~\ref{sec:sim2real-heldout}.

\paragraph{Latency-aware and mixed-latency VLA training.}
The OpenVLA mixed-latency and prompt-ablation runs use the same QwenOFT/Bridge
initialization and optimizer settings as the fixed-latency runs.  The Flappy
latency-information ablation in Table~\ref{tab:latency-information-ablation}
trains two policies on latencies $\{0,1,2,3,4\}$ with 40 episodes per latency
(200 total), 5,000 optimizer steps, seed 42, batch 32, gradient accumulation 4,
and post-training fixed-latency evaluation at 0--4 for at least 20 episodes per delay
with a 3,600-step cap.  The two variants differ only in whether the training and
evaluation prompts include the explicit latency suffix: the \emph{With latency text} variant
uses the normal mixed-latency prompt, while the \emph{Without latency text} variant does not have any latency information in the prompt.


\paragraph{Prompt templates.}
For the RL-game VLA experiments, each policy query consists of the visual
observation input and one natural-language task prompt.

The \emph{With latency text} condition uses the task prompt plus an explicit latency
sentence.  The \emph{Without latency text} ablation removes the latency information by
splitting the prompt at the exact marker
\textnormal{\detokenize{ Current action latency is }} and keeping only the prefix.
For example, the Flappy Bird prompt in the \emph{Without latency text} condition is
``You are playing Flappy Bird. Pass through the pipe gaps and stay alive.
Choose the action: NOOP, FLAP.''  The prompt in the \emph{With latency text} condition appends the latency
sentence shown in Table~\ref{tab:prompt-templates}.  The prompt templates
cover latencies
$\{0,1,2,3,4,5,6,7,8,9,10,15,20,25,30\}$ in the relevant latency unit, with
raw-frame and millisecond values filled in for each entry.

\begin{table}[t]
\centering
\small
\caption{Task prompts specify the instructions and available actions for the
RL-game VLA evaluator. The middle column gives
the task instruction. In the \emph{With latency text} condition, the evaluator appends
``Current action latency is \(\Delta k\) raw frames (\(\Delta t\) ms). The
environment runs at \(f_{\mathrm{env}}\) FPS and observations are emitted at
\(f_{\mathrm{obs}}\) FPS. Choose the best next action.'' The final column gives
the environment and observation rates substituted into that sentence.}
\label{tab:prompt-templates}
\begin{tabularx}{\linewidth}{@{}p{0.18\linewidth}X p{0.18\linewidth}@{}}
\toprule
Task & Task prompt prefix & Rates \\
\midrule
Flappy Bird &
You are playing Flappy Bird. Pass through the pipe gaps and stay alive. Choose
the action: NOOP, FLAP. &
\(f_{\mathrm{env}}=30\), \(f_{\mathrm{obs}}=30\) \\
\addlinespace
Demon Attack &
You are playing Demon Attack from a single game image. Choose exactly one
action from: NOOP, FIRE, RIGHT, LEFT, RIGHTFIRE, LEFTFIRE. Survive, avoid enemy
fire, and shoot enemies to maximize score. &
\(f_{\mathrm{env}}=60\), \(f_{\mathrm{obs}}=15\) \\
\addlinespace
Deadly Corridor &
You are playing Deadly Corridor in VizDoom. Your goal is to survive the
corridor, fight enemies, and reach the green armor vest at the far end. The
available actions are: MOVE\_FORWARD, MOVE\_BACKWARD, MOVE\_LEFT, MOVE\_RIGHT,
TURN\_LEFT, TURN\_RIGHT, and ATTACK. Choose the best next action from the current
visual observation. &
\(f_{\mathrm{env}}=35\), \(f_{\mathrm{obs}}=8.75\) \\
\addlinespace
Asterix &
Collect useful objects and avoid lyres. Choose exactly one action from: noop,
up, right, left, down, upright, upleft, downright, downleft. &
\(f_{\mathrm{env}}=60\), \(f_{\mathrm{obs}}=15\) \\
\addlinespace
Atlantis &
Defend Atlantis by firing at descending enemies. Choose exactly one action
from: noop, fire, rightfire, leftfire. &
\(f_{\mathrm{env}}=60\), \(f_{\mathrm{obs}}=15\) \\
\bottomrule
\end{tabularx}
\end{table}

\paragraph{Memory interfaces.}
Figure~\ref{fig:vla_memory_interfaces} compares temporal input interfaces under
matched fixed-delay conditions.  The OpenVLA rows use checkpoint 4,000 and are
evaluated with the standalone LatencyBench evaluator for at least 20 episodes per cell.
Flappy Bird uses latency 3 raw frames and a 3,600 raw-frame horizon; Demon
Attack uses latency 6 raw frames and a 14,400 raw-frame horizon; Deadly
Corridor uses latency 6 raw frames and a 3,600 raw-frame horizon.  The four
standard OpenVLA methods are single-frame input, four-frame prompt, four-frame
$2\times2$ grid, and packed streaming key-value (KV) memory.
In KV training, \emph{replay} means processing a saved observation sequence
to reconstruct its attention history during supervised updates. Serial
replay processes its frames sequentially; packed replay processes the
sequence jointly with the same causal attention window. This differs from
latency-profile replay, which samples timing for new task interactions.
Their training configurations use
DeepSpeed ZeRO-2 with two processes and save safetensors checkpoints.  The
single-frame and grid variants use effective batch 128; the prompt variant
uses 128 four-image prompts; the packed and serial KV variants use 32 eight-step
rollouts per optimizer step, i.e., 256 per-frame action labels.  KV inference
encodes only the newest frame and reuses a four-frame per-environment cache
reset at episode boundaries.  Packed KV replay uses FlexAttention and full
temporal backpropagation; the serial KV implementation has the same inference
cache but detaches cached states during training.

The ghost-trail rows are trained from regenerated teacher datasets that overlay
motion history into a single image.  The Flappy Bird and Demon Attack
ghost-trail datasets replay the same fixed-latency teacher episodes as the
memory-rollout datasets, with 15-frame histories;
Flappy uses latency 3 and Demon Attack uses latency 6.  The WanOFT rows in the
memory table use separate WanOFT checkpoints with ordered five-frame context.
Their raw-frame latencies are 3 for Flappy Bird and 6 for Demon Attack and
Deadly Corridor, corresponding to 100.0 ms, 100.0 ms, and 171.43 ms,
respectively.  WanOFT memory-table evaluations use at least 20 episodes and are
merged with the OpenVLA table only after recomputing the same
Student-$t$ interval convention.

The WanOFT Flappy latency-transfer grid in
Figure~\ref{fig:wanoft_latency_grid} trains five separate context-5 policies at
fixed latencies 0--4.  Each policy uses 200 episodes, seed 42, 2,000 optimizer
steps, per-device batch size 4, gradient accumulation 32, effective batch 128,
current-action cross-entropy, and five ordered frames at offsets
$[-4,-3,-2,-1,0]$.  Evaluation uses the same 0--4 fixed-latency grid, at least
20 episodes per cell, and a 3,600-step cap.

\paragraph{MIKASA fixed-latency grid snapshot.}
The MIKASA panel of Figure~\ref{fig:latency-robustness} uses the reported
naive H8 train-zero column (seven-dimensional proprioception, the robot's
measured internal state; DAgger step 5,000; 200 held-out
episodes, seeds 4242424242--4242424441). Its four fixed-delay columns use
OpenVLA H8 with a 63D state: seven proprioceptive values and eight slots for seven-dimensional
actions aligned to the observation time. Let $K$ be the number of committed
actions in the prefix. For a policy trained at delay
$\Delta k_{\mathrm{train}}$, $K=\Delta k_{\mathrm{train}}$ because this task
uses one control step per raw frame. The first $K$ slots contain those
committed actions; the remaining slots are
zero, and all prefix inputs use fixed $[-1,1]$ bounds. Every conditioned
column uses SFT step 5,000 followed by DAgger step 3,500, with 100 development
episodes per cell and seeds 4242424442--4242424541. These are fixed-step
snapshots, not independently selected best checkpoints or held-out final
results. Evaluation uses 20/20Hz, 60 transitions, 10 parallel environments and
inference batch 8; prefix length stays fixed while eval latency varies.

\begin{figure}[tbp]
    \centering
    \includegraphics[width=\linewidth]{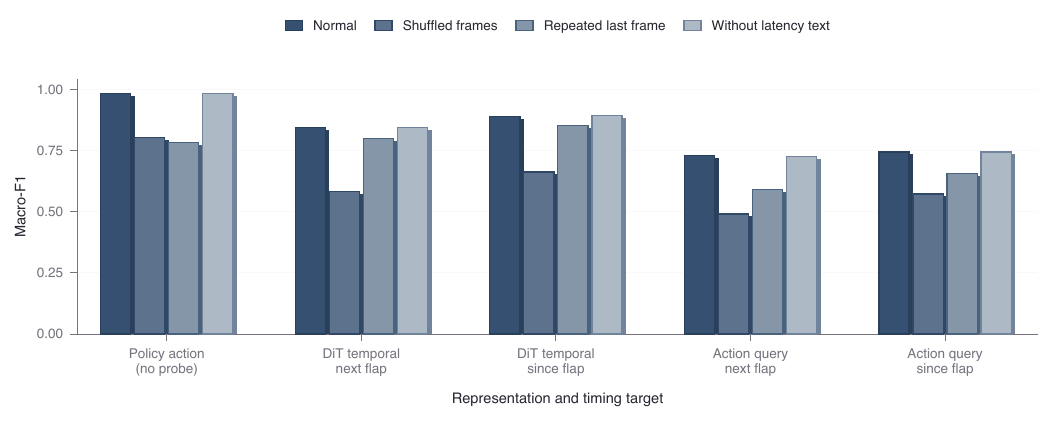}
    \input{figures/fig15_wanoft_timing_controls/fig_caption.tex}
    \label{fig:wanoft_timing_controls}
\end{figure}

\begin{figure}[tbp]
    \centering
    \includegraphics[width=\linewidth]{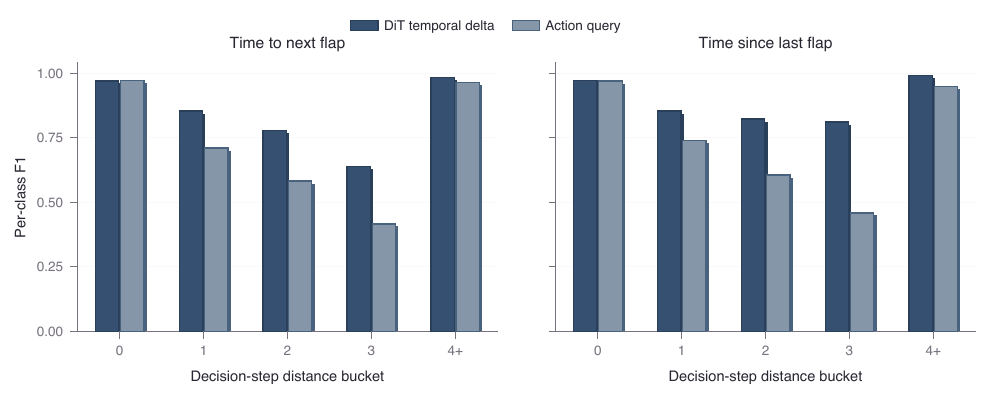}
    \input{figures/fig16_wanoft_timing_buckets/fig_caption.tex}
    \label{fig:wanoft_timing_buckets}
\end{figure}

\paragraph{WanOFT timing probes.}
Figures~\ref{fig:wanoft_timing_controls} and
\ref{fig:wanoft_timing_buckets} probe frozen Flappy Bird WanOFT
representations at fixed latency 2. A \emph{linear probe} is a classifier
trained on frozen model features to predict a label, here the action or its
timing; the VLA weights remain fixed. The pre-SFT checkpoint is the official
LIBERO WanOFT step-60,000 initialization; the post-SFT checkpoint is the
Flappy context-5 WanOFT step-2,000 policy.  The probe data consist of five
training episodes (9,112 decision frames) and two disjoint validation episodes
(7,200 decision frames), selected with episode seed 3047.  Each probe is an
independent linear classifier trained for 50 epochs with AdamW, batch size 512,
learning rate $10^{-3}$, weight decay $10^{-4}$, class-weighted cross-entropy,
and probe seed 12109. The input-control seed is 6201 and the
variational-autoencoder (VAE) seed is 9109.
The reported controls retrain the probe under ordered context, shuffled frame
order, repeated-current-frame context, or the \emph{Without latency text} condition; they do
not evaluate a single probe under distribution shift.

\paragraph{Small-policy sweeps.}
Appendix Figures~\ref{fig:jitter-robustness},
\ref{fig:observation_stride_uncapped}, and
\ref{fig:small_model_context_window_uncapped} use our benchmark codebase's
Sample Factory asynchronous proximal policy optimization (APPO) backend,
not VLA SFT. The base configs train for 25M
environment steps. Training or rollout workers below collect task
trajectories; inference workers in the profiling protocol instead serve
model requests and determine simulated inference capacity.
Flappy Bird uses CUDA sampling/rendering, two workers,
128 environments per worker, rollout 128, batch size 4096, eight epochs, eight
batches per epoch, learning rate $2.5\cdot10^{-4}$, and non-recurrent APPO.
Demon Attack uses the GPU Atari backend at 60 raw FPS and 15 observation FPS,
one worker with 512 environments, rollout 64, recurrence 32, batch size 1024,
two epochs, eight batches per epoch, learning rate $3.03\cdot10^{-4}$, and raw
reward evaluation.  Deadly Corridor uses the VizDoom backend at 35 raw FPS and
8.75 observation FPS, 32 workers with four environments each, rollout and
recurrence 128, batch size 1024, two epochs, two batches per epoch, learning
rate $10^{-4}$, a gated recurrent unit (GRU) of size 512, and raw reward evaluation.

The jitter-robustness sweep uses three seeds per environment.  Flappy Bird uses
seeds 911, 922, and 933 with fixed latencies 1, 2, 3, Normal$(2,1)$ clipped to
$[0,4]$, Uniform$(1,3)$, and two mixed rows.  Demon Attack and Deadly Corridor
use seeds 0, 42, and 114514 with fixed latencies 2, 4, 6, Normal$(4,1)$ clipped
to $[0,15]$, Uniform$(2,6)$, and the corresponding mixed rows.  Evaluation uses
at least 20 episodes for Flappy Bird, Demon Attack, and Deadly Corridor
in the source configs, and the reported summaries retain the finest
available statistical unit.  The observation-stride and context-window sweeps
use seeds 10--14 and at least 20 evaluation episodes per seed.  Observation-stride
sweeps evaluate Flappy strides 1--5, Demon Attack strides 2--10 in the extended
setting, and Deadly Corridor strides 1--6.  Context-window sweeps vary stacked
frames: Flappy 1--8 in the extended setting, Demon Attack 4--12 in the extended
setting, and Deadly Corridor $\{1,2,4,6,8,10,12,14,16\}$.  Extended horizons are
36,000 steps for Flappy Bird and Demon Attack and 30,000 steps for Deadly
Corridor; the capped variants use 3,600 steps for Flappy Bird and Demon Attack.

\paragraph{Cross-task summary.}
The VLA results in Figures~\ref{fig:teaser} and~\ref{fig:training-results-overview}
and Table~\ref{tab:benchmark-overview} combine several sources. In all of them,
Zero/Real and Target/Real are evaluated in real time on an RTX 3090;
Target training uses the architecture-specific RTX 3090 profile in
simulation. Both figures normalize each real-time return by its
task/architecture zero-latency mean;
Figure~\ref{fig:teaser} shows 12 tasks in a radar chart, while
Figure~\ref{fig:training-results-overview} shows the same tasks as bars.
Both show the three architectures separately. The table reports raw mean returns. The MIKASA column
uses H8 DAgger best checkpoints, 200 held-out episodes, and 20 Hz evaluation.
HumanoidBench Balance (simple) uses 64 held-out seeds, 50 Hz
observation/control, capacity 1, a 1,000-frame cap, inference seed 941731,
inference batch 8, and 16 rollout workers.  The OpenVLA Balance (simple) policy uses H8,
while $\pi_{0.5}$ and GR00T use H16. The Flappy Bird, Demon Attack, and Deadly Corridor
columns use separately trained zero-latency-trained and profile-trained H1 policies with eight-observation
binary decision history. Each of the 18 checkpoints completed 5,000 updates.
All three evaluation conditions use the same 100 seeds (1,000,000--1,000,099),
32 parallel environments, worker capacity 1, and game-specific raw-frame caps
of 3,600 / 7,200 / 3,600. Environment/observation rates are 10/10, 60/15,
and 35/8.75 Hz, respectively. Each architecture's profile-trained policy is
trained with its own RTX 3090 temporal profile; Deadly Corridor uses the
corrected training-matched 160$\times$120 HUD rendering protocol.

\paragraph{Compute}
The supervised VLA training runs were carried out on NVIDIA H100 and NVIDIA RTX 6000-class GPUs, depending on allocation availability.  We report optimizer steps, episode counts, batch sizes, and evaluation budgets as the main reproducibility units throughout this appendix, rather than normalizing result by a single wall-clock budget.  The historical timing-calibration experiments use complete two-GPU, two-worker deployments and record GPU model, VRAM, power limits, CPU topology, host-visible RAM, software stack, calibrated environment rate, and the number of accepted latency samples in Tables~\ref{tab:sim2real-hardware}--\ref{tab:sim2real-runtime}.

\section{Profile Sampling and Concurrent Inference}
\label{sec:profiling-method-details}

This appendix specifies the timing model needed to reproduce the
multi-worker profile experiments. These details determine whether a request
can be processed and when its action becomes available; they are not part of
the policy-adaptation objective. We retain the operational definitions and
fitted state transitions here. Quantile-table construction and numerical
edge handling are implementation details and do not change the definitions
summarized below.

\paragraph{Action latency and process busy time.}
Appendix~\ref{sec:inference-capacity} defines an inference worker as a process
that serves one request at a time. For request $i$ accepted by a worker, let
$t_i^{\mathrm{obs}}$ be the observation time, $t_i^{\mathrm{start}}$ the time
at which its worker starts serving it, and $t_i^{\mathrm{ready}}$ the time at
which the inference parent receives the predicted action or chunk. We record
two overlapping durations:
\begin{equation}
 \Delta t_i=t_i^{\mathrm{ready}}-t_i^{\mathrm{obs}},\qquad
 \Delta t_i^{\mathrm{busy}}
   =t_i^{\mathrm{ready}}-t_i^{\mathrm{start}}.
 \label{eq:appendix-profile-times}
\end{equation}
The action latency $\Delta t_i$ determines action readiness. The process busy
time $\Delta t_i^{\mathrm{busy}}$ determines when the worker can accept
another request. The two intervals overlap and must not be added. For
example, if an observation arrives at 500 ms, its worker starts at 510 ms,
and the result arrives at 650 ms, then action latency is 150 ms and process
busy time is 140 ms.

For deployment $d$, the fitted records are
\begin{equation}
 \mathcal D_d=
 \{(\Delta t_i,\Delta t_i^{\mathrm{busy}},j_i,e_i,s_i)\}_{i=1}^{N_d},
 \label{eq:profile-records}
\end{equation}
where $j_i$, $e_i$, and $s_i$ identify the worker, episode, and measurement
run. Records retain their order within each run. A scheduled request is
accepted only when a worker is available; otherwise it is dropped. Dropped
requests remain in the raw attempt trace for capacity accounting but do not
enter a latency distribution. The historical calibration deployments use
two GPUs and two workers.

\paragraph{Fixed and Normal profiles.}
Let $\widehat\mu_d$ and $\widehat\sigma_d$ be the mean and population standard
deviation of action latency over accepted records. Fixed assigns every
request the measured mean,
\begin{equation}
 \Delta t_i=\widehat\mu_d.
 \label{eq:fixed-profile}
\end{equation}
Normal draws requests independently and clips negative durations:
\begin{equation}
 x_i\overset{\mathrm{iid}}{\sim}
 \mathcal N(\widehat\mu_d,\widehat\sigma_d^2),\qquad
 \Delta t_i=\max(0,x_i).
 \label{eq:normal-profile}
\end{equation}
Both methods use the rounded action latency as the process busy time. They
therefore model capacity with one duration rather than fitting action latency
and process busy time separately.

\paragraph{IID profile.}
IID fits a worker-specific empirical joint distribution of action latency
and process busy time, denoted $\widehat F_{d,j}^{\mathrm{all}}$, and draws
\begin{equation}
 (\Delta t_i,\Delta t_i^{\mathrm{busy}})
 \sim\widehat F_{d,j_i}^{\mathrm{all}}.
 \label{eq:iid-profile}
\end{equation}
Draws are independent across requests. Within one request, the two durations
are sampled jointly using empirical inverse CDFs and their measured
worker-specific rank correlation. Thus IID preserves the fitted marginal
shapes and within-request dependence while removing dependence between
consecutive requests.

\paragraph{Temporal profile.}
Temporal retains the same concurrent-inference interface but adds normal and
slow periods. A slow period is a sequence of requests during which one or
more inference processes repeatedly remain busy for a long time. For worker $j$,
the slow threshold is
\begin{equation}
 \Delta t_{d,j}^{\mathrm{thr}}
 =1.25\min_{(s,e)}
 \operatorname{median}
 \{\Delta t_i^{\mathrm{busy}}:i\in\mathcal D_{d,s,e,j}\}.
 \label{eq:appendix-profile-threshold}
\end{equation}
Records above this threshold are marked slow. Within a worker's ordered
stream, marked records separated by at most 30 submitted records belong to
the same local interval. The union of local intervals across workers defines
shared slow periods. Normal-period distributions are fitted from records
outside these intervals.

For a worker $j$ in measured slow period $b$, let $q_{b,j}$ be the fraction
of its requests marked slow. The period-specific mixture is
\begin{equation}
 \widehat F_{d,j,b}^{\mathrm{period}}
 =(1-q_{b,j})\widehat F_{d,j}^{\mathrm{base}}
 +q_{b,j}\widehat F_{d,j,b}^{\mathrm{slow}}.
 \label{eq:temporal-profile}
\end{equation}
Here $\widehat F_{d,j}^{\mathrm{base}}$ is the worker's normal-period joint
distribution and $\widehat F_{d,j,b}^{\mathrm{slow}}$ describes its slow
requests. The sampler fits the frequency of entering a slow period from the
measured normal-to-slow and normal-to-normal transition counts. For each
simulated episode, it draws
\begin{equation}
 p_e^{\mathrm{slow}}\sim
 \operatorname{Beta}\!\left(
 N_{\mathrm{normal}\to\mathrm{slow}}+\tfrac12,
 N_{\mathrm{normal}\to\mathrm{normal}}+\tfrac12
 \right).
 \label{eq:slow-entry}
\end{equation}
A Bernoulli draw with this probability can start a slow period while the
state is normal. Its duration is drawn from the empirical distribution of
measured slow-period lengths. During the period, worker-specific slow
fractions and levels are sampled from measured periods and held fixed for
that period. This preserves consecutive slow requests without replaying a
recorded action or trajectory.

\paragraph{Clock conversion and request capacity.}
For deployment-specific frame duration $T_{\mathrm{frame},d}$, both durations
are converted using the rule from Eq.~\ref{eq:latency-to-ticks}:
\begin{equation}
 \Delta k_i=
 \left\lceil\frac{\Delta t_i}{T_{\mathrm{frame},d}}\right\rceil,
 \qquad
 \Delta k_i^{\mathrm{busy}}=
 \left\lceil
 \frac{\Delta t_i^{\mathrm{busy}}}{T_{\mathrm{frame},d}}
 \right\rceil.
 \label{eq:profile-clock}
\end{equation}
Action readiness uses $\Delta k_i$; worker availability uses
$\Delta k_i^{\mathrm{busy}}$. The simulator accepts or drops requests using
the same rule as the measured deployment.

\paragraph{Scope of the comparison.}
The four profiles do not isolate only the order of requests. Fixed and
Normal use one duration for both action readiness and process busy time, IID samples
their joint distribution independently across requests, and Temporal also
models consecutive slow requests. The methods therefore differ in which
delays they generate, how they limit concurrent requests, and whether slow
requests occur consecutively. Our validation asks
which complete profile best reproduces hardware-timed return; it does not
attribute the observed gap to temporal ordering alone.

\section{Simulated Versus Measured Timing: Deployments and Protocol}
\label{sec:sim2real-protocol}

\subsection{Held-Out Validation Across Tasks and Models}
\label{sec:sim2real-heldout}

Figure~\ref{fig:sim2real-method-calibration} compares OpenVLA and GR00T on
Flappy Bird, Inverted Pendulum, and MIKASA Intercept Grab (Fast) across RTX 3090,
RTX 4090, RTX 5090, L40S, and A100 inference GPUs. Each case uses 25 fitting
runs and 25 held-out real runs, with two consecutive episodes per run.
Run IDs 0--49 are split using seed 20261001; each simulation run matches the
held-out real run's environment seeds, given by
$2000000+20\,\mathrm{run\_id}+\mathrm{episode\_in\_run}$.
Each logical run has one inference worker; MIKASA uses a separate GPU for
its environment. Hardware-timed execution and simulation share each case's
frozen calibrated environment and observation rates.

Temporal samples each slow period's duration and worker-conditional delay
model jointly from fitted burst events, initializes its state from measured
session starts, and continues that state across both episodes in a run.

\paragraph{Return normalization and error metrics.}
For case $c$, let $r=1,\ldots,25$ index held-out run pairs and $e=0,1$
index the two consecutive episodes. Write $R^a_{c,r,e}$ for episode return,
where $a$ denotes hardware-timed execution ($\mathrm{hw}$) or one of the
four replay methods. Let $R^0_{t(c),p(c)}$ be the fixed zero-latency-trained policy
reference for the case's task $t(c)$ and policy model $p(c)$.
The run return and its normalized return are
\begin{equation}
 U^a_{c,r}=\frac{1}{2}\sum_{e=0}^{1}R^a_{c,r,e},
 \qquad
 X^a_{c,r}=\frac{100\,U^a_{c,r}}{R^0_{t(c),p(c)}}.
\end{equation}
The case mean and its standard error are
\begin{equation}
 \bar X^a_c=\frac{1}{25}\sum_{r=1}^{25}X^a_{c,r},
 \qquad
 \mathrm{SE}^a_c=
 \sqrt{\frac{\sum_{r=1}^{25}(X^a_{c,r}-\bar X^a_c)^2}{25(25-1)}}.
\end{equation}
Each point has coordinates $(\bar X^{\mathrm{hw}}_c,\bar X^m_c)$ for
replay method $m$.
For case set $\mathcal C$, normalized mean absolute error is
\begin{equation}
 \mathrm{NMAE}_{\mathcal C}(m)=\frac{1}{|\mathcal C|}
 \sum_{c\in\mathcal C}\left|\bar X^m_c-\bar X^{\mathrm{hw}}_c\right|.
\end{equation}
The overall result uses all 30 cases; task, model, and GPU summaries use the
corresponding case subsets. SE and NMAE are measured in percentage points.

\begin{figure}[p]
    \centering
    \includegraphics[width=0.9\linewidth]{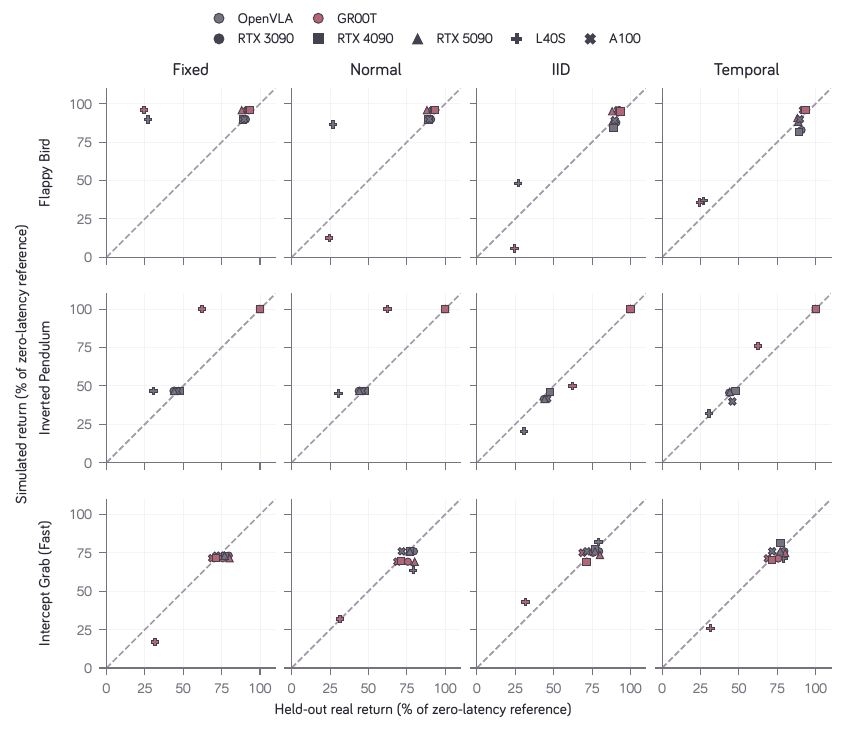}
    \input{figures/fig9_sim2real_by_task/fig_caption.tex}
    \label{fig:sim2real-heldout-by-task}
\end{figure}

\begin{figure}[p]
    \centering
    \includegraphics[width=0.9\linewidth]{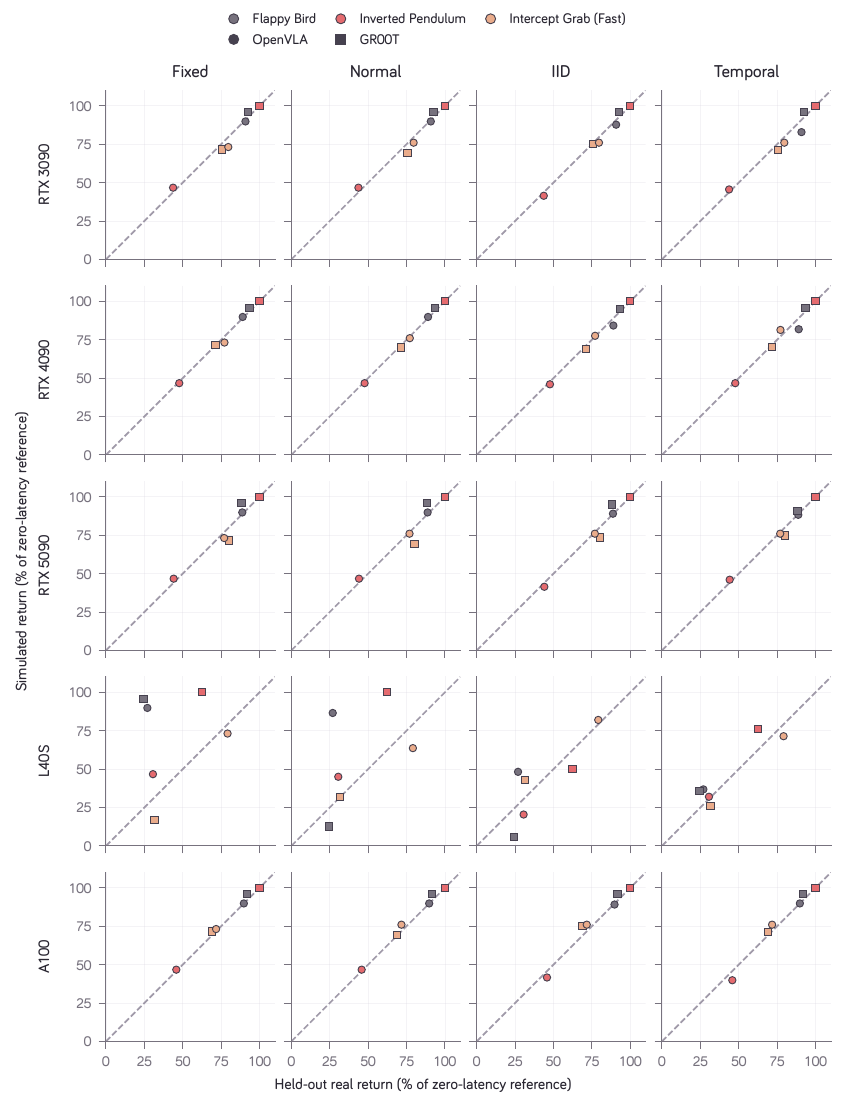}
    \input{figures/fig10_sim2real_by_device/fig_caption.tex}
    \label{fig:sim2real-heldout-by-device}
\end{figure}

Figures~\ref{fig:sim2real-heldout-by-task} and
\ref{fig:sim2real-heldout-by-device} regroup the same 30 cases by task and GPU.

\subsection{Historical Deployment Measurements}

This comparison contrasts assigned timing in simulation with measured
inference timing on physical GPUs; the task environment remains digital in
both conditions. This section describes the frozen
deployment artifacts used by these experiments.
Their measurement definition and model versions are historical;
Appendix~\ref{sec:profiling-method-details} specifies the current profiling
and sampling implementation and distinguishes it from these artifacts.

\paragraph{Comparison protocol.}
Each device label in this comparison denotes a complete measured deployment
instance rather than a nominal GPU model alone.  Across instances, we use the
same OpenVLA policy and checkpoint configuration, environment semantics,
observation-stride policy, and two-GPU, two-worker inference configuration.
The policy was trained for a fixed latency of $\Delta k_{\mathrm{train}}=2$
environment frames.
Because the same model exhibits different measured action
latency on different instances, we calibrate the environment rate separately
for each instance. For an action latency $\Delta t_i$ in milliseconds and a
calibrated environment rate $f_d$ in frames per second, the corresponding
frame duration and discrete delay are
\[
 T_{\mathrm{frame},d}=\frac{1000}{f_d},
 \qquad
 \Delta k_i=\left\lceil\frac{\Delta t_i}{T_{\mathrm{frame},d}}\right\rceil.
\]
Among integer rates that preserve the observation stride and satisfy the 80\%
two-worker utilization cap, we select the rate that maximizes the number of
profile samples mapped to $\Delta k_{\mathrm{train}}$. Ties are resolved by the mean
absolute frame error, proximity to the mean-latency rate
$1000\Delta k_{\mathrm{train}}/\widehat\mu_d$, where $\widehat\mu_d$ is the
measured mean action latency in milliseconds, and then the lower rate. The resulting
instance-specific rates normalize physical time to the common frame-relative
latency used during training; they are calibrated environment rates, not GPU
throughput measurements or different task settings.

For each deployment instance, real execution and simulation use the same
calibrated rate, observation schedule, and two-worker capacity. Simulation
samples timing values from that instance's fitted profile on a virtual frame
clock. Consequently,
the physical speed of the machine running the simulator affects only evaluation
time in wall-clock units; it does not enter the simulated action delay.  This
yields a matched comparison between real execution on an instance and
simulation using timing values sampled from that instance's fitted profile.

\paragraph{Measured deployment conditions.}
The historical profiled quantity is a composed action latency.  It
combines CUDA-synchronized policy inference with measured pipeline stages from
observation capture through IPC, preprocessing, inference, action decoding,
and result delivery until the action is made available to the real-time
scheduler.  This quantity sums instrumented stages rather than taking one
uninterrupted elapsed-time measurement; uninstrumented coordinator waiting
is not included.  It excludes the subsequent environment-step execution.  CPU,
memory, GPU placement, power configuration, and the software runtime can all
affect this measured latency, so we report them as part of each deployment
condition.

\paragraph{Rented-infrastructure reproducibility.}
The deployment machines were rented from third-party GPU infrastructure.  We
selected and verified the GPU model and count and kept the policy and
experimental configuration fixed, while recording the host topology, visible
memory, CPU allocation, power limits, and runtime exposed by each instance.
Provider-managed frequency or power policies and transient resource contention
may not be fully observable.  These factors can change the absolute latency
obtained on a new rental even when its nominal GPU model and count match.
Reproduction on a new instance should therefore re-profile its end-to-end
latency and recalibrate its environment rate rather than reuse the FPS reported
here. Sampling from the same fitted profile preserves the latency condition; it
does not require the simulator host to reproduce the source host topology.

\begin{table}[H]
\centering
\footnotesize
\setlength{\tabcolsep}{4pt}
\renewcommand{\arraystretch}{1.02}
\caption{Hardware used for the five profiling deployments. Each row describes
the complete two-GPU host, including GPU memory and power settings, CPU and
memory allocation, and GPU-to-NUMA placement. Because these host settings
differ, the deployments do not isolate GPU model as the only variable.}
\label{tab:sim2real-hardware}
\begin{tabularx}{\textwidth}{@{}>{\hsize=.80\hsize\raggedright\arraybackslash}X>{\hsize=.60\hsize\raggedright\arraybackslash}X>{\hsize=1.15\hsize\raggedright\arraybackslash}X>{\hsize=2.10\hsize\raggedright\arraybackslash}X>{\hsize=.80\hsize\raggedright\arraybackslash}X>{\hsize=.55\hsize\raggedright\arraybackslash}X@{}}
\toprule
Deployment & GPU memory & Power limits\newline{}(GPU 0/GPU 1) & Host CPU and allocation & Host-visible\newline{}RAM & GPU-to-NUMA mapping \\
\midrule
\textbf{RTX 3090} & 24,576 MiB & 270/270 W; default 420/350 W & EPYC 7642 48-Core; 2 sockets / 192 logical CPUs / 8 NUMA; quota 73.728 CPUs & 503.69 GiB & 0$\to$3; 1$\to$2 \\
\addlinespace[1pt]
\textbf{RTX 4090 (48 GB)} & 49,140 MiB & 450/450 W; default 450/450 W & EPYC 7B13 64-Core; 1 socket / 128 logical CPUs / 1 NUMA; quota n/r & 503.51 GiB & 0$\to$0; 1$\to$0 \\
\addlinespace[1pt]
\textbf{RTX 5090} & 32,607 MiB & 600/575 W; default 600/575 W & EPYC 9734 112-Core; 2 sockets / 224 logical CPUs / 8 NUMA; quota n/r & 755.49 GiB & 0$\to$2; 1$\to$0 \\
\addlinespace[1pt]
\textbf{L40S} & 46,068 MiB & 350/350 W; default 350/350 W & EPYC 9334 32-Core; 2 sockets / 128 logical CPUs / 2 NUMA; quota n/r & 1007.54 GiB & 0$\to$1; 1$\to$1 \\
\addlinespace[1pt]
\textbf{A100 SXM4 80 GB} & 81,920 MiB & 275/275 W; default 275/275 W & EPYC 7742 64-Core; 1 socket / 128 logical CPUs / 4 NUMA; quota 61.440 CPUs & 503.71 GiB & 0$\to$2; 1$\to$1 \\
\bottomrule
\end{tabularx}
\par\smallskip
\begin{minipage}{\textwidth}
\textit{Note.} Each deployment used two GPUs and two inference workers. Power limits and NUMA mappings follow GPU 0/GPU 1 order. RAM is host-visible; quota is the cgroup CPU allocation; n/r means not recorded. The 48 GB RTX 4090 reports 49,140 MiB/GPU.
\end{minipage}
\end{table}

\begin{table}[H]
\centering
\footnotesize
\setlength{\tabcolsep}{4pt}
\renewcommand{\arraystretch}{1.02}
\caption{Software and calibrated environment rate for each profiling
deployment. Hardware-timed and simulated evaluation use the same calibrated
rate within a row. The final column gives the number of valid action-latency
records used to fit that deployment's profile.}
\label{tab:sim2real-runtime}
\begin{tabularx}{\textwidth}{@{}>{\hsize=.90\hsize\raggedright\arraybackslash}X>{\hsize=.80\hsize\raggedright\arraybackslash}X>{\hsize=1.30\hsize\raggedright\arraybackslash}X>{\hsize=1.20\hsize\raggedright\arraybackslash}X>{\hsize=.80\hsize\centering\arraybackslash}X>{\hsize=1.00\hsize\raggedleft\arraybackslash}X@{}}
\toprule
Deployment & Driver & Core runtime & Kernel & Calibrated env. FPS & Valid latency records \\
\midrule
\textbf{RTX 3090} & 595.58.03 & CUDA 12.6\newline{}PyTorch 2.6.0+cu126\newline{}Triton 3.2.0 & Linux 6.8.0-134-generic & 22 & $N_d=251{,}324$ \\
\addlinespace[1pt]
\textbf{RTX 4090 (48 GB)} & 580.95.05 & CUDA 12.6\newline{}PyTorch 2.6.0+cu126\newline{}Triton 3.2.0 & Linux 6.8.0-90-generic & 24 & $N_d=1{,}172{,}204$ \\
\addlinespace[1pt]
\textbf{RTX 5090} & 570.153.02 & CUDA 12.8\newline{}PyTorch 2.7.1+cu128\newline{}Triton 3.3.1 & Linux 6.8.0-60-generic & 30 & $N_d=1{,}014{,}625$ \\
\addlinespace[1pt]
\textbf{L40S} & 560.35.03 & CUDA 12.6\newline{}PyTorch 2.6.0+cu126\newline{}Triton 3.2.0 & Linux 6.8.0-59-generic & 38 & $N_d=788{,}377$ \\
\addlinespace[1pt]
\textbf{A100 SXM4 80 GB} & 570.211.01 & CUDA 12.6\newline{}PyTorch 2.6.0+cu126\newline{}Triton 3.2.0 & Linux 6.8.0-124-generic & 23 & $N_d=1{,}270{,}442$ \\
\bottomrule
\end{tabularx}
\par\smallskip
\begin{minipage}{\textwidth}
\textit{Note.} All rows use Ubuntu 24.04, Transformers 4.57.0, and FlashAttention 2.8.3.post1. The calibrated environment rate is selected per deployment instance. $N_d$ denotes valid, applied, non-dropped end-to-end latency records pooled over five profiling runs of 100 episodes each; it is not the number of evaluation episodes.
\end{minipage}
\end{table}

\section{Small-Policy Latency-Training Sweep}
\label{sec:small-model-latency-training}

\begin{figure}[t]
  \centering
  \includegraphics[width=\linewidth]{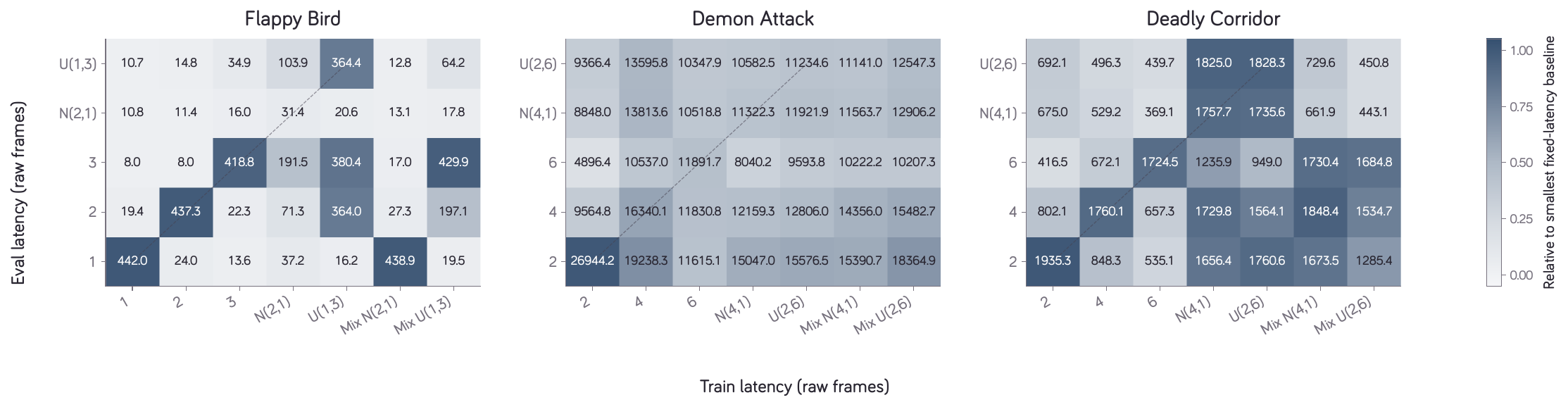}
  \input{figures/fig11_jitter_robustness/fig_uncapped_caption.tex}
  \label{fig:jitter-robustness}
\end{figure}

We run a controlled small-policy sweep over five non-mixed latency profiles
and two mixed-latency training profiles across Flappy Bird, Demon Attack, and
Deadly Corridor (Figure~\ref{fig:jitter-robustness}). Columns denote the training
profile and rows denote the evaluation profile. Cell labels show mean return;
colors use a linear scale relative to each task's smallest fixed train/eval
delay baseline: (1,1) for Flappy Bird and (2,2) for the other tasks, in raw frames.
Thus, the heatmaps
support within-task comparisons rather than direct cross-task comparisons of
return magnitude.

The figure abbreviates a normal delay distribution as N and a uniform
distribution as U. For example, N(2,1) specifies Gaussian mean 2 and
standard deviation 1 before clipping,
while U(1,3) samples between 1 and 3 in the plotted delay units.
Mix labels denote training across multiple latency conditions.
These are synthetic delay families, distinct from the deployment-fitted
profiles of \S\ref{sec:profiling-replay}.

The resulting train--evaluation matrices show heterogeneous transfer rather
than a uniform robustness improvement. Some fixed, stochastic, and mixed
profiles retain performance across parts of the evaluation grid, but the
transfer pattern depends on the environment and on the particular training
distribution; no single profile consistently dominates the others. We
therefore treat this sweep as exploratory evidence about possible training
effects, rather than as a general small-policy scaling rule.

\section{Temporal Resolution, Context Span, and Memory Interfaces}
\label{sec:context-details}

\begin{figure}[t]
    \centering
    \includegraphics[width=\linewidth]{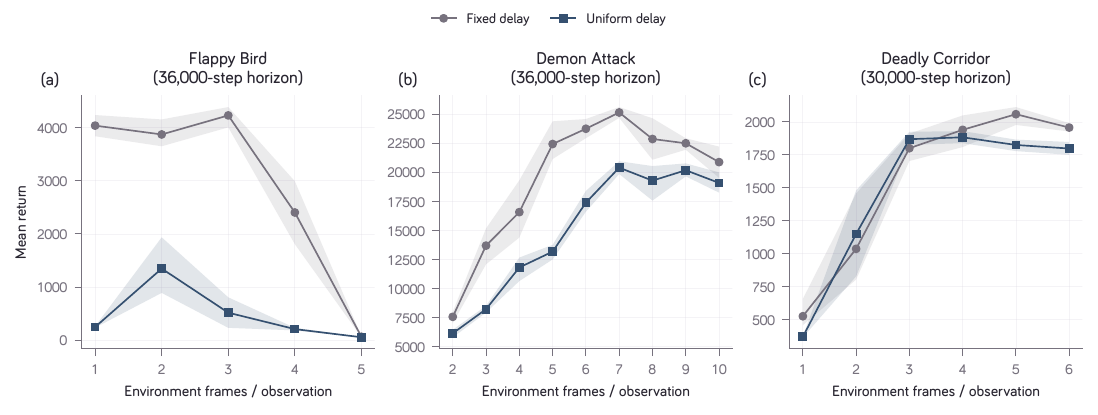}
    \input{figures/fig12_observation_stride/mean/fig_uncapped_caption.tex}
    \label{fig:observation_stride_uncapped}
\end{figure}

\begin{figure}[t]
    \centering
    \includegraphics[width=\linewidth]{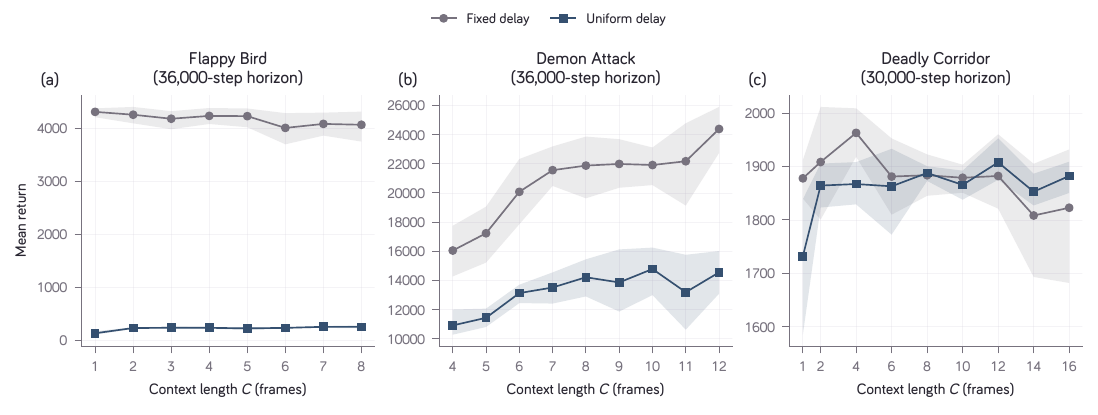}
    \input{figures/fig13_context_window/mean/fig_uncapped_caption.tex}
    \label{fig:small_model_context_window_uncapped}
\end{figure}

The observation-stride sweep (Figure~\ref{fig:observation_stride_uncapped})
changes the number of environment frames between observation/action updates.
The context-window sweep (Figure~\ref{fig:small_model_context_window_uncapped})
instead changes the number of retained observation frames, denoted $C$.

In both figures, panels (a)--(c) show Flappy Bird, Demon Attack, and Deadly
Corridor, respectively. Evaluation horizons are 36,000 steps for Flappy Bird
and Demon Attack and 30,000 steps for Deadly Corridor. The plots label the
two profiles as Fixed delay and Uniform delay. The fixed reference is
$\Delta k=2$ for Flappy Bird and $\Delta k=4$ for Demon Attack and Deadly
Corridor. The matched uniform profile uses bounds of half and one-and-a-half
times the fixed reference, expressed in frame units: 1 to 3 for Flappy Bird
and 2 to 6 for the other two environments.
Shaded regions show 95\% percentile bootstrap confidence intervals,
obtained by resampling training seeds. This statistical use of bootstrap
differs from the initial supervised training stage with the same name.

The sweeps show environment- and profile-dependent optima. They do not
support a monotonic rule that more frequent observations or longer histories
always improve performance. Frame stacking in these small policies also
does not isolate the effect of adding or removing recurrence.

The left side of Figure~\ref{fig:vla_memory_interfaces} in the main text
shows inference-time input and memory interfaces. Here \emph{KV replay}
reprocesses saved observation sequences during supervised training to
reconstruct attention history; it does not refer to latency-profile replay.
The plotted KV result uses packed replay, which processes the rollout
jointly and lets later action losses update earlier cached features.
Serial replay processes frames one at a time and detaches past cache states,
blocking those gradients. Both use the same inference-time cache.
WanOFT is a separate temporal world-model architecture.

\begin{table}[H]
\centering
\footnotesize
\setlength{\tabcolsep}{3pt}
\renewcommand{\arraystretch}{1.12}
\caption{Raw returns for the visual-history comparison in Figure~\ref{fig:vla_memory_interfaces}. No interface has the highest mean on all three tasks. Training and evaluation use the same fixed raw-frame delay, shown in each column header. Cells report mean episode return from at least 20 evaluation episodes, with one training run per cell. Bold marks the largest mean in each task. The OpenVLA methods use checkpoint 4000; WanOFT uses a separate backbone and task-specific checkpoints. A hyphen means that Ghost trail was not evaluated on Deadly Corridor.}
\label{tab:vla-memory-comparison}
\begin{tabular}{@{}lccc@{}}
\toprule
Method & Flappy Bird ($\Delta k{=}3$) & Demon Attack ($\Delta k{=}6$) & Deadly Corridor ($\Delta k{=}6$) \\
\midrule
Single frame & 368.9 & 5671.8 & 232.0 \\
Four separate frames & 352.1 & 6474.6 & 227.1 \\
4-frame grid ($2{\times}2$) & 343.1 & 5783.2 & \textbf{271.1} \\
KV memory (packed replay) & 382.2 & \textbf{6483.5} & 229.2 \\
Ghost trail & \textbf{426.9} & 5688.7 & - \\
WanOFT & 425.3 & 4608.8 & 238.9 \\
\bottomrule
\end{tabular}
\end{table}

Table~\ref{tab:vla-memory-comparison} reports the unnormalized values underlying
the right side of Figure~\ref{fig:vla_memory_interfaces}, using the corrected evaluator and
raw-frame horizon.
Earlier standalone evaluations supplied a single image to some multi-frame
checkpoints; a subsequent Demon Attack batch used a horizon four times too
short. Those invalidated results are excluded. The retained table is based
on the replacement evaluations documented in the experiment archive.

\section{WanOFT Latency Transfer and Timing Probes}
\label{sec:timing-probe-details}

\begin{figure}[tbp]
    \centering
    \includegraphics[width=0.55\linewidth]{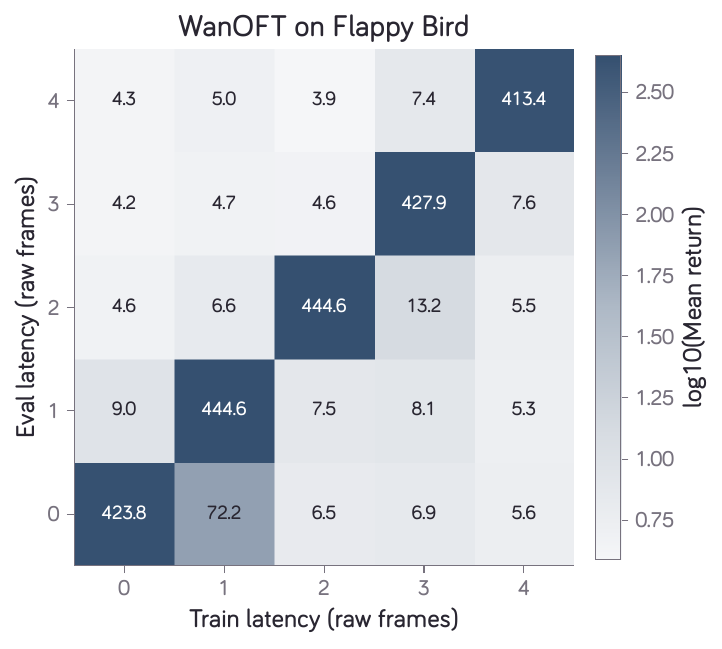}
    \input{figures/fig14_wanoft_latency_grid/fig_caption.tex}
    \label{fig:wanoft_latency_grid}
\end{figure}

The five-frame WanOFT policy loses performance when training and evaluation
use different delays (Figure~\ref{fig:wanoft_latency_grid}). Its five-frame
input alone does not make the policy robust to a change in action delay.

The linear-probe experiment trains a linear classifier on frozen features
from a model trained with a fixed delay of two frames. It asks whether a simple classifier can read
action timing from those features without updating the policy. The plotted feature labels
are \emph{DiT temporal delta}, a 9,216-dimensional representation from the
diffusion-transformer backbone, and \emph{action query}, a 3,072-dimensional
representation associated with action prediction.
Each input control trains its own probe on five
episodes and evaluates on two disjoint episodes. The controls shuffle frame
order, repeat the current frame, or remove the latency suffix.
We train a separate probe for each input condition. Comparing the ordered-frame
input with each control therefore measures how much usable timing information
remains after the frames are changed; it does not measure whether one probe
can handle a different input at test time.

The timing labels count decision steps until the next teacher flap action
or since the previous one, grouped into classes 0, 1, 2, 3, and $4+$.
The last class groups distances of at least four steps. Class F1 is the
harmonic mean of precision and recall; Macro-F1 averages class F1 values
equally, so frequent timing classes receive no extra weight. Higher values
indicate better decoding, with 1 denoting perfect predictions.

We extract the DiT hidden states supplied to the action head with the policy
frozen in evaluation mode. For each five-frame input, we group the
spatiotemporal tokens into two temporal groups and average the spatial tokens
within each group, obtaining $h_0,h_1\in\mathbb{R}^{3072}$. The DiT
temporal-delta feature concatenates these vectors and their difference,
$[h_0;h_1;h_1-h_0]$, yielding a 9,216-dimensional representation. To obtain
the action-query feature, we average all DiT tokens, apply the policy's
learned linear projection into action queries, and select the
3,072-dimensional query corresponding to the first action in the predicted
chunk, before the MLP action head. For each probe, feature normalization
statistics are computed on the probe-training split and reused for
validation.

With ordered post-SFT context, next-flap Macro-F1 is 0.845 for the DiT
temporal-delta representation and 0.729 for the action query. Shuffling
reduces these to 0.584 and 0.491; repeating the current frame gives 0.799
and 0.592. Removing latency text changes the selected metrics by at most
0.003. Since the data contain only one latency condition, this control
cannot establish that the representations encode distinct latency values.

The bucket analysis separates time to the next flap and time since the last
flap into decision-step distances 0, 1, 2, 3, and $4+$. It provides a
representation-level account of local timing, while the rollout latency
grid shows that this information is not sufficient for robust transfer.

\section{Inference-Time Action Review with GPT-6 Astra}
\label{sec:astra}

\textbf{This exploratory study asks whether a frontier reasoning model can
supply latency awareness at inference time, without latency training.}
Sections~\ref{sec:training-recipe} and~\ref{sec:temporal_context} adapt the VLA
through training and timing inputs. Here we ask a complementary question:
given the delay and recent observations, can a foundation-model reviewer
identify and correct an action that will arrive too late? We use GPT-6
Astra~\citep{openai2026gpt6astra}, abbreviated as Astra, to review OpenVLA
action chunks. Inspired by the hybrid action-review interface in
GPT-as-Policy~\citep{su2026astra}, the reviewer tracks the task throughout
an episode. Both models' weights remain fixed during evaluation.

We apply this interface to delayed, overlapping action chunks.
At each observation selected for review,
OpenVLA predicts a chunk of eight actions, using the committed action prefix
from \S\ref{sec:action-chunks-under-delay} as context. Astra assesses what
earlier actions achieved and whether the
new chunk will still be appropriate when it arrives. It receives recent
top and wrist camera images, measured robot state, a visual estimate of the
ball's state with uncertainty, and a preview of robot motion fitted from
past execution.

The evaluation software invokes Astra only at prespecified review events. At
each event, it also supplies a candidate correction computed from the robot
and ball geometry. Astra returns a textual assessment, then either keeps the
OpenVLA chunk or makes a correction within predefined action limits. The
returned chunk becomes context for the next OpenVLA prediction. Later
observations and the executed-action record show Astra what the earlier
actions actually achieved.

\textbf{The diagnostic supplies a known delay and pauses the simulator for review.}
We use a fixed 100\,ms action delay, rather than asking Astra to estimate
the deployment's latency profile. Simulated time pauses during Astra API
calls, so the reviewer's own latency does not advance the environment.
This setting tests action review under a known delay; it does not evaluate
the combined system with hardware-timed reviewer latency.

\begin{figure}[t]
    \centering
    \includegraphics[width=\linewidth]{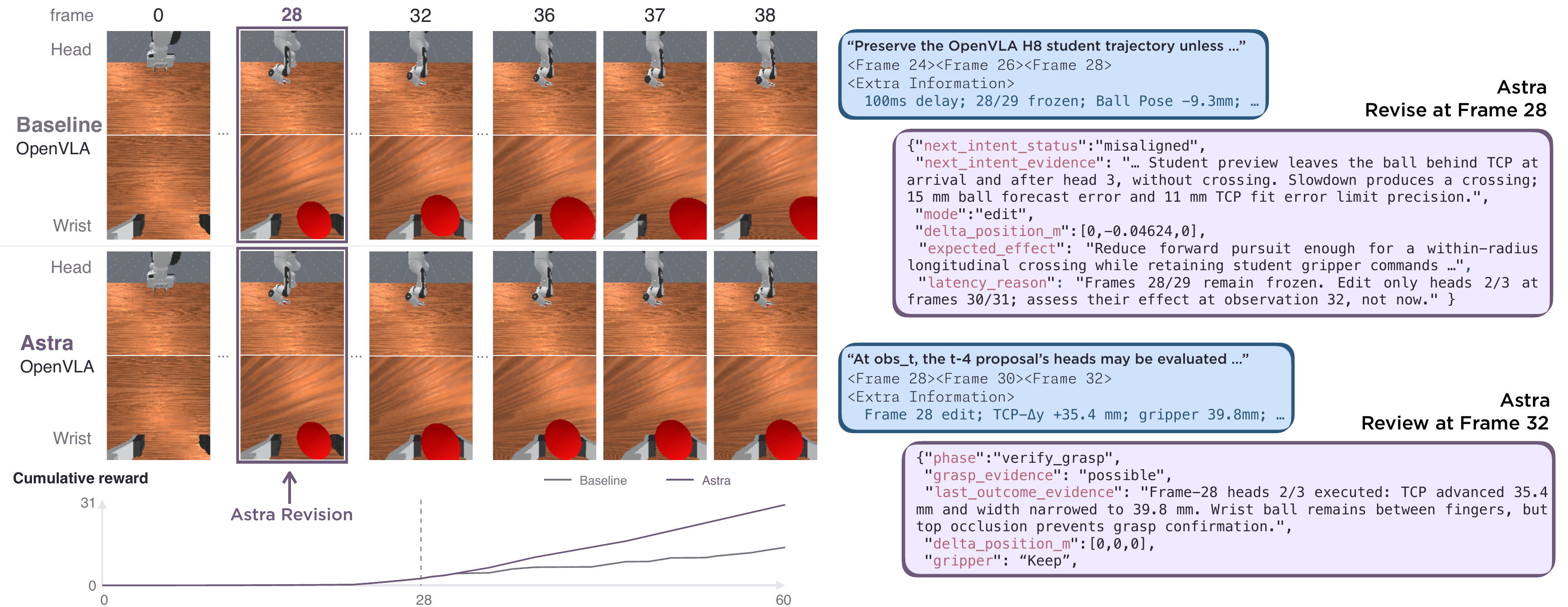}
    \input{figures/fig17_astra/fig_caption.tex}
    \label{fig:astra-demo}
\end{figure}

\textbf{Astra describes timing risks, but we observe few successful recoveries.}
We test this interface on Intercept Grab (Fast) from
MIKASA-Robo~\citep{cherepanov2026mikasa}. We first use a checkpoint trained
without latency. Only one rollout succeeds in more than 25 trials. We then
use a checkpoint trained at the same fixed delay and examine selected
policy failures. Astra's logged textual assessments track when each chunk will
execute, relate earlier actions to observed outcomes, and sometimes predict
that the robot will miss the moving ball. However, we observe very few
successful recoveries. Figure~\ref{fig:astra-demo} shows one such case:
Astra selects a geometry-based candidate that slows the robot arm within the
permitted action range, and
the reviewed rollout grasps the ball while its paired baseline fails.

\textbf{Turning timing assessments into effective control remains difficult.}
Astra's logged textual assessments correctly describe a known delay and its
consequences, yet the reviewed policy does not achieve reliable recovery or
a measurable average success-rate gain. A correct latency description is
insufficient for latency-conditioned control: a policy benefits from being
told the latency when it has been trained under that latency, whereas a
reviewer that describes the delay correctly still rarely converts the
description into successful actions. A real-time evaluation would
also need to measure the reviewer's latency and account for it in action
scheduling, using the timing framework of \S\ref{sec:profiling-replay}.

\clearpage
\section{Teacher Training and Evaluation}
\label{sec:teacher-training}

Each task in the 12-task benchmark uses a shared zero-latency teacher and,
where applicable, separate teachers trained under the measured deployment
profiles of OpenVLA, $\pi_{0.5}$, and GR00T. Balance (simple) and MIKASA
Intercept Grab (Fast) use the zero-latency teacher for action-chunk DAgger.

\noindent\includegraphics[width=\linewidth]{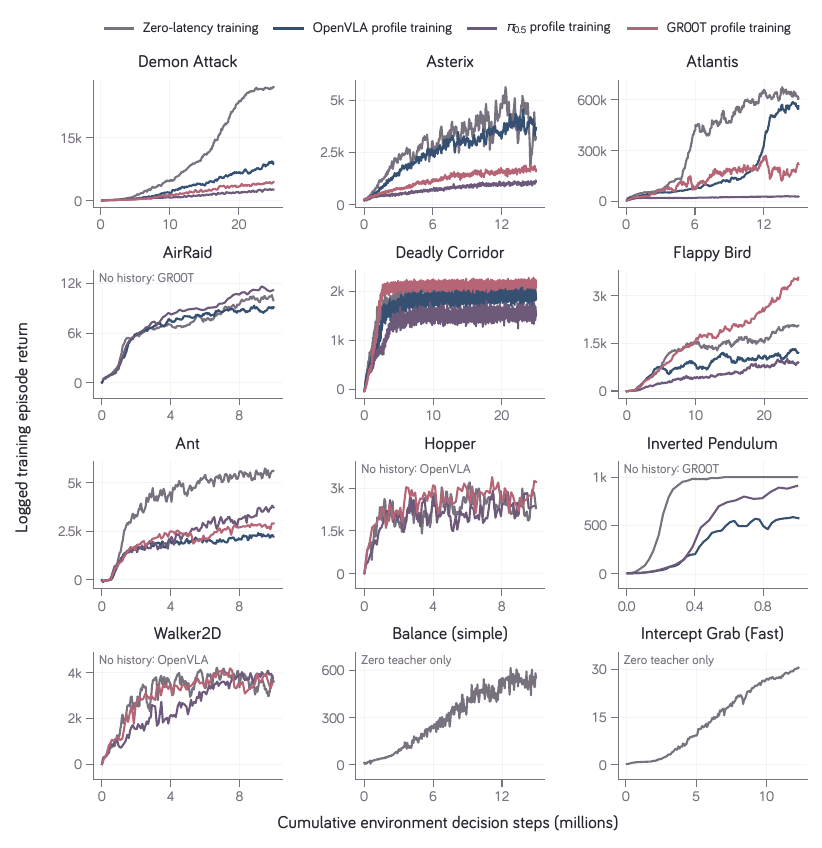}\par
\captionof{figure}{Learning curves for the task-specific RL teachers used to
label VLA training data. The horizontal axis is the number of environment
steps and the vertical axis is mean episode return. Each curve is one training
run under either zero latency or the displayed deployment profile.
Environment rates and episode limits differ across conditions, so differences
in curve height should not be interpreted as the isolated effect of latency.}

\label{fig:teacher-training}

\clearpage
\subsection{Teacher Evaluation Returns}
\label{sec:teacher-evaluation}

\begin{center}
\begingroup
\setlength{\tabcolsep}{3pt}
\renewcommand{\arraystretch}{1.35}
\fontsize{9}{10.5}\selectfont
\begin{tabular*}{\linewidth}{@{\extracolsep{\fill}}clrrrr@{}}
\toprule
 & Task & Zero $\to$ Zero & OpenVLA $P\to P$ & $\pi_{0.5}$ $P\to P$ & GR00T $P\to P$ \\
\midrule
\multirow{6}{*}{\rotatebox[origin=c]{90}{\textit{Games}}} & Demon Attack & 8,727.15 (100) & 5,605.65 (100) & 2,919.80 (100) & 4,035.40 (100) \\
 & Asterix & 6,041.00 (100) & 3,941.00 (100) & 1,141.00 (100) & 1,852.50 (100) \\
 & Atlantis & 88,613.00 (100) & 38,411.00 (100) & 27,780.00 (100) & 29,064.00 (100) \\
 & AirRaid & 2,557.50 (10) & 3,242.50 (10) & 3,785.00 (10) & 2,572.50 (10) \\
 & Deadly Corridor & 2,116.79 (100) & 1,933.82 (100) & 1,397.40 (100) & 2,155.71 (100) \\
 & Flappy Bird & 444.60 (100) & 1,233.51 (100) & 1,194.79 (100) & 1,995.24 (100) \\
\midrule
\multirow{6}{*}{\rotatebox[origin=c]{90}{\textit{Embodied}}} & Ant & 5,011.32 (10) & 2,301.03 (10) & 4,497.52 (10) & 3,199.56 (10) \\
 & Hopper & 2,682.09 (10) & 3,657.61 (10) & 2,616.17 (10) & 3,814.84 (10) \\
 & Inverted Pendulum & 1,000.00 (100)$^{\dagger}$ & 791.90 (10) & 1,000.00 (10) & 1,000.00 (10) \\
 & Walker2D & 3,743.51 (10) & 4,102.87 (10) & 3,305.17 (10) & 4,228.54 (10) \\
 & Balance (simple) & 866.62 (64) & N/A & N/A & N/A \\
 & Intercept Grab (Fast) & 36.82 (100) & N/A & N/A & N/A \\
\bottomrule
\end{tabular*}
\endgroup

\end{center}
\captionof{table}{Evaluation returns of the RL teachers used to label the 12
benchmark tasks. Zero $\to$ Zero trains and evaluates without delay. $P\to P$
trains and evaluates with the measured profile for the architecture named in
the column. Each cell reports mean episode return, followed by the number of
evaluation episodes in parentheses. N/A marks Balance (simple) and MIKASA, which use
the zero-latency teacher for action-chunk DAgger. Figure~\ref{fig:teacher-training}
shows the corresponding learning curves.}

\label{tab:teacher-evaluation}

\paragraph{Games.}
Flappy, Demon Attack and Deadly Corridor teacher evaluations use 100 episodes
with actual seeds 104771--104870. Zero caps are 3,600/14,400/30,000 frames;
profile caps are 18,000/14,400/3,600, respectively. Profile teachers are the
training-selected best checkpoints of 25M-decision-step, seed-42 runs;
Demon profile evaluation uses the corrected 16-way CuLE full-game protocol:
raw rewards accumulate across life losses until game over or the frame cap.
The previous first-life values are superseded. Deadly uses native
35/8.75 Hz. Atlantis/Asterix zero teachers use 100 seeds 104771--104870 and
a 14,400-frame cap, while profile teachers use 100 seeds
1000000--1000099, 60/15 Hz and a 7,200-frame cap; these are selected checkpoints
of 15M-step, seed-0 runs.

\paragraph{AirRaid and Gymnasium control.}
Profile-trained teachers are evaluated over ten episodes. OFT uses 50/12.5 Hz for AirRaid and
10/10 Hz for control; GR00T uses 50/12.5 and 5/5 Hz; $\pi_{0.5}$ uses
10/2.5 and 5/5 Hz. Profile evaluations use IID latency sampling.
Zero teachers are evaluated over ten episodes except Inverted Pendulum.
$\dagger$ The Inverted Pendulum zero result uses 100 demonstration-collection
rollouts, with all 100 attempted episodes retained. The teacher checkpoint
is selected at 581,632 training steps; collection uses 25/25 Hz and a
1,000-frame cap.

\paragraph{Action-chunk teachers.}
Balance (simple) uses the H1 FastTD3 checkpoint at 12,801,280 environment steps,
evaluated over 64 episodes with seed 715272, 50/50 Hz and a
1,000-frame cap. Intercept Grab (Fast) uses the shared PPO teacher's 100-episode
strict evaluation on seeds 4242424242--4242424341 at 20/20 Hz; all 100 episodes
succeed.

\clearpage
\subsection{Teacher--VLA Performance and Demonstration Selection}
\label{sec:teacher-vla-comparison}

\captionof{table}{VLAs reach different fractions of teacher return in
zero-latency and profile conditions. Each VLA / T column reports
$100\times$ VLA mean episode return divided by the teacher mean in that group.
Both policies use the listed Max steps. Table~\ref{tab:teacher-vla-demonstrations} reports the selection
and quality of the demonstrations used for training.}
\label{tab:teacher-vla-comparison}

\smallskip
\begingroup
\setlength{\tabcolsep}{2pt}
\renewcommand{\arraystretch}{1.02}
\fontsize{9}{10}\selectfont
\noindent\begin{tabular*}{\linewidth}{@{\extracolsep{\fill}}clrlrrrrrr@{}}
\toprule
 & & & & \multicolumn{3}{c}{Zero latency} & \multicolumn{3}{c}{Profile} \\
\cmidrule(lr){5-7}\cmidrule(lr){8-10}
 & Task & \shortstack{Max\\steps} & VLA & Teacher & VLA & \textbf{VLA / T} & Teacher & VLA & \textbf{VLA / T} \\
\midrule
\multirow{18}{*}{\rotatebox[origin=c]{90}{\textit{Games}}} & \multirow{3}{*}{\shortstack[l]{Demon\\Attack}} & \multirow{3}{*}{7,200} & OpenVLA & 2,431.1 & 2,362.2 & \textbf{97.2\%} & 1,603.6 & 1,452.8 & \textbf{90.6\%} \\
 &  &  & $\pi_{0.5}$ & 2,431.1 & 2,351.0 & \textbf{96.7\%} & 980.1 & 907.3 & \textbf{92.6\%} \\
 &  &  & GR00T & 2,431.1 & 2,370.9 & \textbf{97.5\%} & 1,305.0 & 1,203.1 & \textbf{92.2\%} \\
\cmidrule{2-10}
 & \multirow{3}{*}{Asterix} & \multirow{3}{*}{7,200} & OpenVLA & 6,041.0 & 5,803.5 & \textbf{96.1\%} & 3,941.0 & 3,653.5 & \textbf{92.7\%} \\
 &  &  & $\pi_{0.5}$ & 6,041.0 & 5,758.5 & \textbf{95.3\%} & 1,141.0 & 1,015.0 & \textbf{89.0\%} \\
 &  &  & GR00T & 6,041.0 & 5,714.0 & \textbf{94.6\%} & 1,852.5 & 1,440.0 & \textbf{77.7\%} \\
\cmidrule{2-10}
 & \multirow{3}{*}{Atlantis} & \multirow{3}{*}{7,200} & OpenVLA & 39,560.0 & 39,560.0 & \textbf{100.0\%} & 38,411.0 & 39,229.0 & \textbf{102.1\%} \\
 &  &  & $\pi_{0.5}$ & 39,560.0 & 39,615.0 & \textbf{100.1\%} & 27,780.0 & 26,447.0 & \textbf{95.2\%} \\
 &  &  & GR00T & 39,560.0 & 39,662.0 & \textbf{100.3\%} & 29,064.0 & 28,488.0 & \textbf{98.0\%} \\
\cmidrule{2-10}
 & \multirow{3}{*}{AirRaid} & \multirow{3}{*}{3,600} & OpenVLA & 2,557.5 & 2,000.0 & \textbf{78.2\%} & 3,242.5 & 2,353.8 & \textbf{72.6\%} \\
 &  &  & $\pi_{0.5}$ & 2,557.5 & 1,943.8 & \textbf{76.0\%} & 3,785.0 & 3,227.5 & \textbf{85.3\%} \\
 &  &  & GR00T & 2,557.5 & 2,101.3 & \textbf{82.2\%} & 2,572.5 & 1,586.3 & \textbf{61.7\%} \\
\cmidrule{2-10}
 & \multirow{3}{*}{\shortstack[l]{Deadly\\Corridor}} & \multirow{3}{*}{3,600} & OpenVLA & 2,116.8 & 2,098.7 & \textbf{99.1\%} & 1,933.8 & 2,091.2 & \textbf{108.1\%} \\
 &  &  & $\pi_{0.5}$ & 2,116.8 & 2,104.1 & \textbf{99.4\%} & 1,397.4 & 1,450.8 & \textbf{103.8\%} \\
 &  &  & GR00T & 2,116.8 & 2,100.5 & \textbf{99.2\%} & 2,155.7 & 2,090.8 & \textbf{97.0\%} \\
\cmidrule{2-10}
 & \multirow{3}{*}{Flappy Bird} & \multirow{3}{*}{3,600} & OpenVLA & 444.6 & 439.1 & \textbf{98.8\%} & 392.0 & 373.8 & \textbf{95.4\%} \\
 &  &  & $\pi_{0.5}$ & 444.6 & 408.7 & \textbf{91.9\%} & 385.6 & 344.5 & \textbf{89.3\%} \\
 &  &  & GR00T & 444.6 & 428.5 & \textbf{96.4\%} & 437.9 & 414.5 & \textbf{94.7\%} \\
\specialrule{0.8pt}{3pt}{3pt}
\multirow{18}{*}{\rotatebox[origin=c]{90}{\textit{Embodied}}} & \multirow{3}{*}{Ant} & \multirow{3}{*}{1,000} & OpenVLA & 5,011.3 & 5,767.5 & \textbf{115.1\%} & 2,301.0 & 2,250.5 & \textbf{97.8\%} \\
 &  &  & $\pi_{0.5}$ & 5,011.3 & 5,782.5 & \textbf{115.4\%} & 4,497.5 & 3,181.0 & \textbf{70.7\%} \\
 &  &  & GR00T & 5,011.3 & 5,942.7 & \textbf{118.6\%} & 3,199.6 & 3,000.0 & \textbf{93.8\%} \\
\cmidrule{2-10}
 & \multirow{3}{*}{Hopper} & \multirow{3}{*}{1,000} & OpenVLA & 2,682.1 & 2,666.7 & \textbf{99.4\%} & 3,657.6 & 3,400.2 & \textbf{93.0\%} \\
 &  &  & $\pi_{0.5}$ & 2,682.1 & 3,482.5 & \textbf{129.8\%} & 2,616.2 & 2,677.8 & \textbf{102.4\%} \\
 &  &  & GR00T & 2,682.1 & 2,409.7 & \textbf{89.8\%} & 3,814.8 & 3,715.5 & \textbf{97.4\%} \\
\cmidrule{2-10}
 & \multirow{3}{*}{\shortstack[l]{Inverted\\Pendulum}} & \multirow{3}{*}{1,000} & OpenVLA & 1,000.0 & 1,000.0 & \textbf{100.0\%} & 791.9 & 586.9 & \textbf{74.1\%} \\
 &  &  & $\pi_{0.5}$ & 1,000.0 & 1,000.0 & \textbf{100.0\%} & 1,000.0 & 830.4 & \textbf{83.0\%} \\
 &  &  & GR00T & 1,000.0 & 1,000.0 & \textbf{100.0\%} & 1,000.0 & 1,000.0 & \textbf{100.0\%} \\
\cmidrule{2-10}
 & \multirow{3}{*}{Walker2D} & \multirow{3}{*}{1,000} & OpenVLA & 3,743.5 & 2,261.9 & \textbf{60.4\%} & 4,102.9 & 4,327.0 & \textbf{105.5\%} \\
 &  &  & $\pi_{0.5}$ & 3,743.5 & 3,631.4 & \textbf{97.0\%} & 3,305.2 & 3,804.5 & \textbf{115.1\%} \\
 &  &  & GR00T & 3,743.5 & 3,716.5 & \textbf{99.3\%} & 4,228.5 & 3,955.2 & \textbf{93.5\%} \\
\cmidrule{2-10}
 & \multirow{3}{*}{\shortstack[l]{Balance\\(simple)}} & \multirow{3}{*}{1,000} & OpenVLA & 866.6 & 275.6 & \textbf{31.8\%} & N/A & 114.6 & \textbf{N/A} \\
 &  &  & $\pi_{0.5}$ & 866.6 & 328.6 & \textbf{37.9\%} & N/A & 72.3 & \textbf{N/A} \\
 &  &  & GR00T & 866.6 & 267.5 & \textbf{30.9\%} & N/A & 90.4 & \textbf{N/A} \\
\cmidrule{2-10}
 & \multirow{3}{*}{\shortstack[l]{Intercept Grab\\(Fast)}} & \multirow{3}{*}{60} & OpenVLA & 36.8 & 36.1 & \textbf{98.1\%} & N/A & 25.8 & \textbf{N/A} \\
 &  &  & $\pi_{0.5}$ & 36.8 & 36.8 & \textbf{99.9\%} & N/A & 17.6 & \textbf{N/A} \\
 &  &  & GR00T & 36.8 & 33.5 & \textbf{91.0\%} & N/A & 25.2 & \textbf{N/A} \\
\bottomrule
\end{tabular*}
\endgroup\par

\smallskip
\begin{footnotesize}
\noindent Max steps counts raw environment frames for every task.
For Balance (simple) and Intercept Grab (Fast), DAgger uses the zero-latency
teacher to label trajectories collected under profile latency.
We do not train a profile teacher, so its return and the corresponding VLA / teacher ratio are N/A.

\noindent Demon Attack returns
include all lives within the frame limit. Evaluation details follow both tables.
\end{footnotesize}

\clearpage
\begingroup
\captionof{table}{Selected demonstrations can exceed the teacher's mean return.
Each row shows the selection rule, episode counts, and mean returns.
Teacher gives the reference from Table~\ref{tab:teacher-vla-comparison}.
Selected gives the mean return of retained episodes.}
\label{tab:teacher-vla-demonstrations}

\smallskip
\begingroup
\setlength{\tabcolsep}{2pt}
\renewcommand{\arraystretch}{1.10}
\fontsize{9}{10}\selectfont
\noindent\begin{tabular*}{\linewidth}{@{\extracolsep{\fill}}llllrrr@{}}
\toprule
 & & & & & \multicolumn{2}{c}{Mean return} \\
\cmidrule(lr){6-7}
Task & Latency & VLA & Keep if & Episodes kept & Teacher & \textbf{Selected} \\
\midrule
\multirow{4}{*}{AirRaid} & Zero & All & $R>2500$ & 100 / 164 (61.0\%) & 2,557.5 & \textbf{2,880.8} \\
 & \multirow{3}{*}{Profile} & OpenVLA & $R>2500$ & 100 / 100 (100.0\%) & 3,242.5 & \textbf{3,186.5} \\
 &  & $\pi_{0.5}$ & $R>2500$ & 100 / 100 (100.0\%) & 3,785.0 & \textbf{3,866.3} \\
 &  & GR00T & $R>2500$ & 100 / 164 (61.0\%) & 2,572.5 & \textbf{2,561.3} \\
\midrule
\multirow{4}{*}{Ant} & Zero & All & $R>3000$ & 100 / 108 (92.6\%) & 5,011.3 & \textbf{6,041.5} \\
 & \multirow{3}{*}{Profile} & OpenVLA & $R>2500$ & 100 / 130 (76.9\%) & 2,301.0 & \textbf{2,640.6} \\
 &  & $\pi_{0.5}$ & $R>3000$ & 100 / 109 (91.7\%) & 4,497.5 & \textbf{4,402.9} \\
 &  & GR00T & $R>3000$ & 100 / 120 (83.3\%) & 3,199.6 & \textbf{3,295.3} \\
\midrule
\multirow{4}{*}{Hopper} & Zero & All & $R>3000$ & 100 / 165 (60.6\%) & 2,682.1 & \textbf{3,555.1} \\
 & \multirow{3}{*}{Profile} & OpenVLA & $R>3000$ & 100 / 129 (77.5\%) & 3,657.6 & \textbf{3,621.4} \\
 &  & $\pi_{0.5}$ & $R>2500$ & 100 / 217 (46.1\%) & 2,616.2 & \textbf{3,501.6} \\
 &  & GR00T & $R>3000$ & 100 / 101 (99.0\%) & 3,814.8 & \textbf{3,808.6} \\
\midrule
\multirow{4}{*}{\shortstack[l]{Inverted\\Pendulum}} & Zero & All & $R>900$ & 100 / 100 (100.0\%) & 1,000.0 & \textbf{1,000.0} \\
 & \multirow{3}{*}{Profile} & OpenVLA & $R>900$ & 100 / 264 (37.9\%) & 791.9 & \textbf{993.3} \\
 &  & $\pi_{0.5}$ & $R>900$ & 100 / 100 (100.0\%) & 1,000.0 & \textbf{1,000.0} \\
 &  & GR00T & $R>900$ & 100 / 100 (100.0\%) & 1,000.0 & \textbf{1,000.0} \\
\midrule
\multirow{4}{*}{Walker2D} & Zero & All & $R>3000$ & 100 / 108 (92.6\%) & 3,743.5 & \textbf{4,055.6} \\
 & \multirow{3}{*}{Profile} & OpenVLA & $R>3000$ & 100 / 110 (90.9\%) & 4,102.9 & \textbf{4,437.2} \\
 &  & $\pi_{0.5}$ & $R>3000$ & 100 / 117 (85.5\%) & 3,305.2 & \textbf{4,625.8} \\
 &  & GR00T & $R>3000$ & 100 / 100 (100.0\%) & 4,228.5 & \textbf{4,216.7} \\
\midrule
\shortstack[l]{Intercept Grab\\(Fast)} & Zero & All & Successful & 275 / NR & 36.8 & \textbf{37.0} \\
\bottomrule
\end{tabular*}
\endgroup\par

\smallskip
\begin{footnotesize}
\noindent $R$ is the episode return. All denotes a dataset shared by the three VLAs.
Latency specifies the collection condition.
Episodes kept shows retained / total episodes (percentage).
Total counts retained and rejected episodes, excluding excess collection after the dataset quota.
Selected averages training and validation episodes. NR means not reported.

\end{footnotesize}
\endgroup

\clearpage
\subsubsection{Evaluation Protocols and Demonstration Selection}
\label{sec:teacher-vla-protocols}

Each return ratio compares the recorded VLA and teacher means in the same
condition. Input representations, training, evaluation timing and observation
rates can differ, so this comparison does not isolate a distillation effect or establish a
strict upper bound. Teacher returns use the listed VLA episode limit.
Returns are not scaled by duration, and ratios are not averaged across tasks.
All results are point estimates from recorded evaluations, without estimates
of variation across training seeds.

\paragraph{Matched game episode limits.}
The existing Flappy Bird and Demon Attack profile teacher references use
previous evaluations with the archived VLA
episode limits of 3,600 and 7,200 raw frames, respectively. These use the
same training-selected checkpoints as the longer-budget teacher reference
table, evaluated on a second cohort for this comparison. Demon Attack
returns accumulate across life losses until true game over or the frame cap.
The former first-life teacher returns are superseded.

\paragraph{Zero teacher episode limits and clocks.}
The added Demon Attack and Atlantis zero references use the original selected
checkpoints, evaluated without delay at 7,200 raw frames. Each uses 100
held-out episodes on seeds 1000000--1000099, 32 environments, 60/15 Hz,
deterministic actions, and CuLE simulation. The probe-only evaluation retains
all episodes without a selection gate. The resulting means are 2,431.1 and
39,560.0. The existing profile teacher references are unchanged.

All 100 archived Asterix zero episodes ended before 7,200 frames, and all
100 Deadly Corridor zero episodes ended before 3,600 frames. Shortening those
limits leaves their recorded returns unchanged. The other zero references
already use the listed episode limits. Zero teacher/VLA seed cohorts can
differ, as recorded in the endpoint sources.

Flappy's archived zero teacher uses 30/30 Hz, while the VLA uses 10/10 Hz.
AirRaid's zero teacher uses 50/12.5 Hz. Ant, Hopper, Walker2D, and Inverted
Pendulum zero teachers use 20/20, 125/125, 125/125, and 25/25 Hz, respectively.
The corresponding VLA evaluation clocks follow their architecture-specific
settings below. Inverted Pendulum's zero mean uses the unfiltered 100-episode
collection cohort, which passed the recorded return gate without rejections.

\paragraph{Seeds and execution settings.}
Flappy Bird and Demon Attack profile teachers and profile VLAs use 100
episodes on seeds
1000000--1000099, 32 parallel environments and latency seed 271828.
Deadly Corridor retains teacher seeds 104771--104870 and VLA seeds
1000000--1000099. Environment/observation rates match in these profile comparisons:
10/10, 60/15 and 35/8.75 Hz, respectively. Asterix and Atlantis profile teachers and VLAs use 100 episodes
on seeds 1000000--1000099, 60/15 Hz and 7,200-frame caps. These five games
use architecture-specific Temporal profiles for teacher evaluation.
Temporal states persist within each replica across episodes, so matching
configuration and seeds does not force identical realized latency sequences
when policies finish episodes in a different order.

\paragraph{Conflicting execution labels.}
For Demon Attack, Asterix, Atlantis, Deadly Corridor and Flappy Bird, the
archived evaluation records label these VLA endpoints as profile replay,
whereas the manuscript metadata records an author correction identifying
them as real-time RTX 3090 evaluations. The source-label conflict remains
unresolved. We retain Table~\ref{tab:benchmark-overview}'s returns and
Target/Real designation without treating these ratios as a matched-timing
comparison.

\paragraph{AirRaid and control evaluation settings.}
AirRaid and the four control tasks have ten-episode profile teacher evaluations with
IID profile sampling. Teacher and VLA episode limits are both 3,600 raw frames
for AirRaid and 1,000 raw frames for Ant, Hopper, Inverted Pendulum and Walker2D.
The source-reported VLA means do not identify episode counts, seed cohorts
or checkpoint revisions. Environment/observation rates for AirRaid are
50/12.5 Hz for OpenVLA and GR00T, and 10/2.5 Hz for $\pi_{0.5}$. The control
tasks use 10/10 Hz for OpenVLA and 5/5 Hz for the other two architectures,
for both the teacher and the target VLA.

\paragraph{Reused selection seeds.}
Hopper and Walker2D $\pi_{0.5}$ teacher evaluations reuse the first ten
checkpoint-selection seeds, 104771--104780; these are not independent
held-out teacher tests.

\paragraph{Shared zero-latency supervision.}
The final two tasks use a zero-latency teacher reference.
Balance (simple) and Intercept Grab (Fast) use the shared zero-latency teacher for
action-chunk DAgger, so a separate
profile-trained teacher comparison is N/A. The historical single-action
MIKASA profile teachers do not supervise these chunked policies.

Balance (simple) uses 64 teacher episodes with recorded evaluation seed 715272 and
64 VLA episodes on seeds 820001--820064, 50/50 Hz and 1,000-frame caps.
Its teacher outputs one action; OpenVLA predicts eight actions and
$\pi_{0.5}$/GR00T predict sixteen. Intercept Grab (Fast) uses 100 teacher
episodes on seeds 4242424242--4242424341 and 200 VLA episodes on
4242424542--4242424741, 20/20 Hz and 60-raw-frame caps; the teacher outputs one
action and all three VLAs predict eight. Both tasks compare state-based
teachers with visual VLAs. Intercept Grab (Fast) values are episode returns,
not success percentages. Different episode cohorts and action horizons
remain part of these comparisons.

\paragraph{How demonstration selection affects interpretation.}
Table~\ref{tab:teacher-vla-demonstrations} separates the teacher's evaluation
return from the return of the selected demonstration pool. A return gate
removes low-return trajectories from that pool. The VLA therefore learns
from a different return distribution than an unfiltered teacher evaluation.
The teacher's evaluation mean is not a strict upper bound on VLA return.

Hopper illustrates this distinction. Its zero teacher averages 2,682.1,
while the zero $\pi_{0.5}$ VLA averages 3,482.5. The shared zero dataset
retains 100 of 165 episodes with $R>3{,}000$, and its retained mean is
3,555.1. Evaluation and collection use different cohorts, so this example
does not isolate the effect of selection.

A VLA / teacher ratio below 100\% reports a performance gap. It does not
identify the cause of that gap. A ratio above 100\% does not by itself
establish that selection caused the improvement.

Collection presets and explicit return gates are separate settings.
The selection table reads both. Quality-gate candidates exclude excess
parallel or shard attempts discarded when reaching the dataset size.
Game collection bundles preserve counts and return quantiles but not the
mean or individual returns. The control probes preserve accepted returns
and rejected counts, but not rejected returns. The source CSV marks
unrecoverable collection statistics as NR. Table~\ref{tab:teacher-vla-demonstrations}
compares the teacher mean from Table~\ref{tab:teacher-vla-comparison}
with the retained collection mean in separate columns.

Balance bootstrap uses teacher-controlled rollouts. Its DAgger stages use
student-controlled rollouts with teacher labels and action-head masks,
without an episode-return gate. Intercept Grab (Fast) derives its naive H8
bootstrap from 275 successful H1 trajectories. Later DAgger stages collect
teacher-labelled student rollouts. Profile-conditioned training uses the
shared zero teacher to label the actions relevant to the profile context.
Intercept Grab collection ends each saved trajectory at its first success.
We complete each return to 60 frames using $R_{60}=R+(60-L)$,
where $R$ and $L$ are the recorded return and length.
We assume success persists after truncation and assign reward 1 to each remaining frame.
The 275 trajectories average 35.85 recorded frames.
Their mean return increases from 12.83 to 36.97 under this completion rule.

\clearpage
\section{Scale-Up VLA Training Losses}
\label{sec:scale-up-training-losses}

\begin{figure}[H]
    \centering
    \includegraphics[width=\linewidth,height=0.82\textheight,keepaspectratio]{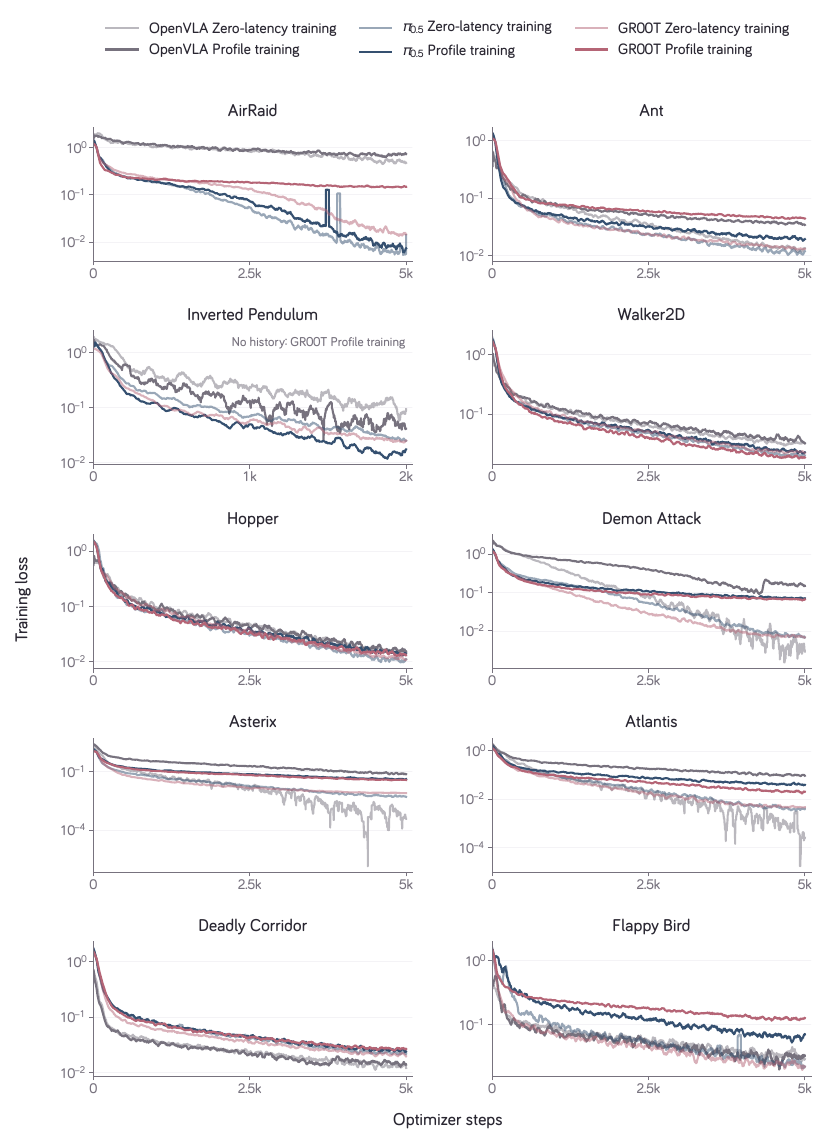}
    \input{figures/fig19_scale_up_training_losses/fig_scaleup_caption.tex}
    \label{fig:scale-up-training-losses}
\end{figure}

Figure~\ref{fig:scale-up-training-losses} shows the recorded training loss
trajectories for the selected scale-up VLA runs across ten environments.

\clearpage
\section{Per-Architecture Latency Training Results}
\label{sec:training-results-overview}

\begin{figure}[htbp]
    \centering
    \includegraphics[width=\linewidth]{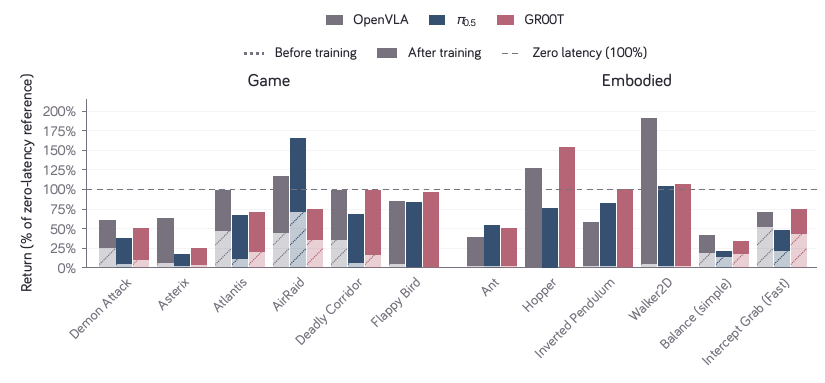}
    \input{figures/fig20_training_results_overview/fig_caption.tex}
    \label{fig:training-results-overview}
\end{figure}

Figure~\ref{fig:training-results-overview} complements the radar chart in
Figure~\ref{fig:teaser} with per-architecture bars for the same tasks. It shows
the 12 tasks with complete before/after results for all three
architectures. Table~\ref{tab:benchmark-overview} reports the raw mean
returns for the same 12 tasks. Each before/after pair uses the same zero-latency
policy's mean return as its reference; the after-training policy does not
supply a new denominator. Appendix~\ref{sec:implementation-details}
documents the evaluation protocols.

\clearpage
\noindent\begin{minipage}{\linewidth}
\section{MIKASA Training and Learning Curves}
\label{sec:mikasa-training}

\subsection{Action-Chunk Policy Training}
\label{sec:mikasa-h8-learning-curves}

{\centering
\includegraphics[width=0.72\linewidth]{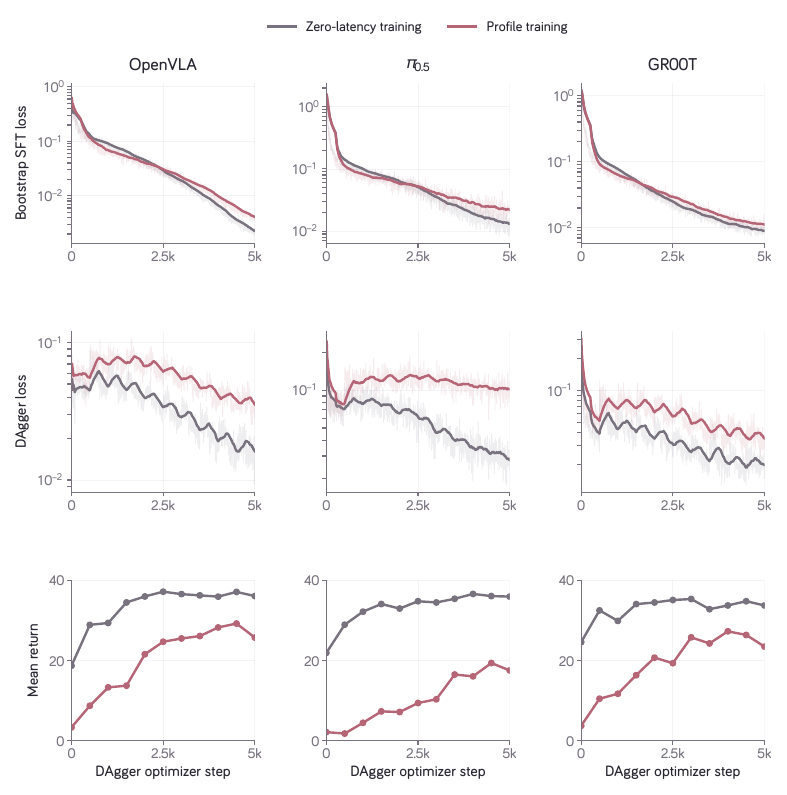}\par}
\captionof{figure}{MIKASA eight-action DAgger learning curves under Zero-latency training and
Profile training. Columns correspond to the three VLA architectures. The top
and middle rows show the training losses displayed in each panel; the bottom
row shows mean return during training. Each return point averages the same
100 development episodes, except steps 0 and 5,000, which use a separate set
of 200 episodes. Each curve is one training run. The endpoint is the final
checkpoint, while Figure~\ref{fig:teaser} reports the best checkpoint.}

\label{fig:mikasa-h8-learning-curves}
\end{minipage}\par

\noindent\begin{minipage}{\linewidth}
\subsection{Single-Action Policy Training}
\label{sec:mikasa-h1-training-losses}

{\centering
\includegraphics[width=0.72\linewidth]{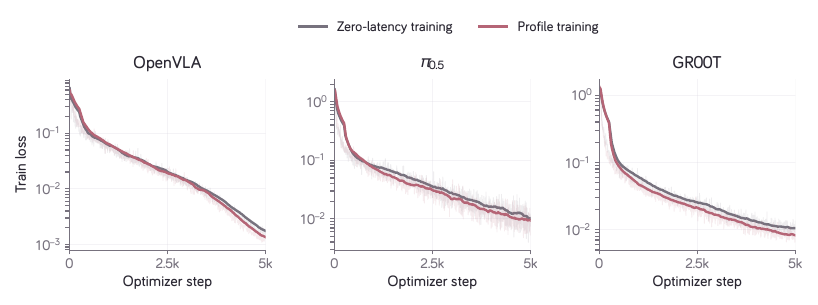}\par}
\captionof{figure}{MIKASA single-action supervised-training loss under Zero-latency training
and Profile training. Columns correspond to the three VLA architectures;
gray and rose curves denote the two latency conditions. Each curve is one
training run. Figure~\ref{fig:vla-degradation} compares these H1 SFT policies
with H8 policies that also receive DAgger, so that comparison does not isolate
the effect of action-chunk length.}

\label{fig:mikasa-h1-training-losses}
\end{minipage}\par

\clearpage
\noindent\begin{minipage}{\linewidth}
\subsection{Latency-Robust Training}
\label{sec:mikasa-fixed-latency-learning-curves}

Figure~\ref{fig:latency-robustness} compares conditioned policies at
3,500 DAgger updates on 100 development episodes with a zero-trained
policy at 5,000 updates on 200 held-out episodes. Input, action commitment,
and evaluation budgets differ, so this is not a controlled delay ablation.

\includegraphics[width=\linewidth]{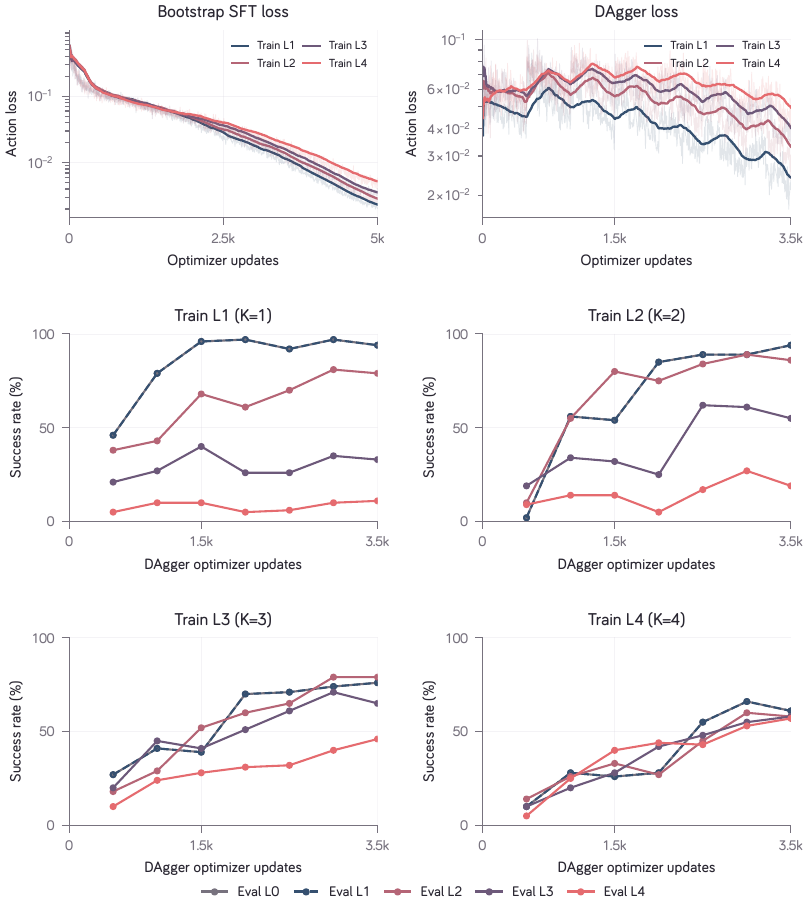}\par
\captionof{figure}{OpenVLA H8 learning curves for MIKASA policies trained at
fixed delays of 1, 2, 3, or 4 frames. The top panels show 50-record trailing
means of the supervised and DAgger losses on logarithmic axes. The bottom
panels correspond to the four training delays; within each panel, line color
denotes the evaluation delay. Each success-rate point averages the same 100
development episodes, beginning at update 500. The action prefix contains
actions already queued for execution. Its length $K$ equals the policy's
training delay and remains fixed when the evaluation delay changes.
Supervised training runs for 5,000 updates and
DAgger for 3,500; each trajectory is one training run.}

\label{fig:mikasa-fixed-latency-learning-curves}
\end{minipage}\par

\clearpage
\section{HumanoidBench Balance (simple) Bootstrap SFT and DAgger Learning Curves}
\label{sec:balance-learning-curves}

Figure~\ref{fig:balance-learning-curves} shows the SFT and DAgger training
trajectories for the three action-chunk policies used in the Balance (simple) comparison.

\noindent\includegraphics[width=\linewidth]{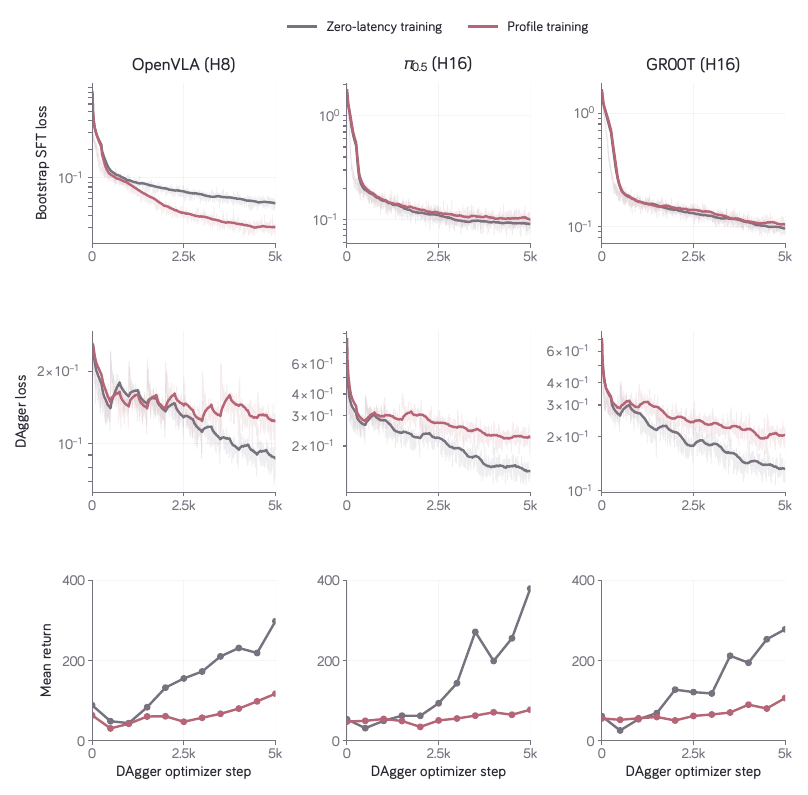}\par
\captionof{figure}{Balance (simple) learning curves for action-chunk policies trained
with DAgger. Columns show OpenVLA with eight predicted actions per call
($H=8$), and $\pi_{0.5}$ and GR00T with sixteen ($H=16$). Gray and rose denote
zero-latency training and training with the measured latency profile. The top rows show raw supervised
and DAgger losses with 50-point trailing means on separate logarithmic axes;
their absolute values are not comparable across architectures or training
stages. The bottom row shows mean return on 32 fixed-seed development
episodes, from the supervised endpoint at step 0 through 5,000 DAgger steps.
All three architectures improve under both latency conditions, with larger
increases in the zero-latency runs. Each curve is one training run.}

\label{fig:balance-learning-curves}


\begin{thebibliography}{80}
\providecommand{\natexlab}[1]{#1}
\providecommand{\url}[1]{\texttt{#1}}
\expandafter\ifx\csname urlstyle\endcsname\relax
  \providecommand{\doi}[1]{doi: #1}\else
  \providecommand{\doi}{doi: \begingroup \urlstyle{rm}\Url}\fi

\bibitem[Agouzoul(2026)]{agouzoul2026asynchronous}
Ayoub Agouzoul.
\newblock {Understanding Asynchronous Inference Methods for
  Vision-Language-Action Models}.
\newblock \emph{arXiv preprint arXiv:2605.08168}, 2026.
\newblock URL \url{https://arxiv.org/abs/2605.08168}.

\bibitem[Anokhin et~al.(2025)Anokhin, Rishav, Riemer, Chung, Rish, and
  Ebrahimi~Kahou]{chen2025handling}
Ivan Anokhin, Rishav Rishav, Matt Riemer, Stephen Chung, Irina Rish, and Samira
  Ebrahimi~Kahou.
\newblock {Handling Delay in Real-Time Reinforcement Learning}.
\newblock In \emph{International Conference on Learning Representations}, 2025.
\newblock URL
  \url{https://proceedings.iclr.cc/paper_files/paper/2025/hash/770cabd044c4eacb6dc5924d9a686dce-Abstract-Conference.html}.

\bibitem[Bellemare et~al.(2013)Bellemare, Naddaf, Veness, and
  Bowling]{bellemare2013arcade}
Marc~G. Bellemare, Yavar Naddaf, Joel Veness, and Michael Bowling.
\newblock {The Arcade Learning Environment: An Evaluation Platform for General
  Agents}.
\newblock \emph{Journal of Artificial Intelligence Research}, 47:\penalty0
  253--279, 2013.
\newblock URL \url{https://jair.org/index.php/jair/article/view/10819}.

\bibitem[Black et~al.(2025{\natexlab{a}})Black, Brown, Darpinian, Dhabalia,
  Driess, Esmail, Equi, Finn, Fusai, Galliker, Ghosh, Groom, Hausman, Ichter,
  Jakubczak, Jones, Ke, LeBlanc, Levine, Li-Bell, Mothukuri, Nair, Pertsch,
  Ren, Shi, Smith, Springenberg, Stachowicz, Tanner, Vuong, Walke, Walling,
  Wang, Yu, and Zhilinsky]{black2025pi05}
Kevin Black, Noah Brown, James Darpinian, Karan Dhabalia, Danny Driess, Adnan
  Esmail, Michael~Robert Equi, Chelsea Finn, Niccolo Fusai, Manuel~Y. Galliker,
  et~al.
\newblock {$\pi_{0.5}$: a Vision-Language-Action Model with Open-World
  Generalization}.
\newblock In \emph{Proceedings of The 9th Conference on Robot Learning}, volume
  305 of \emph{Proceedings of Machine Learning Research}, pp.\  17--40. PMLR,
  2025{\natexlab{a}}.
\newblock URL \url{https://proceedings.mlr.press/v305/black25a.html}.

\bibitem[Black et~al.(2025{\natexlab{b}})Black, Brown, Driess, Esmail, Equi,
  Finn, Fusai, Groom, Hausman, Ichter, Jakubczak, Jones, Ke, Levine, Li-Bell,
  Mothukuri, Nair, Pertsch, Shi, Smith, Tanner, Vuong, Walling, Wang, and
  Zhilinsky]{black2024pi0}
Kevin Black, Noah Brown, Danny Driess, Adnan Esmail, Michael~Robert Equi,
  Chelsea Finn, Niccolo Fusai, Lachy Groom, Karol Hausman, Brian Ichter, et~al.
\newblock {{$\pi_0$}: A Vision-Language-Action Flow Model for General Robot
  Control}.
\newblock In \emph{Proceedings of Robotics: Science and Systems},
  2025{\natexlab{b}}.
\newblock \doi{10.15607/RSS.2025.XXI.010}.
\newblock URL \url{https://www.roboticsproceedings.org/rss21/p010.html}.

\bibitem[Black et~al.(2025{\natexlab{c}})Black, Galliker, and
  Levine]{pi2025rtc}
Kevin Black, Manuel Galliker, and Sergey Levine.
\newblock {Real-Time Execution of Action Chunking Flow Policies}.
\newblock In \emph{Advances in Neural Information Processing Systems},
  volume~38, 2025{\natexlab{c}}.
\newblock \doi{10.52202/085713-1122}.
\newblock URL
  \url{https://proceedings.neurips.cc/paper_files/paper/2025/hash/300ccb2187dedd4edcc07f7e76d8e553-Abstract-Conference.html}.

\bibitem[Black et~al.(2025{\natexlab{d}})Black, Ren, Equi, and
  Levine]{black2025trainingtime}
Kevin Black, Allen~Z. Ren, Michael Equi, and Sergey Levine.
\newblock {Training-Time Action Conditioning for Efficient Real-Time Chunking}.
\newblock \emph{arXiv preprint arXiv:2512.05964}, 2025{\natexlab{d}}.
\newblock URL \url{https://arxiv.org/abs/2512.05964}.

\bibitem[Brohan et~al.(2023)Brohan, Brown, Carbajal, Chebotar, Dabis, Finn,
  Gopalakrishnan, Hausman, Herzog, Hsu, Ibarz, Ichter, Irpan, Jackson,
  Jesmonth, Joshi, Julian, Kalashnikov, Kuang, Leal, Lee, Levine, Lu, Malla,
  Manjunath, Mordatch, Nachum, Parada, Peralta, Perez, Pertsch, Quiambao, Rao,
  Ryoo, Salazar, Sanketi, Sayed, Singh, Sontakke, Stone, Tan, Tran, Vanhoucke,
  Vega, Vuong, Xia, Xiao, Xu, Xu, Yu, and Zitkovich]{brohan2022rt1}
Anthony Brohan, Noah Brown, Justice Carbajal, Yevgen Chebotar, Joseph Dabis,
  Chelsea Finn, Keerthana Gopalakrishnan, Karol Hausman, Alexander Herzog,
  Jasmine Hsu, et~al.
\newblock {RT-1: Robotics Transformer for Real-World Control at Scale}.
\newblock In \emph{Proceedings of Robotics: Science and Systems}, 2023.
\newblock \doi{10.15607/RSS.2023.XIX.025}.
\newblock URL \url{https://www.roboticsproceedings.org/rss19/p025.html}.

\bibitem[Chen et~al.(2021)Chen, Xu, Li, and Zhao]{chen2020delay}
Baiming Chen, Mengdi Xu, Liang Li, and Ding Zhao.
\newblock {Delay-aware model-based reinforcement learning for continuous
  control}.
\newblock \emph{Neurocomputing}, 450:\penalty0 119--128, 2021.
\newblock \doi{10.1016/j.neucom.2021.04.015}.
\newblock URL
  \url{https://www.sciencedirect.com/science/article/pii/S0925231221005427}.

\bibitem[Chen et~al.(2026)Chen, Zhang, and Li]{chen2026reflex}
Yuxuan Chen, Wanruo Zhang, and Xiao Li.
\newblock {Reflex: Enabling Fast and Predictive Vision-Language-Action Models
  for Reaction-Critical Manipulation}.
\newblock \emph{arXiv preprint arXiv:2608.14379}, 2026.
\newblock URL \url{https://arxiv.org/abs/2608.14379}.

\bibitem[Cherepanov et~al.(2026{\natexlab{a}})Cherepanov, Kachaev, Kovalev, and
  Panov]{cherepanov2026mikasa}
Egor Cherepanov, Nikita Kachaev, Alexey Kovalev, and Aleksandr Panov.
\newblock {Memory, Benchmark \& Robots: A Benchmark for Solving Complex Tasks
  with Reinforcement Learning}.
\newblock In \emph{The Fourteenth International Conference on Learning
  Representations}, 2026{\natexlab{a}}.
\newblock URL
  \url{https://proceedings.iclr.cc/paper_files/paper/2026/hash/1088fffae5f2aa8c8324e4f45f62248d-Abstract-Conference.html}.

\bibitem[Cherepanov et~al.(2026{\natexlab{b}})Cherepanov, Kachaev, Zelezetsky,
  Bulatov, Pshenitsyn, Kuratov, Skrynnik, Panov, and
  Kovalev]{cherepanov2026muvla}
Egor Cherepanov, Nikita Kachaev, Daniil Zelezetsky, Aydar Bulatov, Artem
  Pshenitsyn, Yuri Kuratov, Alexey Skrynnik, Aleksandr~I. Panov, and Alexey~K.
  Kovalev.
\newblock {$\mu$VLA: On Recurrent Memory for Partially Observable Manipulation
  in VLA Models}.
\newblock \emph{arXiv preprint arXiv:2606.12497}, 2026{\natexlab{b}}.
\newblock URL \url{https://arxiv.org/abs/2606.12497}.

\bibitem[Chi et~al.(2025)Chi, Xu, Feng, Cousineau, Du, Burchfiel, Tedrake, and
  Song]{chi2023diffusion}
Cheng Chi, Zhenjia Xu, Siyuan Feng, Eric Cousineau, Yilun Du, Benjamin
  Burchfiel, Russ Tedrake, and Shuran Song.
\newblock {Diffusion policy: Visuomotor policy learning via action diffusion}.
\newblock \emph{The International Journal of Robotics Research}, 44\penalty0
  (10-11):\penalty0 1684--1704, 2025.
\newblock \doi{10.1177/02783649241273668}.
\newblock URL \url{https://doi.org/10.1177/02783649241273668}.

\bibitem[Cobbe et~al.(2020)Cobbe, Hesse, Hilton, and
  Schulman]{cobbe2020procgen}
Karl Cobbe, Chris Hesse, Jacob Hilton, and John Schulman.
\newblock {Leveraging Procedural Generation to Benchmark Reinforcement
  Learning}.
\newblock In \emph{Proceedings of the 37th International Conference on Machine
  Learning}, volume 119 of \emph{Proceedings of Machine Learning Research},
  pp.\  2048--2056. PMLR, 2020.
\newblock URL \url{https://proceedings.mlr.press/v119/cobbe20a.html}.

\bibitem[Dean \& Barroso(2013)Dean and Barroso]{dean2013tail}
Jeffrey Dean and Luiz~Andr{\'e} Barroso.
\newblock The tail at scale.
\newblock \emph{Communications of the ACM}, 56\penalty0 (2):\penalty0 74--80,
  2013.

\bibitem[Dong et~al.(2026)Dong, Hung, Sadigh, and Finn]{dong2026realtimeexpoft}
Perry Dong, Kuo-Han Hung, Dorsa Sadigh, and Chelsea Finn.
\newblock {Reinforcement Learning for Real-Time Vision-Language-Action
  Policies}.
\newblock \emph{arXiv preprint arXiv:2609.18207}, 2026.
\newblock URL \url{https://arxiv.org/abs/2609.18207}.

\bibitem[Frantar et~al.(2023)Frantar, Ashkboos, Hoefler, and
  Alistarh]{frantar2022gptq}
Elias Frantar, Saleh Ashkboos, Torsten Hoefler, and Dan Alistarh.
\newblock {GPTQ: Accurate Post-Training Quantization for Generative Pre-trained
  Transformers}.
\newblock In \emph{International Conference on Learning Representations}, 2023.
\newblock URL \url{https://openreview.net/forum?id=tcbBPnfwxS}.

\bibitem[Gao et~al.(2026)Gao, Nong, Huang, and Wang]{gao2026smoothrl}
Guang Gao, Yuxuan Nong, Baifu Huang, and Jianan Wang.
\newblock {{SmoothRL}: Online Reinforcement Learning During Asynchronous
  Execution}.
\newblock \emph{arXiv preprint arXiv:2608.29768}, 2026.
\newblock URL \url{https://arxiv.org/abs/2608.29768}.

\bibitem[Ghosh et~al.(2024)Ghosh, Walke, Pertsch, Black, Mees, Dasari, Hejna,
  Kreiman, Xu, Luo, Tan, Chen, Vuong, Xiao, Sanketi, Sadigh, Finn, and
  Levine]{ghosh2024octo}
Dibya Ghosh, Homer~Rich Walke, Karl Pertsch, Kevin Black, Oier Mees, Sudeep
  Dasari, Joey Hejna, Tobias Kreiman, Charles Xu, Jianlan Luo, et~al.
\newblock {Octo: An Open-Source Generalist Robot Policy}.
\newblock In \emph{Proceedings of Robotics: Science and Systems}, 2024.
\newblock \doi{10.15607/RSS.2024.XX.090}.
\newblock URL \url{https://www.roboticsproceedings.org/rss20/p090.html}.

\bibitem[Graves(2016)]{graves2016adaptive}
Alex Graves.
\newblock {Adaptive Computation Time for Recurrent Neural Networks}, 2016.
\newblock URL \url{https://arxiv.org/abs/1603.08983}.

\bibitem[Gu et~al.(2023)Gu, Xiang, Li, Ling, Liu, Mu, Tang, Tao, Wei, Yao,
  Yuan, Xie, Huang, Chen, and Su]{gu2023maniskill}
Jiayuan Gu, Fanbo Xiang, Xuanlin Li, Zhan Ling, Xiqiang Liu, Tongzhou Mu, Yihe
  Tang, Stone Tao, Xinyue Wei, Yunchao Yao, et~al.
\newblock {ManiSkill2: A Unified Benchmark for Generalizable Manipulation
  Skills}.
\newblock In \emph{International Conference on Learning Representations}, 2023.
\newblock URL \url{https://maniskill2.github.io/}.

\bibitem[Gu et~al.(2025)Gu, Pang, Du, Liu, Zhang, Du, Wang, and
  Lin]{gu2024attentionsink}
Xiangming Gu, Tianyu Pang, Chao Du, Qian Liu, Fengzhuo Zhang, Cunxiao Du,
  Ye~Wang, and Min Lin.
\newblock {When Attention Sink Emerges in Language Models: An Empirical View}.
\newblock In \emph{International Conference on Learning Representations}, 2025.
\newblock URL
  \url{https://proceedings.iclr.cc/paper_files/paper/2025/hash/f1b04face60081b689ba740d39ea8f37-Abstract-Conference.html}.

\bibitem[Han et~al.(2024)Han, Wang, Peng, Xiong, Chen, Ji, and
  Wang]{han2023lminfinite}
Chi Han, Qifan Wang, Hao Peng, Wenhan Xiong, Yu~Chen, Heng Ji, and Sinong Wang.
\newblock {LM-Infinite: Zero-Shot Extreme Length Generalization for Large
  Language Models}.
\newblock In \emph{Proceedings of the 2024 Conference of the North American
  Chapter of the Association for Computational Linguistics: Human Language
  Technologies (Volume 1: Long Papers)}, pp.\  3991--4008. Association for
  Computational Linguistics, 2024.
\newblock \doi{10.18653/v1/2024.naacl-long.222}.
\newblock URL \url{https://aclanthology.org/2024.naacl-long.222/}.

\bibitem[Huang et~al.(2026)Huang, Zhang, Liu, Song, Tang, and
  Ma]{huang2026ticvla}
Zhiyu Huang, Yun Zhang, Johnson Liu, Rui Song, Chen Tang, and Jiaqi Ma.
\newblock {TIC-VLA: A Think-in-Control Vision-Language-Action Model for Robot
  Navigation in Dynamic Environments}.
\newblock \emph{arXiv preprint arXiv:2602.02459}, 2026.
\newblock URL \url{https://arxiv.org/abs/2602.02459}.

\bibitem[Jang et~al.(2025)Jang, Yu, Kwon, Jeon, Seo, and
  Shin]{jang2025contextvla}
Huiwon Jang, Sihyun Yu, Heeseung Kwon, Hojin Jeon, Younggyo Seo, and Jinwoo
  Shin.
\newblock {ContextVLA: Vision-Language-Action Model with Amortized Multi-Frame
  Context}.
\newblock \emph{arXiv preprint arXiv:2510.04246}, 2025.
\newblock URL \url{https://arxiv.org/abs/2510.04246}.

\bibitem[Jiang et~al.(2026{\natexlab{a}})Jiang, Zou, Liang, Liu, Meng, and
  Liu]{jiang2026futurertc}
Hai Jiang, Yixian Zou, Binbin Liang, Boqian Liu, Fanman Meng, and Shuaicheng
  Liu.
\newblock {FutureRTC: Real-Time Robot Execution with Anticipatory-Conditioned
  Action Chunking}.
\newblock \emph{arXiv preprint arXiv:2607.24008}, 2026{\natexlab{a}}.
\newblock URL \url{https://arxiv.org/abs/2607.24008}.

\bibitem[Jiang et~al.(2026{\natexlab{b}})Jiang, Clemons, Sankaralingam, and
  Kozyrakis]{jiang2026vlaperf}
Wenqi Jiang, Jason Clemons, Karu Sankaralingam, and Christos Kozyrakis.
\newblock {How Fast Can I Run My VLA? Demystifying VLA Inference Performance
  with VLA-Perf}.
\newblock \emph{arXiv preprint arXiv:2602.18397}, 2026{\natexlab{b}}.
\newblock URL \url{https://arxiv.org/abs/2602.18397}.

\bibitem[Katsikopoulos \& Engelbrecht(2003)Katsikopoulos and
  Engelbrecht]{katsikopoulos2003markov}
Konstantinos~V. Katsikopoulos and Sascha~E. Engelbrecht.
\newblock {Markov decision processes with delays and asynchronous cost
  collection}.
\newblock \emph{IEEE Transactions on Automatic Control}, 48\penalty0
  (4):\penalty0 568--574, 2003.
\newblock \doi{10.1109/TAC.2003.809799}.
\newblock URL \url{https://ieeexplore.ieee.org/document/1193736/}.

\bibitem[Kempka et~al.(2016)Kempka, Wydmuch, Runc, Toczek, and
  Ja{\'s}kowski]{kempka2016vizdoom}
Micha{\l} Kempka, Marek Wydmuch, Grzegorz Runc, Jakub Toczek, and Wojciech
  Ja{\'s}kowski.
\newblock {ViZDoom: A Doom-based AI research platform for visual reinforcement
  learning}.
\newblock In \emph{2016 IEEE Conference on Computational Intelligence and Games
  (CIG)}, pp.\  1--8, 2016.
\newblock \doi{10.1109/cig.2016.7860433}.
\newblock URL \url{https://doi.org/10.1109/cig.2016.7860433}.

\bibitem[Kim et~al.(2025{\natexlab{a}})Kim, Finn, and Liang]{kim2025fine}
Moo~Jin Kim, Chelsea Finn, and Percy Liang.
\newblock {Fine-Tuning Vision-Language-Action Models: Optimizing Speed and
  Success}.
\newblock In \emph{Proceedings of Robotics: Science and Systems},
  2025{\natexlab{a}}.
\newblock \doi{10.15607/RSS.2025.XXI.017}.
\newblock URL \url{https://www.roboticsproceedings.org/rss21/p017.html}.

\bibitem[Kim et~al.(2025{\natexlab{b}})Kim, Pertsch, Karamcheti, Xiao,
  Balakrishna, Nair, Rafailov, Foster, Sanketi, Vuong, Kollar, Burchfiel,
  Tedrake, Sadigh, Levine, Liang, and Finn]{kim2024openvla}
Moo~Jin Kim, Karl Pertsch, Siddharth Karamcheti, Ted Xiao, Ashwin Balakrishna,
  Suraj Nair, Rafael Rafailov, Ethan~P Foster, Pannag~R Sanketi, Quan Vuong,
  et~al.
\newblock {{OpenVLA}: An Open-Source Vision-Language-Action Model}.
\newblock In \emph{Proceedings of The 8th Conference on Robot Learning}, volume
  270 of \emph{Proceedings of Machine Learning Research}, pp.\  2679--2713.
  PMLR, 2025{\natexlab{b}}.
\newblock URL \url{https://proceedings.mlr.press/v270/kim25c.html}.

\bibitem[Leviathan et~al.(2023)Leviathan, Kalman, and
  Matias]{leviathan2023speculative}
Yaniv Leviathan, Matan Kalman, and Yossi Matias.
\newblock {Fast Inference from Transformers via Speculative Decoding}.
\newblock In \emph{Proceedings of the 40th International Conference on Machine
  Learning}, volume 202 of \emph{Proceedings of Machine Learning Research},
  pp.\  19274--19286. PMLR, 2023.
\newblock URL \url{https://proceedings.mlr.press/v202/leviathan23a.html}.

\bibitem[Li et~al.(2026)Li, Shen, Chen, Yang, Wang, Shi, Bing, Liu, and
  Knoll]{li2026rememvla}
Hang Li, Fengyi Shen, Dong Chen, Liudi Yang, Xudong Wang, Jinkui Shi, Zhenshan
  Bing, Ziyuan Liu, and Alois Knoll.
\newblock {ReMem-VLA: Empowering Vision-Language-Action Model with Memory via
  Dual-Level Recurrent Queries}.
\newblock \emph{arXiv preprint arXiv:2603.12942}, 2026.
\newblock URL \url{https://arxiv.org/abs/2603.12942}.

\bibitem[Lian et~al.(2026)Lian, Yu, and Zhang]{lian2026reflectivevla}
Qing Lian, Kent Yu, and Lei Zhang.
\newblock {Reflective VLA: In-Context Action Consequences Make VLAs
  Generalize}.
\newblock \emph{arXiv preprint arXiv:2606.25215}, 2026.
\newblock URL \url{https://arxiv.org/abs/2606.25215}.

\bibitem[Lin et~al.(2024)Lin, Tang, Tang, Yang, Chen, Wang, Xiao, Dang, Gan,
  and Han]{lin2023awq}
Ji~Lin, Jiaming Tang, Haotian Tang, Shang Yang, Wei-Ming Chen, Wei-Chen Wang,
  Guangxuan Xiao, Xingyu Dang, Chuang Gan, and Song Han.
\newblock {AWQ: Activation-aware Weight Quantization for On-Device LLM
  Compression and Acceleration}.
\newblock In \emph{Proceedings of Machine Learning and Systems}, volume~6,
  2024.
\newblock URL
  \url{https://proceedings.mlsys.org/paper_files/paper/2024/hash/42a452cbafa9dd64e9ba4aa95cc1ef21-Abstract-Conference.html}.

\bibitem[Ma et~al.(2026)Ma, Zhang, Zhang, Wu, Zhai, Wei, and
  Huang]{ma2026foretimevla}
Siyuan Ma, Yutian Zhang, Boshi Zhang, Qinglian Wu, Jiaqi Zhai, Dong Wei, and
  Xiaojin Huang.
\newblock {ForeTime-VLA: Causal Future-Token Distillation from a World Action
  Model for Conveyor-Belt Manipulation}.
\newblock \emph{arXiv preprint arXiv:2608.20735}, 2026.
\newblock URL \url{https://arxiv.org/abs/2608.20735}.

\bibitem[Narayanan et~al.(2024)Narayanan, Kasibhatla, Choi, Li, Zhao, and
  Chinchali]{narayanan2024peernet}
Aditya Narayanan, Pranav Kasibhatla, Minkyu Choi, Po-Han Li, Ruihan Zhao, and
  Sandeep Chinchali.
\newblock {PEERNet: An End-to-End Profiling Tool for Real-Time Networked
  Robotic Systems}.
\newblock In \emph{2024 IEEE/RSJ International Conference on Intelligent Robots
  and Systems (IROS)}, pp.\  10326--10333, 2024.
\newblock \doi{10.1109/iros58592.2024.10801747}.
\newblock URL \url{https://doi.org/10.1109/iros58592.2024.10801747}.

\bibitem[Netravali et~al.(2015)Netravali, Sivaraman, Das, Goyal, Winstein,
  Mickens, and Balakrishnan]{netravali2015mahimahi}
Ravi Netravali, Anirudh Sivaraman, Somak Das, Ameesh Goyal, Keith Winstein,
  James Mickens, and Hari Balakrishnan.
\newblock Mahimahi: Accurate record-and-replay for {HTTP}.
\newblock In \emph{USENIX Annual Technical Conference (USENIX ATC)}, pp.\
  417--429, 2015.

\bibitem[Nguyen et~al.(2026)Nguyen, Ho, Nguyen, Duong, Le, Nguyen, Ngo, and
  Le]{nguyen2026vlacpp}
Khanh~D. Nguyen, Hung~T. Ho, Chinh~T. Nguyen, Thanh~Q. Duong, Linh~D. Le, Duy
  M.~H. Nguyen, Vien~A. Ngo, and An~T. Le.
\newblock {vla.cpp: A Unified Inference Runtime for Vision-Language-Action
  Models}.
\newblock \emph{arXiv preprint arXiv:2606.08094}, 2026.
\newblock URL \url{https://arxiv.org/abs/2606.08094}.

\bibitem[{NVIDIA} et~al.(2025){NVIDIA}, Bjorck, Casta{\~n}eda, Cherniadev, Da,
  Ding, Fan, Fang, Fox, Hu, Huang, Jang, Jiang, Kautz, Kundalia, Lao, Li, Lin,
  Lin, Liu, Llontop, Magne, Mandlekar, Narayan, Nasiriany, Reed, Tan, Wang,
  Wang, Wang, Wang, Xiang, Xie, Xu, Xu, Ye, Yu, Zhang, Zhang, Zhao, Zheng, and
  Zhu]{bjorck2025gr00tn1}
{NVIDIA}, Johan Bjorck, Fernando Casta{\~n}eda, Nikita Cherniadev, Xingye Da,
  Runyu Ding, Linxi~``Jim'' Fan, Yu~Fang, Dieter Fox, Fengyuan Hu, et~al.
\newblock {{GR00T N1}: An Open Foundation Model for Generalist Humanoid
  Robots}.
\newblock \emph{arXiv preprint arXiv:2503.14734}, 2025.
\newblock URL \url{https://arxiv.org/abs/2503.14734}.

\bibitem[{OpenAI}(2026)]{openai2026gpt6astra}
{OpenAI}.
\newblock {GPT-6 Astra}.
\newblock OpenAI API Documentation, 2026.
\newblock URL \url{https://developers.openai.com/api/docs/models/gpt-6-astra}.

\bibitem[Park \& Tulsiani(2026)Park and Tulsiani]{park2026pir2}
Sungjae Park and Shubham Tulsiani.
\newblock {$\pi\mathbf{R}^2$: Reactive Real-time Flow Policies}.
\newblock \emph{arXiv preprint arXiv:2607.26055}, 2026.
\newblock URL \url{https://arxiv.org/abs/2607.26055}.

\bibitem[Peng et~al.(2018)Peng, Andrychowicz, Zaremba, and
  Abbeel]{peng2018simtoreal}
Xue~Bin Peng, Marcin Andrychowicz, Wojciech Zaremba, and Pieter Abbeel.
\newblock {Sim-to-Real Transfer of Robotic Control with Dynamics
  Randomization}.
\newblock In \emph{IEEE International Conference on Robotics and Automation},
  pp.\  3803--3810, 2018.
\newblock \doi{10.1109/ICRA.2018.8460528}.
\newblock URL \url{https://doi.org/10.1109/ICRA.2018.8460528}.

\bibitem[Ramstedt \& Pal(2019)Ramstedt and Pal]{ramstedt2019realtime}
Simon Ramstedt and Chris Pal.
\newblock {Real-Time Reinforcement Learning}.
\newblock In \emph{Advances in Neural Information Processing Systems},
  volume~32, 2019.
\newblock URL
  \url{https://proceedings.neurips.cc/paper_files/paper/2019/hash/54e36c5ff5f6a1802925ca009f3ebb68-Abstract.html}.

\bibitem[Ramstedt et~al.(2021)Ramstedt, Bouteiller, Beltrame, Pal, and
  Binas]{ramstedt2020random}
Simon Ramstedt, Yann Bouteiller, Giovanni Beltrame, Christopher Pal, and
  Jonathan Binas.
\newblock {Reinforcement Learning with Random Delays}.
\newblock In \emph{International Conference on Learning Representations}, 2021.
\newblock URL \url{https://openreview.net/forum?id=QFYnKlBJYR}.

\bibitem[Ross et~al.(2011)Ross, Gordon, and Bagnell]{ross2011dagger}
Stephane Ross, Geoffrey Gordon, and Drew Bagnell.
\newblock {A Reduction of Imitation Learning and Structured Prediction to
  No-Regret Online Learning}.
\newblock In \emph{Proceedings of the Fourteenth International Conference on
  Artificial Intelligence and Statistics}, volume~15 of \emph{Proceedings of
  Machine Learning Research}, pp.\  627--635. PMLR, 2011.
\newblock URL \url{https://proceedings.mlr.press/v15/ross11a.html}.

\bibitem[Ruan et~al.(2026)Ruan, Mozaffari, Adriaenssens, and
  Adel]{ruan2026latencyaware}
Daniel Ruan, Salma Mozaffari, Sigrid Adriaenssens, and Arash Adel.
\newblock {A Latency-Aware Framework for Visuomotor Policy Learning on
  Industrial Robots}.
\newblock \emph{arXiv preprint arXiv:2602.14255}, 2026.
\newblock URL \url{https://arxiv.org/abs/2602.14255}.

\bibitem[Sandha et~al.(2021)Sandha, Garcia, Balaji, Anwar, and
  Srivastava]{sandha2021sim2real}
Sandeep~Singh Sandha, Luis Garcia, Bharathan Balaji, Fatima Anwar, and Mani
  Srivastava.
\newblock {Sim2Real Transfer for Deep Reinforcement Learning with Stochastic
  State Transition Delays}.
\newblock In \emph{Proceedings of the 2020 Conference on Robot Learning},
  volume 155 of \emph{Proceedings of Machine Learning Research}, pp.\
  1066--1083. PMLR, 2021.
\newblock URL \url{https://proceedings.mlr.press/v155/sandha21a.html}.

\bibitem[Savva et~al.(2019)Savva, Kadian, Maksymets, Zhao, Wijmans, Jain,
  Straub, Liu, Koltun, Malik, Parikh, and Batra]{savva2019habitat}
Manolis Savva, Abhishek Kadian, Oleksandr Maksymets, Yili Zhao, Erik Wijmans,
  Bhavana Jain, Julian Straub, Jia Liu, Vladlen Koltun, Jitendra Malik, et~al.
\newblock {Habitat: A Platform for Embodied AI Research}.
\newblock In \emph{Proceedings of the IEEE/CVF International Conference on
  Computer Vision}, pp.\  9339--9347, 2019.
\newblock URL
  \url{https://openaccess.thecvf.com/content_ICCV_2019/html/Savva_Habitat_A_Platform_for_Embodied_AI_Research_ICCV_2019_paper.html}.

\bibitem[Sendai et~al.(2025)Sendai, Alvarez, Matsushima, Matsuo, and
  Iwasawa]{sendai2025a2c2}
Kohei Sendai, Maxime Alvarez, Tatsuya Matsushima, Yutaka Matsuo, and Yusuke
  Iwasawa.
\newblock {Leave No Observation Behind: Real-time Correction for VLA Action
  Chunks}.
\newblock \emph{arXiv preprint arXiv:2509.23224}, 2025.
\newblock URL \url{https://arxiv.org/abs/2509.23224}.

\bibitem[Sferrazza et~al.(2024)Sferrazza, Huang, Lin, Lee, and
  Abbeel]{sferrazza2024humanoidbench}
Carmelo Sferrazza, Dun-Ming Huang, Xingyu Lin, Youngwoon Lee, and Pieter
  Abbeel.
\newblock {{HumanoidBench}: Simulated Humanoid Benchmark for Whole-Body
  Locomotion and Manipulation}.
\newblock In \emph{Robotics: Science and Systems (RSS)}, 2024.
\newblock URL \url{https://www.roboticsproceedings.org/rss20/p061.html}.

\bibitem[Shi et~al.(2026)Shi, Xie, Liu, Sun, Liu, Wang, Zhou, Fan, Zhang, and
  Huang]{shi2025memoryvla}
Hao Shi, Bin Xie, Yingfei Liu, Lin Sun, Fengrong Liu, Tiancai Wang, Erjin Zhou,
  Haoqiang Fan, Xiangyu Zhang, and Gao Huang.
\newblock {MemoryVLA: Perceptual-Cognitive Memory in Vision-Language-Action
  Models for Robotic Manipulation}.
\newblock In \emph{International Conference on Learning Representations}, 2026.
\newblock URL
  \url{https://proceedings.iclr.cc/paper_files/paper/2026/hash/1fa3d6ccbcd15f7285fee666b2bd57be-Abstract-Conference.html}.

\bibitem[Shukor et~al.(2025)Shukor, Aubakirova, Capuano, Kooijmans, Palma,
  Zouitine, Aractingi, Pascal, Russi, Marafioti, Alibert, Cord, Wolf, and
  Cadene]{shukor2025smolvla}
Mustafa Shukor, Dana Aubakirova, Francesco Capuano, Pepijn Kooijmans, Steven
  Palma, Adil Zouitine, Michel Aractingi, Caroline Pascal, Martino Russi,
  Andres Marafioti, et~al.
\newblock {SmolVLA: A Vision-Language-Action Model for Affordable and Efficient
  Robotics}.
\newblock \emph{arXiv preprint arXiv:2506.01844}, 2025.
\newblock URL \url{https://arxiv.org/abs/2506.01844}.

\bibitem[{StarVLA Community}(2026)]{community2026starvla}
{StarVLA Community}.
\newblock {{StarVLA}: A Lego-like Codebase for Vision-Language-Action Model
  Developing}.
\newblock \emph{arXiv preprint arXiv:2604.05014}, 2026.
\newblock URL \url{https://arxiv.org/abs/2604.05014}.

\bibitem[Su et~al.(2026)Su, Zheng, Yan, Yi, Zhang, and Wang]{su2026astra}
Jiayi Su, Yixin Zheng, Mi~Yan, Li~Yi, Zhizheng Zhang, and He~Wang.
\newblock {{GPT 6 Astra} as an Embodied Policy}.
\newblock Technical report and code, 2026.
\newblock URL \url{https://github.com/anonymous-report-421/GPT-as-Policy}.

\bibitem[Taherin et~al.(2026)Taherin, Lin, Akbari, Akbari, Zhao, Chen, Kaeli,
  and Wang]{taherin2025crossplatform}
Amir Taherin, Juyi Lin, Arash Akbari, Arman Akbari, Pu~Zhao, Weiwei Chen, David
  Kaeli, and Yanzhi Wang.
\newblock {Cross-Platform Scaling of Vision-Language-Action Models from Edge to
  Cloud GPUs}.
\newblock In \emph{Proceedings of the Great Lakes Symposium on VLSI 2026}, pp.\
   234--239, 2026.
\newblock \doi{10.1145/3787109.3816400}.
\newblock URL \url{https://doi.org/10.1145/3787109.3816400}.

\bibitem[Tang et~al.(2025)Tang, Sun, Zhao, Yang, Lin, Zhang, Hou, Lu, Liu, and
  Han]{tang2025vlash}
Jiaming Tang, Yufei Sun, Yilong Zhao, Shang Yang, Yujun Lin, Zhuoyang Zhang,
  James Hou, Yao Lu, Zhijian Liu, and Song Han.
\newblock {VLASH: Real-Time VLAs via Future-State-Aware Asynchronous
  Inference}.
\newblock \emph{arXiv preprint arXiv:2512.01031}, 2025.
\newblock URL \url{https://arxiv.org/abs/2512.01031}.

\bibitem[Tassa et~al.(2018)Tassa, Doron, Muldal, Erez, Li, de~Las~Casas,
  Budden, Abdolmaleki, Merel, Lefrancq, Lillicrap, and
  Riedmiller]{tassa2018dmcontrol}
Yuval Tassa, Yotam Doron, Alistair Muldal, Tom Erez, Yazhe Li, Diego
  de~Las~Casas, David Budden, Abbas Abdolmaleki, Josh Merel, Andrew Lefrancq,
  et~al.
\newblock {DeepMind Control Suite}.
\newblock \emph{arXiv preprint arXiv:1801.00690}, 2018.
\newblock URL \url{https://arxiv.org/abs/1801.00690}.

\bibitem[{Team Wan} et~al.(2025){Team Wan}, Wang, Ai, Wen, Mao, Xie, Chen, Yu,
  Zhao, Yang, Zeng, Wang, Zhang, Zhou, Chen, Chen, Zhu, Zhao, Yan, Huang, Feng,
  Zhang, Li, Wu, Chu, Feng, Zhang, Sun, Fang, Wang, Gui, Weng, Shen, Lin, Wang,
  Wang, Zhou, Wang, Shen, Yu, Shi, Huang, Xu, Kou, Lv, Li, Liu, Wang, Zhang,
  Huang, Li, Wu, Liu, Pan, Zheng, Hong, Shi, Feng, Jiang, Han, Wu, and
  Liu]{wan2025}
{Team Wan}, Ang Wang, Baole Ai, Bin Wen, Chaojie Mao, Chen-Wei Xie, Di~Chen,
  Feiwu Yu, Haiming Zhao, Jianxiao Yang, et~al.
\newblock {Wan: Open and Advanced Large-Scale Video Generative Models}.
\newblock \emph{arXiv preprint arXiv:2503.20314}, 2025.
\newblock URL \url{https://arxiv.org/abs/2503.20314}.

\bibitem[Teerapittayanon et~al.(2016)Teerapittayanon, McDanel, and
  Kung]{teerapittayanon2016branchynet}
Surat Teerapittayanon, Bradley McDanel, and H.~T. Kung.
\newblock {BranchyNet: Fast inference via early exiting from deep neural
  networks}.
\newblock In \emph{2016 23rd International Conference on Pattern Recognition
  (ICPR)}, pp.\  2464--2469. IEEE, 2016.
\newblock \doi{10.1109/icpr.2016.7900006}.
\newblock URL \url{https://doi.org/10.1109/icpr.2016.7900006}.

\bibitem[Thodoroff et~al.(2022)Thodoroff, Li, and
  Lawrence]{thodoroff2022benchmarking}
Pierre Thodoroff, Wenyu Li, and Neil~D. Lawrence.
\newblock {Benchmarking Real-Time Reinforcement Learning}.
\newblock In \emph{NeurIPS 2021 Workshop on Pre-registration in Machine
  Learning}, volume 181 of \emph{Proceedings of Machine Learning Research},
  pp.\  26--41. PMLR, 2022.
\newblock URL \url{https://proceedings.mlr.press/v181/thodoroff22a.html}.

\bibitem[Tobin et~al.(2017)Tobin, Fong, Ray, Schneider, Zaremba, and
  Abbeel]{tobin2017domain}
Josh Tobin, Rachel Fong, Alex Ray, Jonas Schneider, Wojciech Zaremba, and
  Pieter Abbeel.
\newblock {Domain randomization for transferring deep neural networks from
  simulation to the real world}.
\newblock In \emph{2017 IEEE/RSJ International Conference on Intelligent Robots
  and Systems (IROS)}, pp.\  23--30, 2017.
\newblock \doi{10.1109/iros.2017.8202133}.
\newblock URL \url{https://doi.org/10.1109/iros.2017.8202133}.

\bibitem[Todorov et~al.(2012)Todorov, Erez, and Tassa]{todorov2012mujoco}
Emanuel Todorov, Tom Erez, and Yuval Tassa.
\newblock {MuJoCo: A physics engine for model-based control}.
\newblock In \emph{IEEE/RSJ International Conference on Intelligent Robots and
  Systems (IROS)}, pp.\  5026--5033, 2012.
\newblock \doi{10.1109/IROS.2012.6386109}.
\newblock URL \url{https://doi.org/10.1109/IROS.2012.6386109}.

\bibitem[Towers et~al.(2024)Towers, Kwiatkowski, Terry, Balis, De~Cola, Deleu,
  Goul{\~a}o, Kallinteris, Krimmel, KG, Perez-Vicente, Pierr{\'e}, Schulhoff,
  Tai, Tan, and Younis]{towers2024gymnasium}
Mark Towers, Ariel Kwiatkowski, Jordan Terry, John~U. Balis, Gianluca De~Cola,
  Tristan Deleu, Manuel Goul{\~a}o, Andreas Kallinteris, Markus Krimmel, Arjun
  KG, et~al.
\newblock {Gymnasium: A Standard Interface for Reinforcement Learning
  Environments}.
\newblock \emph{arXiv preprint arXiv:2407.17032}, 2024.
\newblock URL \url{https://arxiv.org/abs/2407.17032}.

\bibitem[Travnik et~al.(2018)Travnik, Mathewson, Sutton, and
  Pilarski]{travnik2018reactive}
Jaden~B. Travnik, Kory~W. Mathewson, Richard~S. Sutton, and Patrick~M.
  Pilarski.
\newblock {Reactive Reinforcement Learning in Asynchronous Environments}.
\newblock \emph{Frontiers in Robotics and AI}, 5:\penalty0 79, 2018.
\newblock \doi{10.3389/frobt.2018.00079}.
\newblock URL
  \url{https://www.frontiersin.org/journals/robotics-and-ai/articles/10.3389/frobt.2018.00079/full}.

\bibitem[Walsh et~al.(2009)Walsh, Nouri, Li, and Littman]{walsh2009time}
Thomas~J. Walsh, Ali Nouri, Lihong Li, and Michael~L. Littman.
\newblock {Learning and planning in environments with delayed feedback}.
\newblock \emph{Autonomous Agents and Multi-Agent Systems}, 18\penalty0
  (1):\penalty0 83--105, 2009.
\newblock \doi{10.1007/s10458-008-9056-7}.
\newblock URL \url{https://thomasjwalsh.net/pub/jaamas09Delayed.pdf}.

\bibitem[Wang et~al.(2018)Wang, Yu, Dou, Darrell, and
  Gonzalez]{wang2018skipnet}
Xin Wang, Fisher Yu, Zi-Yi Dou, Trevor Darrell, and Joseph~E. Gonzalez.
\newblock {SkipNet: Learning Dynamic Routing in Convolutional Networks}.
\newblock In \emph{Proceedings of the European Conference on Computer Vision
  (ECCV)}, pp.\  409--424, 2018.
\newblock URL
  \url{https://openaccess.thecvf.com/content_ECCV_2018/html/Xin_Wang_SkipNet_Learning_Dynamic_ECCV_2018_paper.html}.

\bibitem[Wang et~al.(2026)Wang, Shi, Ni, Yang, Li, Su, Lin, and
  Li]{wang2026nativemem}
Ziye Wang, Modi Shi, Chaojun Ni, Jiazhi Yang, Mengdi Li, Zhizhong Su, Tianwei
  Lin, and Hongyang Li.
\newblock {NativeMEM: Native Memory Compression for Long-Horizon Robotic
  Manipulation}.
\newblock \emph{arXiv preprint arXiv:2607.06678}, 2026.
\newblock URL \url{https://arxiv.org/abs/2607.06678}.

\bibitem[Xia et~al.(2025)Xia, Sun, Yuan, Li, Liang, and Wang]{xia2025delay}
Bo~Xia, Haoyuan Sun, Bo~Yuan, Zhiheng Li, Bin Liang, and Xueqian Wang.
\newblock {A delay-robust method for enhanced real-time reinforcement
  learning}.
\newblock \emph{Neural Networks}, 181:\penalty0 106769, 2025.
\newblock \doi{10.1016/j.neunet.2024.106769}.
\newblock URL
  \url{https://www.global-optimization.com/boyuan/Mypaper/NN-2025.pdf}.

\bibitem[Xiao et~al.(2023)Xiao, Lin, Seznec, Wu, Demouth, and
  Han]{xiao2023smoothquant}
Guangxuan Xiao, Ji~Lin, Mickael Seznec, Hao Wu, Julien Demouth, and Song Han.
\newblock {SmoothQuant: Accurate and Efficient Post-Training Quantization for
  Large Language Models}.
\newblock In \emph{Proceedings of the 40th International Conference on Machine
  Learning}, volume 202 of \emph{Proceedings of Machine Learning Research},
  pp.\  38087--38099. PMLR, 2023.
\newblock URL \url{https://proceedings.mlr.press/v202/xiao23c.html}.

\bibitem[Xiao et~al.(2024)Xiao, Tian, Chen, Han, and
  Lewis]{xiao2023streamingllm}
Guangxuan Xiao, Yuandong Tian, Beidi Chen, Song Han, and Mike Lewis.
\newblock {Efficient Streaming Language Models with Attention Sinks}.
\newblock In \emph{International Conference on Learning Representations}, 2024.
\newblock URL
  \url{https://proceedings.iclr.cc/paper_files/paper/2024/hash/5e5fd18f863cbe6d8ae392a93fd271c9-Abstract-Conference.html}.

\bibitem[Xie et~al.(2026)Xie, Wen, Zheng, Chen, Hong, Diao, and
  Liu]{xie2026dynamicvla}
Haozhe Xie, Beichen Wen, Jiarui Zheng, Zhaoxi Chen, Fangzhou Hong, Haiwen Diao,
  and Ziwei Liu.
\newblock {DynamicVLA: A Vision-Language-Action Model for Dynamic Object
  Manipulation}.
\newblock \emph{arXiv preprint arXiv:2601.22153}, 2026.
\newblock URL \url{https://arxiv.org/abs/2601.22153}.

\bibitem[Xu et~al.(2025{\natexlab{a}})Xu, Li, Luo, and Levine]{xu2024rldg}
Charles Xu, Qiyang Li, Jianlan Luo, and Sergey Levine.
\newblock {RLDG: Robotic Generalist Policy Distillation via Reinforcement
  Learning}.
\newblock In \emph{Proceedings of Robotics: Science and Systems},
  2025{\natexlab{a}}.
\newblock \doi{10.15607/RSS.2025.XXI.028}.
\newblock URL \url{https://www.roboticsproceedings.org/rss21/p028.html}.

\bibitem[Xu et~al.(2025{\natexlab{b}})Xu, Wang, Xia, Zhu, Huang, and
  Xu]{xu2025vlacache}
Siyu Xu, Yunke Wang, Chenghao Xia, Dihao Zhu, Tao Huang, and Chang Xu.
\newblock {VLA-Cache: Efficient Vision-Language-Action Manipulation via
  Adaptive Token Caching}.
\newblock In \emph{Advances in Neural Information Processing Systems},
  volume~38, 2025{\natexlab{b}}.
\newblock \doi{10.52202/085713-5484}.
\newblock URL
  \url{https://proceedings.neurips.cc/paper_files/paper/2025/hash/f062da1973ac9ac61fc6d44dd7fa309f-Abstract-Conference.html}.

\bibitem[Xu et~al.(2024)Xu, Zhang, Li, Han, and Lu]{xu2024humanvla}
Xinyu Xu, Yizheng Zhang, Yong-Lu Li, Lei Han, and Cewu Lu.
\newblock {HumanVLA: Towards Vision-Language Directed Object Rearrangement by
  Physical Humanoid}.
\newblock In \emph{Advances in Neural Information Processing Systems},
  volume~37, 2024.
\newblock \doi{10.52202/079017-0591}.
\newblock URL
  \url{https://proceedings.neurips.cc/paper_files/paper/2024/hash/215aeb07b5996c969c0123c3c6ee8f54-Abstract-Conference.html}.

\bibitem[Zhang et~al.(2026)Zhang, Jin, Peng, Guo, Liu, Zhang, Ma, Wu, Yan, Jia,
  and Jiang]{zhang2026bench2driverobust}
Zhiyuan Zhang, Zhenghao Jin, Yanlun Peng, Xianda Guo, Haoran Liu, Shaofeng
  Zhang, Xingjun Ma, Zuxuan Wu, Junchi Yan, Xiaosong Jia, et~al.
\newblock {Bench2Drive-Robust: Benchmarking Closed-Loop Autonomous Driving
  under Deployment Perturbations}.
\newblock \emph{arXiv preprint arXiv:2605.18059}, 2026.
\newblock URL \url{https://arxiv.org/abs/2605.18059}.

\bibitem[Zhao et~al.(2023)Zhao, Kumar, Levine, and Finn]{zhao2023act}
Tony~Z. Zhao, Vikash Kumar, Sergey Levine, and Chelsea Finn.
\newblock {Learning Fine-Grained Bimanual Manipulation with Low-Cost Hardware}.
\newblock In \emph{Proceedings of Robotics: Science and Systems}, 2023.
\newblock \doi{10.15607/RSS.2023.XIX.016}.
\newblock URL \url{https://www.roboticsproceedings.org/rss19/p016.html}.

\bibitem[Zhong et~al.(2026)Zhong, Yan, Li, He, Zhang, and Li]{zhong2026vlaopd}
Zhide Zhong, Haodong Yan, Junfeng Li, Junjie He, Tianran Zhang, and Haoang Li.
\newblock {VLA-OPD: Bridging Offline SFT and Online RL for
  Vision-Language-Action Models via On-Policy Distillation}.
\newblock \emph{arXiv preprint arXiv:2603.26666}, 2026.
\newblock URL \url{https://arxiv.org/abs/2603.26666}.

\bibitem[Zhu et~al.(2026)Zhu, Khalil, Harrison, Poggi, Schmitt, Kast, Meister,
  Atreya, Li, Ferchau, Colmenero, Shahapurkar, Narayanan, Erdogan, Wurm, von
  Wichert, Mees, Solowjow, Wagenmaker, and Levine]{zhu2026arli}
Brian Zhu, Momen Khalil, E~Harrison, Emanuele Poggi, Philipp Schmitt, Bernd
  Kast, Philine Meister, Pranav Atreya, Qiyang Li, Finn Ferchau, et~al.
\newblock {Learning to Act While Waiting: RL Finetuning of Generalist Robot
  Policies Under Inference Latency}.
\newblock \emph{arXiv preprint arXiv:2608.23831}, 2026.
\newblock URL \url{https://arxiv.org/abs/2608.23831}.

\bibitem[Zitkovich et~al.(2023)Zitkovich, Yu, Xu, Xu, Xiao, Xia, Wu, Wohlhart,
  Welker, Wahid, Vuong, Vanhoucke, Tran, Soricut, Singh, Singh, Sermanet,
  Sanketi, Salazar, Ryoo, Reymann, Rao, Pertsch, Mordatch, Michalewski, Lu,
  Levine, Lee, Lee, Leal, Kuang, Kalashnikov, Julian, Joshi, Irpan, Ichter,
  Hsu, Herzog, Hausman, Gopalakrishnan, Fu, Florence, Finn, Dubey, Driess,
  Ding, Choromanski, Chen, Chebotar, Carbajal, Brown, Brohan, Arenas, and
  Han]{brohan2023rt2}
Brianna Zitkovich, Tianhe Yu, Sichun Xu, Peng Xu, Ted Xiao, Fei Xia, Jialin Wu,
  Paul Wohlhart, Stefan Welker, Ayzaan Wahid, et~al.
\newblock {RT-2: Vision-Language-Action Models Transfer Web Knowledge to
  Robotic Control}.
\newblock In \emph{Proceedings of the 7th Conference on Robot Learning}, volume
  229 of \emph{Proceedings of Machine Learning Research}, pp.\  2165--2183.
  PMLR, 2023.
\newblock URL \url{https://proceedings.mlr.press/v229/zitkovich23a.html}.

\end{thebibliography}
\end{document}